%% file: main_camera_ready.tex
\documentclass{article}
\usepackage{iclr2027_conference,times}
\usepackage{hyperref}
\usepackage{url}
\usepackage{graphicx}
\usepackage{booktabs}
\usepackage{multirow}
\usepackage{amsmath,amssymb}
\usepackage{mathtools}
\usepackage{algorithm}
\usepackage{algorithmic}
\usepackage{xcolor}
\usepackage{longtable}
\usepackage{subcaption}
\usepackage{wrapfig}


\newcommand{\method}{2PTC}
\newcommand{\methodlong}{2-Pass Trajectory Calibration}
\newcommand{\Wstar}{W^{*}}
\newcommand{\Wplus}{W^{+}}
\newcommand{\Wplusp}{W^{+\prime}}
\newcommand{\ppl}{\mathrm{PPL}}
\newtheorem{proposition}{Proposition}

\title{Two-pass Trajectory Calibration for Post-training Quantization}
\author{%
\parbox[t]{\dimexpr\textwidth-2\tabcolsep\relax}{\centering
\mbox{Josep Peir\'{o} Ramos}\quad
\mbox{Ola Karlstad}\quad
\mbox{Adrian Duric}\quad
\mbox{Christina Runkel}\\
\mbox{Ali Ramezani-Kebrya}\\[1ex]
\mdseries
University of Oslo,
Integreat -- Norwegian Centre for Knowledge-driven Machine Learning,\\
TRUST -- The Norwegian Centre for Trustworthy AI\\[1ex]
\texttt{\{joseppe,olakar,adriandu,chrirun,ali\}@uio.no}}%
}

\iclrfinalcopy %

\begin{document}
\maketitle

\begin{abstract}
In post-training quantization (PTQ), learned per-row codebooks are typically fitted once on the weights where an error compensation engine such as GPTQ or LDLQ starts from. The engine, however, does not round those weights: after each column is rounded, the remaining columns are updated to compensate for its rounding error. By the time a later column is rounded, its values have therefore already been shifted by the compensation from every column rounded before it. We call this sequence of shifted values the layer's \emph{trajectory}. We propose \methodlong{} (\method{}), a drop-in correction for the mismatch between the static weights a codebook is fit on and the shifted trajectory the engine actually rounds: run the engine once to record the trajectory, refit the codebook on it, and rerun the same engine on the same starting weights with the refitted grid. \method{} stores a single codebook of the same memory size and leaves inference unchanged; it only costs one additional offline pass. A per-layer decision rule keeps the refitted codebook only if it lowers the layer's output error. Across six open LLMs and two compensation engines, on top of QEP inter-layer correction, per-channel \method{} lowers perplexity at every bit-width with GPTQ and at 2 and 3 bits with LDLQ. The gains are largest at 2 bits: WikiText-2 perplexity decreases in 36 of 36 paired runs, by $15.5\%$ on average with GPTQ and $5.7\%$ with LDLQ, and average zero-shot accuracy improves by up to 9.4 points. The code is available at \url{https://github.com/JosepPeiro/2PTC}.
\end{abstract}

\section{Introduction}
\label{sec:intro}

\begin{wrapfigure}{r}{0.5\textwidth}
\vspace{-0.5cm}
\centering
\includegraphics[width=\linewidth]{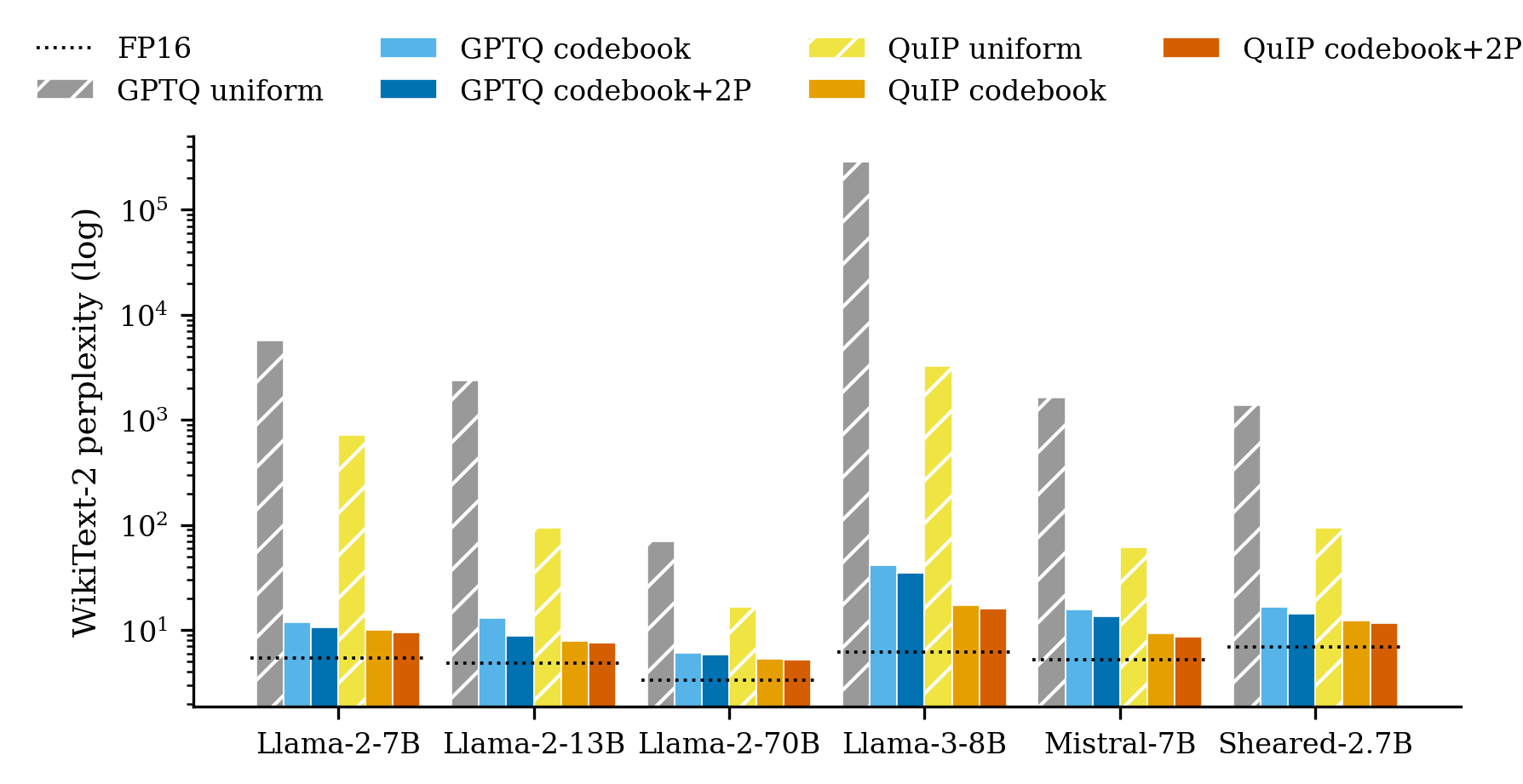}
\caption{\textbf{The 2-bit regime, per model} (per-channel, WikiText-2 perplexity, mean of 3 seeds, log scale). Within each engine lane, replacing the uniform grid with a learned codebook lowers perplexity by up to ${\sim}6800\times$; the trajectory refit (+2P), \emph{our contribution}, lowers it further on every model, in both the GPTQ and QuIP groups of experiments. Dotted lines: FP16 baselines. Seed-level statistics are shown in Table~\ref{tab:stats}.}
\label{fig:2bit}
\vspace{-0.6cm}
\end{wrapfigure}
Post-training quantization (PTQ) compresses a trained model to $b$ bits per weight using a small calibration set, without retraining. Layer-wise PTQ does so one linear layer at a time, minimizing the error at the layer's \emph{output}. The current PTQ methods differ mainly in terms of their engine, starting point, and grid. The \textbf{engine} decides how rounding errors interact: GPTQ~\citep{frantar2023gptq} sweeps the columns in a fixed order and pushes each column's rounding error into the columns not yet processed through the inverse Hessian of the layer input. LDLQ~\citep{chee2023quip} generalizes this update: it derives the update from an LDL decomposition of the Hessian rather than from a fixed column order. The \textbf{starting point} decides what object the engine is fitted against: QEP~\citep{arai2025qep} corrects $W \to \Wstar$ before rounding so that each layer is fitted to the activations it will actually receive from already-quantized layers, thus accounting for propagated error in these layers. The \textbf{grid} decides where the $2^{b}$ representable values sit for $b$-bit quantization: a uniform grid stores a scale and zero-point per row, whereas a learned codebook \citep{kim2024squeezellm,zhang2025leanquant} gives each row its own optimized $2^{b}$ levels via weighted $k$-means. Since optimized codebooks are not restricted to a uniform placement of levels, they generally achieve lower quantization error than uniform grids.

This paper focuses on jointly optimizing the starting point and the grid to improve the downstream perplexity. A learned codebook is fitted once, before rounding begins, on the starting point the engine receives (i.e., $W$ or $\Wstar$). However, the compensation engine does not round $\Wstar$ itself: by the time column $i$ reaches the rounding step, its weights have already been shifted by the compensation applied for every column rounded before it, so what column $i$'s rounding actually sees is not $\Wstar_{:,i}$ but a displaced version of it. We call the collection of these actual inputs to the quantizer the layer's \emph{trajectory} $\Wplus$. When inspecting layer trajectories obtained before quantizing $\Wstar$ with error compensation engines (Figure~\ref{fig:hist-states}, Appendix~\ref{app:histograms}), $\Wplus$ is displaced from $\Wstar$ by $6$--$10\%$ in relative norm, while its variance changes by at most $2.2\%$. The weights move; the codebook is therefore fitted on a distribution different from the one it is applied to. Weight drift at compensation time has been observed before---most recently by \citet{li2026rethinking}, who account for the discrepancy directly in the engine's column-wise compensation update. In this work, we leave the update untouched and move the grid instead.

To align codebook fitting with error compensation, we introduce \methodlong{} (\method{}). \method{} runs the compensation engine once to record the trajectory $\Wplus$, refits the codebook on $\Wplus$, and reruns the same engine from the same starting weights $\Wstar$ with the refitted grid (Algorithm~\ref{alg:2ptc}). A per-layer decision rule then keeps whichever codebook gives the lower layer output error. The core idea behind this is {\it to fit the grid where the engine rounds rather than where it starts}. \method{} stores one codebook of the same size as a single-pass codebook, and leaves inference unchanged; its cost is one additional offline quantization pass. Because it changes only what the grid is fitted on, 2PTC can flexibly adopt any engine that rounds column by column onto a learned grid with any inter-layer corrections such as QEP.

\textbf{Summary of contributions.}
\begin{itemize}
    \item \emph{A drop-in refinement of codebook fitting in compensation-based PTQ}: \method{} (\S\ref{sec:method}) fits learned scalar codebooks on the compensation trajectory, without memory or inference overhead, with a per-layer decision rule under which no layer ends worse than with its single-pass codebook.
    \item \emph{Theoretical motivation}: a layer-level analysis (\S\ref{sec:theory}) showing that the engine's output error equals a weighted quantization error of the trajectory, not that of the starting weights.
    \item \emph{Ablation of the fitting target}: keeping everything else fixed, we change only the tensor the grid is fitted on ($W \to \Wstar \to \Wplus$) and show that our improvements come from fitting on the trajectory (\S\ref{sec:ladder}).
    \item \emph{Seed-level evaluation} on six open LLMs, two engines and three bit-widths with paired confidence intervals (\S\ref{sec:results}): In the challenging setting of 2 bits per channel (Figure~\ref{fig:2bit}), \method{} lowers perplexity in all 36 paired runs, with a mean change of $-15.5\%$ with GPTQ (95\% CI $[-19.8,-11.7]$) and $-5.7\%$ with LDLQ ($[-6.7,-4.9]$). The refitted codebook has the lower layer error in $99.4\%$ of $31{,}248$ layers, and the gains extend to the KL divergence from the full-precision model and the flips defined in \citet{dutta2024accuracy}.
\end{itemize}

\section{Related work}
\label{sec:related}

Second-order compression spans from Optimal Brain Damage and Surgeon~\citep{lecun1989obd,hassibi1992obs} through OBC~\citep{frantar2022obc} to GPTQ~\citep{frantar2023gptq}, which fixed the column order and batched the update. QuIP~\citep{chee2023quip} added incoherence preprocessing and the LDLQ rounding, a generalization of GPTQ algorithm. QuIP\#~\citep{tseng2024quipsharp} replaced the random rotations by Hadamard transforms and the scalar grid by lattice codebooks. On the grid axis, recent codebook-fitting methods for quantization grids such as SqueezeLLM~\citep{kim2024squeezellm} and LeanQuant~\citep{zhang2025leanquant} fit per-row codebooks by Fisher-weighted $k$-means and  an OBS-style loss-error weighting with an equispaced initialization, respectively. VPTQ~\citep{liu2024vptq}, AQLM~\citep{egiazarian2024aqlm} and QuIP\# instead quantize vectors of weights jointly and fine-tune after quantization, a direction complementary to the scalar grids we study. Every scalar codebook method above fits its grid on the weights the layer starts from; that is the
choice we revisit. GPTVQ \citep{vanbaalen2024gptvq} is a close codebook method: it fits each codebook when the GPTQ sweep reaches its group of columns, on already-compensated weights, at the price of one codebook per group (comparison in Appendix~\ref{app:gptvq}). QTIP \citep{tseng2024qtip} and AQLM belong to different families (Appendix~\ref{app:related}). %

Closest to our premise is the line of work on \emph{what the column-by-column compensation engine sweep is aligned to}. GPTAQ~\citep{li2025gptaq} minimizes
$\Vert W X - \widehat{W}\widehat{X}\Vert$ with the full-precision input on one
side and the quantized-model input on the other. \citet{li2026rethinking}
observe that GPTQ and GPTAQ align each step against the output of the
\emph{already compensated} weights rather than of the original layer, and add
a compensation-aware term to the update. QEP
\citep{arai2025qep} corrects the starting point $W \to \Wstar$ in closed form
before the engine runs. All three intervene on the \emph{weights} --- where the
sweep starts, what it aligns to, and how it updates. All these methods are evaluated
with grids fitted in advance (uniform, group-wise in the case of
\citet{li2026rethinking}). \method{} intervenes on the grid instead, and is in
principle compatible with each of them. We use \method{} together with QEP throughout and
leave its composition with the compensation-aware update to future work
(Appendix~\ref{app:limitations}). The complete related work is provided in Appendix~\ref{app:related}.

\section{Preliminaries and notation}
\label{sec:background}

Layer-wise PTQ compresses a network one linear layer at a time. For a linear
layer with unquantized weights $W \in \mathbb{R}^{R \times C}$ and calibration
inputs $X \in \mathbb{R}^{C \times N}$, compensation-based methods minimize the
squared error at the layer's output,
\begin{equation}
\min_{\widehat W}\ \big\Vert W X - \widehat W X \big\Vert_F^2
\;=\;
\min_{\widehat W}\ \operatorname{tr}\!\big[(W - \widehat W)\, H\, (W - \widehat W)^{\top}\big],
\qquad H \propto X X^{\top},
\label{eq:objective}
\end{equation}
where every entry of row $r$ of $\widehat W$ takes a value in a finite grid
$\mathcal{G}_r$, and $Q_{\mathcal{G}_r}(z)$ rounds $z$ to the nearest level of
$\mathcal{G}_r$.

\paragraph{Grid.} A \emph{uniform} grid places $2^b$ equispaced levels between a
minimum and a maximum per row. Because LLM weight distributions are
heavy-tailed, the range is set by a few extreme values, and most levels are
wasted. A \emph{learned codebook} instead assigns each row its own $2^{b}$
levels, fitted by weighted 1-D $k$-means \citep{kim2024squeezellm,zhang2025leanquant}:
\begin{equation}
\min_{\mathcal{G}_r,\,|\mathcal{G}_r|=2^{b}}\ \sum_j \omega_j\,
\big(w_{rj} - Q_{\mathcal{G}_r}(w_{rj})\big)^2 ,
\qquad \omega_j = H_{jj} \propto \mathbb{E}[x_j^2],
\label{eq:kmeans}
\end{equation}
initialized at the empirical quantiles of the row. In standard pipelines~\citep{kim2024squeezellm,zhang2025leanquant} the
codebook is fitted once, before any rounding or compensation takes place.

\paragraph{Engine.} Round-to-nearest (RtN) rounds each weight independently. An
error-compensation engine $\operatorname{Engine}(W, \mathcal{G})$ instead sweeps
the columns in a fixed order (in blocks of 128 columns for efficiency) and, after
rounding column $i$, updates the columns not yet processed to compensate for the
output error:
\begin{equation}
\epsilon = -\frac{W_{:,\,i} - Q_{\mathcal{G}}(W_{:,\,i})}{[H^{-1}]_{ii}}\, H^{-1}_{i,\,i+1:}, \qquad
W_{:,\,i+1:} \leftarrow W_{:,\,i+1:} + \epsilon.
\label{eq:gptq}
\end{equation}
The values being rounded therefore change during the sweep. We use two engines:
GPTQ \citep{frantar2023gptq}, and LDLQ \citep{chee2023quip}, which generalizes
GPTQ's update and which we run with QuIP's incoherence processing (we label this
lane QuIP).

\paragraph{Starting point.} Both engines calibrate a layer against activations
of the unquantized model, whereas at inference the layer receives activations
from already-quantized layers. QEP \citep{arai2025qep} corrects the starting
weights before rounding, $\Wstar = W + \alpha\,W\delta\hat{X}^{\top}\hat{H}^{-1}$,
where $\hat X$ is the layer input in the partially quantized model,
$\delta = X-\hat X$, $\hat H = \hat X\hat X^{\top}$ and $\alpha=\tfrac12$. QEP
moves where the sweep starts; the drift of \eqref{eq:gptq} still occurs
from $\Wstar$.

\paragraph{Notation.} We distinguish four weight matrices: the original weights
$W$, the QEP-corrected starting weights $\Wstar$, the \emph{trajectory}
$\Wplus$, whose column $i$ holds the values of column $i$ at the moment they are
rounded, after absorbing the compensation of all preceding columns; and
$\Wplusp$, the trajectory of a second pass. Standard pipelines fit the codebook
on $W$ or $\Wstar$; \S\ref{sec:method} fits it on $\Wplus$.

\section{Method}
\label{sec:method}

\subsection{Theoretical motivation: the trajectory objective}
\label{sec:theory}

To motivate what trajectory we fit our codebook to, we first rewrite the layer objective \eqref{eq:objective} in terms of the values
the engine actually rounds. Following \citet{chee2023quip}, factor the Hessian
as $H = (I+U)\,D\,(I+U)^{\top}$, with $U$ strictly upper triangular and
$D=\operatorname{diag}(d_1,\dots,d_C)$, with $d_k>0$ for all $k$.\footnote{Under QEP, $X$ and $H$
are those of the partially quantized model ($\hat X$, $\hat H$). We omit the
hats in this section.} For a codebook $\mathcal{G}$, let
$\widehat{W}(\mathcal{G}) = \operatorname{Engine}(\Wstar, \mathcal{G})$ be the
quantized matrix, and define the trajectory as the matrix of pre-rounding values
\begin{equation}
\Wplus(\mathcal{G}) \coloneqq \Wstar + \big(\Wstar - \widehat{W}(\mathcal{G})\big)\,U,
\label{eq:trajectory-def}
\end{equation}
so that $\widehat{W}(\mathcal{G}) = Q_{\mathcal{G}}\big(\Wplus(\mathcal{G})\big)$
entrywise. Because $U$ is strictly upper triangular, column $k$ of
$\Wplus(\mathcal{G})$ depends only on the rounding errors of columns $<k$, so
the recursion is resolved by the sweep. With $E = \widehat{W}(\mathcal{G}) - \Wstar$
one has $\widehat{W}(\mathcal{G}) - \Wplus(\mathcal{G}) = E(I+U)$, and hence
\begin{equation}
\big\Vert \big(\Wstar - \widehat{W}(\mathcal{G})\big) X \big\Vert_F^{2}
= \operatorname{tr}\!\big(E H E^{\top}\big)
= \sum_{r=1}^{R} \sum_{k=1}^{C} d_k\,
      \operatorname{dist}\!\big(\Wplus(\mathcal{G})_{rk},\ \mathcal{G}_r\big)^{2}
\eqcolon \mathcal{L}(\mathcal{G}),
\label{eq:loss}
\end{equation}
where $\operatorname{dist}(z, \mathcal{G}_r) = \min_{c \in \mathcal{G}_r} |z - c|$. We verify \eqref{eq:loss} numerically on a dumped layer to seven significant
digits (Appendix~\ref{app:layer}). The layer objective is thus a $d$-weighted
quantization error of the trajectory, not of $W$ or $\Wstar$: a codebook fitted
on $\Wstar$ places its levels for values that the quantizer does not receive
once the sweep has started.

\paragraph{Refitting on a frozen trajectory.}
Let $\Wplus \coloneqq \Wplus(\mathcal{G}_1)$ be the trajectory of a first pass
with grid $\mathcal{G}_1$, and let
$\Phi(\mathcal{G} \mid \Wplus) \coloneqq \sum_{r,k} d_k \operatorname{dist}(\Wplus_{rk}, \mathcal{G}_r)^2$
be the loss of a grid on that trajectory held fixed, so that
$\Phi(\mathcal{G}_1\mid\Wplus)=\mathcal{L}(\mathcal{G}_1)$.

\begin{proposition}[Refitting on a frozen trajectory]
\label{prop:frozen}
If a refitted grid $\mathcal{G}_2$ minimizes the weighted error over a fixed trajectory $\Wplus_1$ such that $\Phi(\mathcal{G}_2 \mid \Wplus_1) \le \Phi(\mathcal{G}_1 \mid \Wplus_1)$, then:
\begin{equation}
\Phi(\mathcal{G}_2 \mid \Wplus_1) \le \mathcal{L}(\mathcal{G}_1).
\end{equation}
\end{proposition}

Proposition~\ref{prop:frozen} identifies the trajectory as the tensor on which the objective is evaluated. It concerns a frozen trajectory and is not a guarantee for the rerun.
A second pass with $\mathcal{G}_2$ produces a new trajectory $\Wplusp \coloneqq \Wplus(\mathcal{G}_2)$, and since $z \mapsto \operatorname{dist}(z, \mathcal{G})$ is 1-Lipschitz, Minkowski's inequality in the $D$-weighted norm (the norm that weights column $k$'s
squared entries by $d_k$ before summing, the same weights as in the loss
\eqref{eq:loss}) gives
\begin{equation}
\sqrt{\mathcal{L}(\mathcal{G}_2)} \le \sqrt{\Phi(\mathcal{G}_2 \mid \Wplus)} + \big\Vert \Wplusp - \Wplus \big\Vert_D.
\label{eq:bound}
\end{equation}
This bound is loose in practice: on a replayed layer the trajectory moves
between passes by $0.5$--$1.3\sqrt{\mathcal{L}(\mathcal{G}_1)}$ in the $D$-norm, of the order of the loss itself, yet the refit lowers the true
objective in all four measured cells, by $0.6$--$10.8\%$
(Appendix~\ref{app:layer}). Whether $\mathcal{L}(\mathcal{G}_2) <
\mathcal{L}(\mathcal{G}_1)$ holds after the rerun is therefore an empirical
question, which \S\ref{sec:results} answers at scale.

\paragraph{Open-loop and closed-loop fitting.} A codebook fitted before the sweep is at best optimal in \emph{open loop} for values the engine does not round. The refit is inspired by a \emph{closed-loop} design \citep{khalil2001asymptotic}. We note that the rerun is a greedy sweep that moves the trajectory, and a refit can increase $\mathcal{L}$. In Proposition~\ref{prop:exact} of Appendix~\ref{app:closedloop}, we show that the second pass lowers $\mathcal{L}$ if and only if the change it makes to the quantized weights, $\widehat W(\mathcal{G}_2)-\widehat W(\mathcal{G}_1)$, is sufficiently aligned, in the $H$-weighted inner product, with the first-pass error $\Wstar-\widehat W(\mathcal{G}_1)$. In \S\ref{sec:method-twopass}, we add a decision rule to address this issue by keeping pass 2 only if $\mathcal{L}(\mathcal{G}_2)<\mathcal{L}(\mathcal{G}_1)$. In practice the rerun rarely undoes the refit: over $31{,}248$ layers the refitted codebook has the lower loss in $99.4\%$ (Appendix~\ref{app:rule}). The gain is largest at 2 bits because that is where the trajectory moves most: measured in squared norm, it is displaced $12$--$13$ times more than at 4 bits.

\paragraph{Weighting.}Equation~\eqref{eq:loss} weights column $k$ by the pivot
$d_k$, where $d_k = H_{kk} - h_k^{\top} H_{>k}^{-1} h_k$, and $h_k$ and $H_{>k}$ denote the blocks of $H$ for the columns rounded after $k$. Thus, $H_{kk}$ represents the marginal diagonal curvature, whereas $d_k$ is the corresponding conditional LDL decomposition pivot after accounting for the coupling to the remaining columns. Our implementation uses the simpler diagonal weight $\omega_j = H_{jj}$ of \eqref{eq:kmeans} as a deliberate approximation to the exact pivot-weighted objective. The condition of Proposition~\ref{prop:frozen} still holds for this refit on
the replayed layer: across the four (bit-width, block) cells we measure,
$\Phi(\mathcal{G}_2\mid\Wplus)/\mathcal{L}(\mathcal{G}_1)$ ranges from
$0.938$ to $0.994$, i.e.\ the surrogate loss decreases in every cell, as the
proposition guarantees. We test alternative codebook solvers --- different
column weightings, initializations, and $k$-means iteration budgets --- on
the same replayed layer in Appendix~\ref{app:layer}.

\subsection{Two-pass trajectory calibration (\method{})}
\label{sec:method-twopass}

\begin{figure}[t]
\centering
\includegraphics[width=0.72\linewidth]{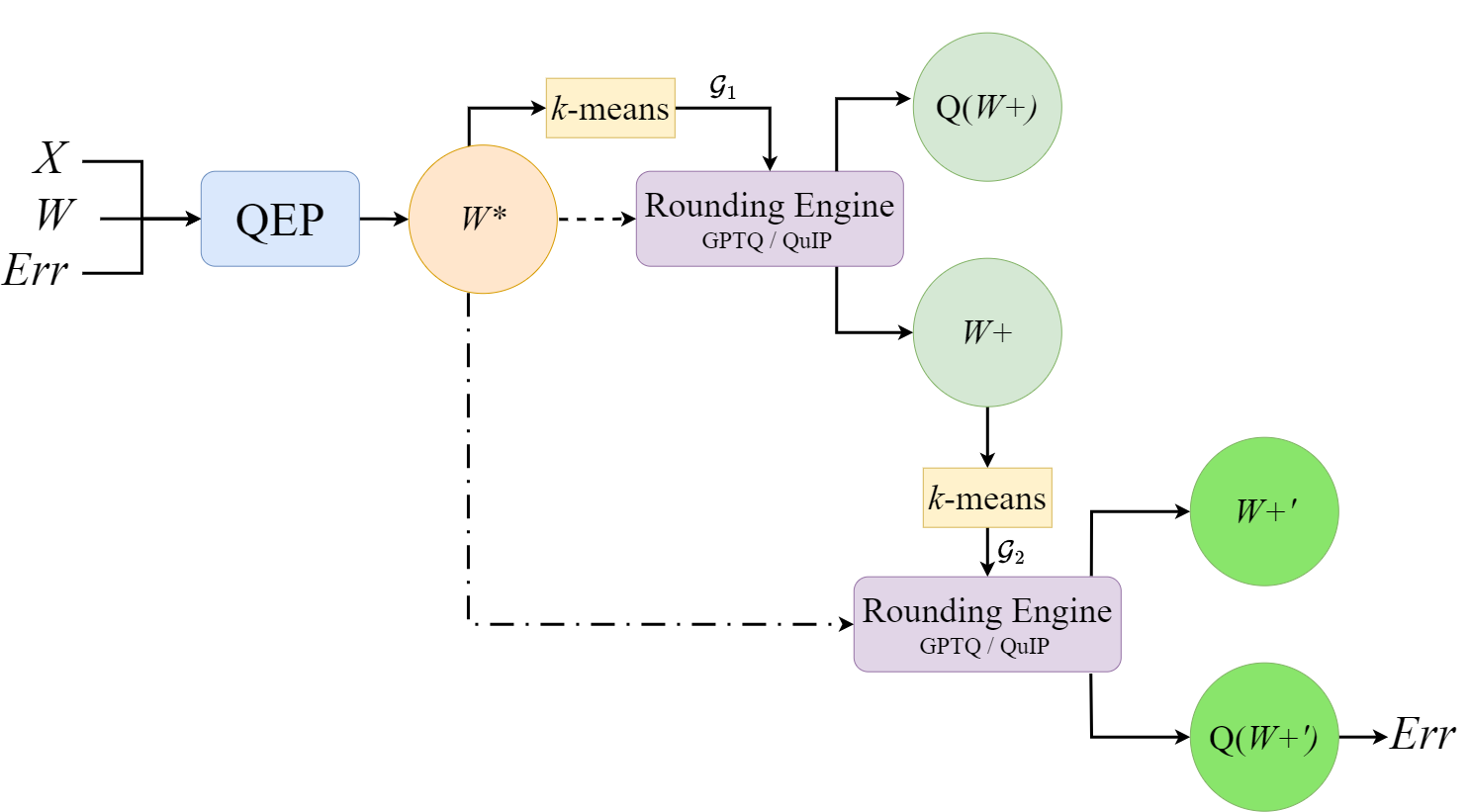}
\caption{\textbf{The two-pass pipeline.} Pass 1 records the trajectory $\Wplus$
produced by the engine and discards its quantized output. The grid is refitted
on $\Wplus$. Pass 2 restarts from the \emph{same} starting weights $\Wstar$
with the refitted grid $\mathcal{G}_2$. Only $\mathcal{G}_2$ is stored for
inference.}
\label{fig:pipeline}
\end{figure}

Motivated by \eqref{eq:loss}, \method{} fits the grid on the trajectory rather
than on the starting weights (Figure~\ref{fig:pipeline},
Algorithm~\ref{alg:2ptc}):
\begin{enumerate}
    \item \textbf{Starting point and initial grid.} The starting weights $\Wstar$ are computed once (QEP, $W \to \Wstar$), and an initial codebook $\mathcal{G}_1$ is fitted on $\Wstar$ with the weighted $k$-means in \eqref{eq:kmeans}.
    \item \textbf{Pass 1 (recording).} The engine runs with $\mathcal{G}_1$ and records the pre-rounding values, i.e.\ the trajectory $\Wplus$. Its quantized output is discarded, unless the rule below keeps it.
    \item \textbf{Refit.} The codebook is refitted on $\Wplus$ with the same weights, solver and initialization, resulting in $\mathcal{G}_2$.
    \item \textbf{Pass 2 (final).} The engine restarts from the \emph{same} starting weights $\Wstar$ with $\mathcal{G}_2$ and returns $\widehat{W} = Q_{\mathcal{G}_2}(\Wplusp)$.
    \item \textbf{Decision rule.} The layer keeps pass 2 only if $\mathcal{L}(\mathcal{G}_2)<\mathcal{L}(\mathcal{G}_1)$; otherwise it keeps the output and codebook of pass 1.
\end{enumerate}

\begin{algorithm}[t]
\caption{\methodlong{}.}
\label{alg:2ptc}
\begin{algorithmic}[1]
\REQUIRE weights $W$, calibration inputs $\hat{X}$, inherited error $\delta$ (QEP), bit-width $b$, $\operatorname{Engine}$ GPTQ or LDLQ
\STATE $\hat{H} \leftarrow \hat{X}\hat{X}^{\top}$;\quad
       $\Wstar \leftarrow W + \alpha\,W \delta\hat{X}^{\top} \hat{H}^{-1}$
       \hfill (starting weights, once)
\STATE $\omega \leftarrow \operatorname{diag}(\hat{H})$;\quad
       $\mathcal{G}_1 \leftarrow \operatorname{wkmeans}(\Wstar,\ \omega,\ 2^{b})$
       \hfill (initial grid on $\Wstar$)
\STATE $(\widehat W(\mathcal{G}_1),\ \Wplus) \leftarrow
     \operatorname{Engine}(\Wstar,\ \hat{H},\ \mathcal{G}_1)$
     \hfill (pass 1: trajectory kept)
\STATE $\mathcal{G}_2 \leftarrow
     \operatorname{wkmeans}(\Wplus,\ \omega,\ 2^{b})$ \hfill (refit on the trajectory)
\STATE $(\widehat W(\mathcal{G}_2),\ \cdot\,) \leftarrow
     \operatorname{Engine}(\Wstar,\ \hat{H},\ \mathcal{G}_2)$
     \hfill (pass 2: restart from the \emph{same} $\Wstar$)
\STATE \textbf{if} $\mathcal{L}(\mathcal{G}_2) \ge \mathcal{L}(\mathcal{G}_1)$ \textbf{then return} $\widehat W_1$, codebook $\mathcal{G}_1$ \hfill (decision rule)
\RETURN $\widehat W_2$, codebook $\mathcal{G}_2$
\end{algorithmic}
\end{algorithm}

\paragraph{Operational considerations.} The second pass does not quantize $\Wplus$ directly: it reruns the full sweep from $\Wstar$, so inter-column compensation is preserved and only the grid changes. Only $\mathcal{G}_2$ and the quantized indices are stored. Since $\mathcal{G}_2$ has the same size as $\mathcal{G}_1$ ($2^b$ levels per row), storage and inference are identical to those of a single-pass codebook, and the only cost is one additional offline pass per layer. Measured on the same node, \method{} takes $1.53$--$1.75\times$ the quantization time of the single pass (Appendix~\ref{app:timing}), since forward passes, Hessians and the QEP correction are already computed. We show that two passes suffice and an additional pass does not improve the results any further (Appendix~\ref{app:threepass}). With the decision rule, the returned codebook attains $\min\{\mathcal{L}(\mathcal{G}_1),\mathcal{L}(\mathcal{G}_2)\}$ on every layer, a guarantee on the layer objective rather than on perplexity.

\subsection{Applicability}
\label{sec:method-scope}

\method{} changes only the tensor that the grid is fitted on, so it can be used
on the fly with any engine that rounds column by column onto a learned
grid. We evaluate \method{} with GPTQ and LDLQ engines.

The effects of the second pass are most pronounced under three conditions: At 2 bits, each row has only four levels, so levels placed for the wrong distribution are the costliest to get wrong. A learned codebook can also move its levels to where the trajectory concentrates its mass, whereas a uniform grid can only widen its range to span the tails of $\Wplus$ distribution, which costs resolution everywhere. In our experiments, the uniform two-pass degrades sharply (Appendix~\ref{app:uniform-negative}). Finally, the refit is designed for per-channel codebooks. We do not recommend the second pass on top of group-wise codebooks ($g=128$), as shown in Appendix~\ref{app:g128}. The reason is structural: a group-wise grid is fitted when the sweep reaches its group, on already-compensated weights, as are block-scaled formats such as MXFP4 and NVFP4 \citep{rouhani2023microscaling,nvidia2025nvfp4}. That calibration costs metadata ($0.25$ bits per weight for a uniform grid with $g{=}128$, against $0.016$ for a per-channel codebook at 2 bits). At their actual storage, per-channel \method{} has substantially lower perplexity than the uniform $g{=}128$ grid in all 36 pairs at 2 bits and is $0.6$--$1.5\%$ worse at 4 bits (Appendix~\ref{app:pc-vs-g128}). \method{} is thus aimed at deployments in which model storage is the binding constraint.

\section{Experiments and results}
\label{sec:results}

We evaluate 2PTC experimentally on six open-source LLMs, across multiple bit-widths and both compensation engines (GPTQ and QuIP's LDLQ). Models, protocol, hyperparameters, hardware, and the validation of every component against its reference implementation are detailed in Appendix~\ref{app:setup}. A per-channel codebook stores $2^b$ half-precision values per row, an overhead of $0.016$, $0.031$ and $0.063$ bits per weight for $C=4096$ and $b=2,3,4$, respectively. Following \citet{arai2025qep}, the results are compared between configurations that share the same engine (RtN, GPTQ and QuIP, each with QEP). Perplexity is measured on WikiText-2, calibration uses C4, and every table cell is the mean of three calibration seeds. Paired statistics are computed at the (model, seed) level on runs sharing the calibration sample, with 95\% bootstrap confidence intervals (CIs) of the mean relative change and a one-sided Wilcoxon signed-rank test~\citep{wilcoxon1945}. Our method is labelled E8 (GPTQ) and Q8 (QuIP) in the appendix tables. This main configuration was fixed when the experimental grid was designed, before the ablations were run (Appendix~\ref{app:setup-protocol}).

\subsection{Main results}
\label{sec:results-2bit}

\begin{table}[t]
\caption{\textbf{Main results, per-channel} (WikiText-2 perplexity, mean of 3
seeds. We highlight the best-performing method per lane in bold). Lanes:
QEP+RtN, QEP+GPTQ, QEP+QuIP. ``+2P'' is the trajectory refit (\method{}).
Seed-level standard deviations for the 2-bit rows: Table~\ref{tab:main-std}
(Appendix~\ref{app:stats}).  Group-wise results: Appendix~\ref{app:g128}.
The remaining configurations --- engines run without QEP, the
LeanQuant-style grid, the fitting-target ladder, and the third-pass
refit --- are reported in full in Table~\ref{tab:giant-pc}
(Appendix~\ref{app:giant}).}
\label{tab:main}
\centering
\small
\setlength{\tabcolsep}{3.6pt}
\begin{tabular}{l r rr rrr rrr}
\toprule
 & & \multicolumn{2}{c}{QEP + RtN} & \multicolumn{3}{c}{QEP + GPTQ}
 & \multicolumn{3}{c}{QEP + QuIP} \\
\cmidrule(lr){3-4}\cmidrule(lr){5-7}\cmidrule(lr){8-10}
Model & FP16 & unif. & codebk & unif. & codebk & \textbf{+2P}
 & unif. & codebk & \textbf{+2P} \\
\input{tables/tab_main_pc.tex} 
\bottomrule
\end{tabular}
\end{table}

Table~\ref{tab:main} reports the per-channel perplexity on the Wikitext-2 dataset for every model, bit-width, and engine. Compared with the single-pass codebook of the same engine, \method{} lowers perplexity in all 24 cells at 2 and 3 bits (six models, two engines) and in 9 of the 12 cells at 4 bits, including all six experiments using GPTQ. The three remaining QuIP cells change by less than $0.1\%$, within run-to-run variability (Appendix~\ref{app:rule}). {\it The gain grows as the bit-width shrinks and peaks at the challenging setting of 2 bits}, where each row has only four levels, with perplexity improvement of $5$--$33\%$ when using GPTQ (Llama-2-13B: $13.09 \to 8.75$) and $3.5$--$8.6\%$ when using QuIP (Llama-3-8B: $17.40 \to 15.91$). Table~\ref{tab:stats} tests these differences seed by seed.

The baselines behave as expected. Learned codebooks outperform uniform grids in every cell \citep{kim2024squeezellm,zhang2025leanquant}, by up to ${\sim}6800\times$ in perplexity for the 2 bit setting, where uniform grids are unusable on every model except for the Llama-2-70B model when using QuIP. QuIP outperforms GPTQ on every model and bit-width. QEP itself lowers perplexity in 70 of the 72 single-pass cells where we ran the engines both with and without it (Table~\ref{tab:giant-pc}). Because of this consistent benefit, our main results always include QEP.

The perplexity gains carry over to zero-shot accuracy (Table~\ref{tab:zeroshot}). \method{} improves the average accuracy over ARC-Easy~\citep{clark2018arc}, PIQA~\citep{bisk2020piqa} and StoryCloze~\citep{mostafazadeh2016storycloze} in 11 of 12 model--engine pairs, by up to $9.4$ points: with GPTQ, Llama-2-13B climbs from $59.1\%$ with the single-pass codebook to $68.5\%$ (FP16: $79.3\%$). The only decrease is Llama-3-8B with QuIP ($65.1 \to 62.3$). With uniform grids, 2-bit accuracy stays close to chance ($42$--$49\%$, chance $41.7\%$) except for Llama-2-70B with QuIP ($58.0\%$), and the single-pass codebook recovers $45$--$87\%$ of the gap to FP16. Per-task results at every bit-width are in Appendix~\ref{app:zeroshot}.

\textbf{Discrepancy from the full-precision model.} Following \citet{dutta2024accuracy}, Table~\ref{tab:metrics} reports discrepancy metrics from a re-execution of both configurations (Appendix~\ref{app:setup-protocol}). At 2 bits \method{} lowers the KL divergence to the FP16 model by $18.0\%$ with GPTQ and $8.7\%$ with QuIP, raises top-1 agreement by $3.5$ and $1.3$ points and removes $2.9$ and $0.7$ points of flips (all $p<10^{-3}$). With GPTQ, KL also falls by $6$--$7\%$ at 3 and 4 bits, in all 36 pairs. With QuIP it falls by $1.2\%$ at 3 bits, and at 4 bits no metric moves (Appendix~\ref{app:metrics}).

Within the Llama-2 family, larger models tolerate 2-bit quantization better. With \method{}, the zero-shot gap to FP16 shrinks from $9.0$ points for the 7B model to $6.8$ for 13B and $2.6$ for 70B with QuIP ($11.4$, $10.8$ and $4.3$ with GPTQ). On Llama-2-70B, GPTQ perplexity improves from $70.1$ (uniform) to $6.13$ (single-pass codebook) to $5.81$ (\method{}). With QuIP, \method{} reaches $\mathbf{5.19}$, against $3.32$ for FP16. This is a 2-bit checkpoint of roughly $17.5$\,GB of nominal weight storage, and its zero-shot accuracy, $\mathbf{79.1}\%$, is within $0.2$ points of FP16 Llama-2-13B.

\begin{figure}[b]
\centering
\includegraphics[width=\linewidth]{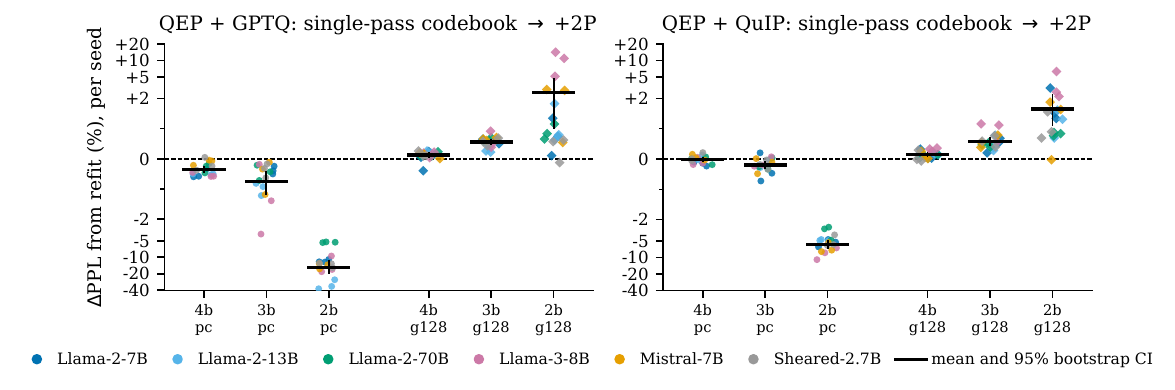}
\caption{\textbf{Effect of the refit per seed} (relative change in WikiText-2 perplexity from the single-pass codebook to \method{} in the same experiment group; symlog scale). Circles: per-channel; diamonds: $g{=}128$. Black: mean and 95\% bootstrap CI over the 18 pairs. The effect is largest at 2 bits per channel; with 128-column groups the refit yields slightly higher perplexity at every
width.}
\label{fig:refit-seeds}
\end{figure}

Table~\ref{tab:stats} compares \method{} with the same engine with a single-pass codebook, pair by pair (Figure~\ref{fig:refit-seeds} shows every pair). At 2 bits per channel the refit lowers perplexity in all 36 (model, seed) pairs: the mean change is $-15.5\%$ with GPTQ (95\% CI $[-19.8,-11.7]$) and $-5.7\%$ with QuIP ($[-6.7,-4.9]$); both are significant under a one-sided Wilcoxon signed-rank test ($p<10^{-4}$). At 3 and 4 bits the gains are smaller but systematic with GPTQ ($-0.75\%$ in 18 of 18 pairs and $-0.35\%$ in 17 of 18, both $p<10^{-4}$) and at 3 bits with QuIP ($-0.20\%$, 14 of 18, $p=0.001$). With QuIP at 4 bits the refit leaves perplexity unchanged ($-0.02\%$, $p=0.26$).

\begin{table}[t]
\begin{minipage}[t]{0.585\linewidth}
\caption{\textbf{Zero-shot accuracy at 2 bits, per-channel} (\% average of ARC-Easy, PIQA and StoryCloze. Mean of 3 seeds; chance ${\approx}41.7\%$; bold = best quantized method per experiment group). Per-task tables at all widths: Appendix~\ref{app:zeroshot}.}
\label{tab:zeroshot}
\centering
\footnotesize
\setlength{\tabcolsep}{2.2pt}
\begin{tabular}{l r rrr rrr}
\toprule
 & & \multicolumn{3}{c}{QEP + GPTQ} & \multicolumn{3}{c}{QEP + QuIP} \\
\cmidrule(lr){3-5}\cmidrule(lr){6-8}
Model & FP16 & unif. & codebk & \textbf{+2P} & unif. & codebk & \textbf{+2P} \\
\midrule
\input{tables/tab_zeroshot_lanes.tex} 
\bottomrule
\end{tabular}
\end{minipage}\hfill
\begin{minipage}[t]{0.395\linewidth}
\caption{\textbf{Ablating the fitting target.} WikiText-2 perplexity (mean over 6 models and 3 seeds, per-channel) when the \emph{only} change is the tensor the codebook is fitted on; $\omega$, codebook solver, engine, calibration and rotation are identical. Seed-level: Table~\ref{tab:ladder-stats}.}
\label{tab:ladder}
\centering
\footnotesize
\setlength{\tabcolsep}{2.5pt}
\begin{tabular}{l rrr r}
\toprule
bits & on $W$ & on $\Wstar$ & on $\Wplus$ & $\Wstar\!\to\!\Wplus$ \\
\input{tables/tab_ladder.tex} 
\bottomrule
\end{tabular}
\end{minipage}
\end{table}

\begin{table}[t]
\caption{\textbf{The refit at seed level}: single-pass codebook $\to$ \method{} in the same experiment group, per-channel. Each pair is one (model, seed) with the same calibration sample ($n=18$ per row). Mean relative change in WikiText-2 perplexity with 95\% bootstrap CI, median, range, and one-sided Wilcoxon signed-rank $p$ (H$_1$: refit lower). Group-wise ($g{=}128$) rows are shown in Table~\ref{tab:stats-g128}.}
\label{tab:stats}
\centering
\small
\setlength{\tabcolsep}{4pt}
\begin{tabular}{l r r r r r r r}
\toprule
bits & wins & mean $\Delta$ & 95\% CI & median & min & max & $p$ \\
\input{tables/tab_stats_pc.tex} 
\bottomrule
\end{tabular}
\end{table}

\begin{table}[t]
\caption{\textbf{Discrepancy from the FP16 model} (per-channel, mean of 6 models and 3 seeds): KL divergence and top-1 agreement of next-token distributions, flips of zero-shot answers, C4 perplexity. Seed-level: Table~\ref{tab:metrics-stats}.}
\label{tab:metrics}
\centering
\footnotesize
\setlength{\tabcolsep}{4.5pt}
\begin{tabular}{l l rr rr rr rr}
\toprule
 & & \multicolumn{2}{c}{KL $\downarrow$} & \multicolumn{2}{c}{top-1 (\%) $\uparrow$} & \multicolumn{2}{c}{flips (\%) $\downarrow$} & \multicolumn{2}{c}{C4 PPL $\downarrow$} \\
\cmidrule(lr){3-4}\cmidrule(lr){5-6}\cmidrule(lr){7-8}\cmidrule(lr){9-10}
lane & bits & codebk & \textbf{+2P} & codebk & \textbf{+2P} & codebk & \textbf{+2P} & codebk & \textbf{+2P} \\
\midrule
QEP + GPTQ & 4 & 0.052 & \textbf{0.049} & 91.4 & \textbf{91.7} & 3.66 & \textbf{3.52} & 7.575 & \textbf{7.557} \\
 & 3 & 0.152 & \textbf{0.143} & 84.9 & \textbf{85.5} & 6.22 & \textbf{5.81} & 8.217 & \textbf{8.169} \\
 & 2 & 1.074 & \textbf{0.880} & 59.4 & \textbf{62.9} & 20.0 & \textbf{17.1} & 15.68 & \textbf{13.83} \\
\addlinespace[2pt]
QEP + QuIP & 4 & 0.031 & 0.031 & 93.3 & 93.3 & 2.52 & \textbf{2.51} & 7.461 & \textbf{7.460} \\
 & 3 & 0.108 & \textbf{0.107} & 87.3 & \textbf{87.4} & 4.91 & \textbf{4.77} & 7.965 & \textbf{7.954} \\
 & 2 & 0.617 & \textbf{0.564} & 69.2 & \textbf{70.6} & 14.2 & \textbf{13.5} & 11.92 & \textbf{11.46} \\
\bottomrule
\end{tabular}
\end{table}

\subsection{Ablation studies}
\label{sec:ladder}

\textbf{Ablating the fitting target.} To isolate which weight tensor is responsible for 2PTC's perplexity improvement over a single-pass codebook, we hold the weights $\omega$, solver, engine, calibration and rotation fixed and change only the tensor the grid is fitted on (Table~\ref{tab:ladder}; seed-level statistics in Table~\ref{tab:ladder-stats}). Moving the fit from $W$ to the QEP-corrected $\Wstar$ yields no consistent improvement: the proposed method outperforms the baselines in at most 10 of 18 pairs at any width on either engine and is never significant ($p\ge0.08$). The largest mean change when applying the proposed method, $-9.3\%$ with GPTQ at 2 bits, comes from a minority of pairs (7 of 18 wins; CI $[-22.1,+1.0]$), and with QuIP at 2 bits perplexity increases slightly instead ($+1.5\%$). Moving the fit from $\Wstar$ to the trajectory $\Wplus$, in contrast, lowers perplexity at every width with GPTQ (17--18 of 18 pairs, $p<10^{-4}$) and at 2 and 3 bits with QuIP (18 and 14 of 18). Since $\Wstar$ differs from $W$ but fitting on it does not help, the gain is not explained by fitting on a more recently corrected tensor, it is specific to the trajectory. Nor does it require QEP: without it, the refit gains as much (Appendix~\ref{app:noqep}).

\paragraph{Ablating grid design: weighting and initialization.}
\label{sec:results-lean}
Our grid differs from LeanQuant's \citep{zhang2025leanquant} in two components, which we ablate one at a time inside our pipeline (Appendix~\ref{app:leanquant}, \ref{app:leanquant-pub}): the weighting, $(1/[H^{-1}]_{jj})^{p}$ instead of $\operatorname{diag}(H)_j$, and the initialization, equispaced instead of row quantiles. We implement the weighting with the hyperparameter $p=4$ as used in \citet{zhang2025leanquant}, and $p=3$. We call the result LeanQuant-style. Our $\operatorname{diag}(H)$ weighting is better at fixed initialization in all 18 model--width cells, and the refit destabilizes the LeanQuant-style grid: at 2 bits, \method{} outperforms the LeanQuant-style grid with two passes on every model with both engines (mean perplexity $14.6$ against $40.9$ with GPTQ, $9.8$ against $24.1$ with QuIP). The equispaced initialization, conversely, is better at fixed weighting in 17 of the 18 model--width cells (all six at 4 bits and at 3 bits, five of six at 2 bits). Layer losses locate the failure: on LeanQuant's grid as published the second pass has the \emph{higher} layer loss in $50$--$88\%$ of layers with GPTQ (Appendix~\ref{app:rule}); its refit minimizes a $d_j^{2}$-weighted objective, not the $d_j$-weighted one of \eqref{eq:loss}. In these layers the decision rule keeps the first pass.

\paragraph{Interaction between initialization and refit.} We also test our weighting with the equispaced initialization, keeping the refit (E16 in the appendix tables). This combination improves on our main configuration at 3--4 bits, winning all 12 model--width cells. The gain comes largely from a better single-pass grid. At 2 bits, the regime where the refit matters most, the two initializations tie with GPTQ (9 of 18 pairs, median $+0.1\%$, with two divergent E16 seeds) and our quantile initialization is better with QuIP (13 of 18 pairs). We therefore keep the pre-specified quantile initialization as the main configuration and report E16 as the best-performing variant at 3--4 bits.

\paragraph{Ablating the codebook solver budget.} \method{} calls the codebook solver
--- the weighted $k$-means that fits each row's levels --- twice: once to fit $\mathcal{G}_1$, and once more to fit $\mathcal{G}_2$ on the trajectory. So part of its gain might be related to the extra solver work rather than the trajectory. We test this on one layer (\texttt{mlp.gate\_proj} of Llama-2-7B, first and last blocks) by replaying the quantization and measuring the layer objective $\mathcal{L}$ of \eqref{eq:loss} directly (Appendix~\ref{app:layer}). At 2 bits, a single pass with 200 $k$-means iterations, five times the iterations of \method{}, changes $\mathcal{L}$ by at most $0.2\%$ because the 20-iteration solver has already converged, whereas the refit, in contrast, lowers $\mathcal{L}$ by $10.8\%$ and $1.3\%$ in the two blocks, and keeps that margin when both passes use 200 iterations. On this layer, the 2-bit gain is therefore not a solver-budget effect. At 4 bits the 20-iteration solver has not converged: a longer single pass lowers $\mathcal{L}$ more than the refit does, and with 200 iterations in both passes the refit still helps in the first block and ties in the last.

\paragraph{Ablating granularity.} Our main results use per-channel codebooks, whose storage overhead is negligible. With one codebook per 128 columns, which adds $0.5$ to $2$ bits per weight, the refit does not help: it raises perplexity slightly at every width ($+0.1\%$ to $+2.6\%$; Table~\ref{tab:stats-g128}). Such group-wise codebooks are in any case Pareto-dominated by per-channel codebooks with \method{} once storage is counted (Figure~\ref{fig:effbits}). Appendix~\ref{app:g128} reports the group-wise results in full and discusses a possible explanation.

\section{Conclusion}
\label{sec:conclusion}

Learned codebooks in compensation-based PTQ are fitted on the weights the engine starts from, while the engine rounds a trajectory of progressively compensated values. \method{} records that trajectory, refits the codebook on it, and reruns the same engine from the same starting point. The correction is simple, composes with inter-layer correction, and is free at inference. Its effect is largest where the grid is most constrained: for per-channel codebooks at 2 bits it lowers perplexity in every paired run, by $15.5\%$ with GPTQ and $5.7\%$ with LDLQ on average, and improves zero-shot accuracy in 11 of 12 model--engine pairs. The gains hold for KL divergence and flips, and a decision rule keeps every layer at or below its single-pass error. At 3 and 4 bits its gains are smaller but systematic with GPTQ, and at 3 bits with LDLQ. Controlled ablations attribute the gain to the trajectory itself rather than to a more corrected weight tensor, and the analysis identifies the trajectory as the argument of the engine's objective. Because \method{} changes only what the grid is fitted on, it can be applied as is to other column-wise engines; evaluating it there, with the LDL-prescribed weighting that already improves the objective at layer scale, and in combination with compensation-aware updates \citep{li2026rethinking} are natural next steps, as is a compensation-aware codebook design (Appendix~\ref{app:closedloop}).

\section{Limitations}
\label{app:limitations}

Our evaluation targets the 2-bit regime, where post-training quantization error is largest and codebook design therefore has the most room to help: learning a codebook on the observed compensation trajectory yields consistent gains precisely because the rounding error it must absorb is large (\S\ref{sec:results-2bit}). At 3 and 4 bits that error is already small, so a better-fitted grid has correspondingly less to correct, and the improvement shrinks accordingly---vanishing with QuIP at 4 bits. The same reasoning explains why grouped codebooks ($g{=}128$) and a uniform, non-learned grid are not suitable substitutes: neither can represent the trajectory's structure finely enough for a correction to matter (Appendices~\ref{app:g128}, \ref{app:uniform-negative}). The decision rule guarantees the layer objective, not perplexity, and \method{} is not evaluated on block-scaled formats or on GPTVQ's codebooks (Appendix~\ref{app:gptvq}).

\section*{LLM Usage Statement}
In this work, we used generative AI (large language model) assistants for writing and debugging the code used in our experiments, for drafting and editing prose, and for reviewing experimental results. All LLM-generated code was verified and tested by the authors, and all experimental design decisions, result interpretation, and final text were reviewed by the authors and are their responsibility. No LLM is an author of this work. We take responsibility for the final content of this work, including text, claims, and artifacts produced with the aid of generative AI.

\section*{Reproducibility Statement}
We describe the full experimental protocol — models, calibration and evaluation datasets, hyperparameters, and hardware — in Appendix~\ref{app:setup}, with all hyperparameters and random seeds listed in Table~\ref{tab:hyper} (Appendix~\ref{app:implementation}). Every component of our implementation is validated against its reference implementation in the same appendix. Calibration seeds are fixed and reported per configuration, but bitwise reproducibility across independent executions does not hold, since the weighted $k$-means uses non-deterministic GPU kernels (Appendix~\ref{app:setup}). The paired statistics we report for every comparison (bootstrap confidence intervals and Wilcoxon tests) are computed across independent executions and therefore already include this variability. The code is available at \url{https://github.com/JosepPeiro/2PTC}.

\section*{Acknowledgments}
The authors would like to thank Bror Johannes Tidemand Ruud for helpful discussions. This work was supported by a summer internship from UiO: Energy and Environment, the Research Council of Norway through FRIPRO Grant under project number 356103 and its Centres of Excellence scheme, Integreat -- Norwegian Centre for knowledge-driven machine learning under project number 332645. The computations were performed on resources provided by Sigma2 -- the National Infrastructure for High-Performance Computing and Data Storage in Norway.

\bibliography{references,references_camera_ready}
\bibliographystyle{iclr2027_conference}

\clearpage
\appendix

\input{appendix_camera_ready.tex}

\end{document}

%% file: tables/tab_main_pc.tex
\midrule
\multicolumn{10}{l}{\textit{4-bit}}\\[1pt]
Llama-2-7B & 5.472 & 6.012 & 5.752 & 5.964 & 5.717 & \textbf{5.689} & 5.719 & 5.634 & \textbf{5.625} \\
Llama-2-13B & 4.884 & 5.166 & 5.134 & 5.114 & 5.110 & \textbf{5.084} & 5.071 & \textbf{5.004} & 5.005 \\
Llama-2-70B & 3.321 & 3.624 & 3.505 & 3.569 & 3.497 & \textbf{3.487} & 3.529 & 3.426 & \textbf{3.425} \\
Llama-3-8B & 6.136 & 7.967 & 6.906 & 10.17 & 6.791 & \textbf{6.754} & 6.834 & 6.535 & \textbf{6.530} \\
Mistral-7B & 5.252 & 5.868 & 5.520 & 5.537 & 5.491 & \textbf{5.485} & 5.444 & \textbf{5.368} & 5.371 \\
Sheared-2.7B & 6.906 & 7.411 & 7.203 & 7.289 & 7.155 & \textbf{7.141} & 7.153 & \textbf{7.064} & 7.068 \\
\midrule
\multicolumn{10}{l}{\textit{3-bit}}\\[1pt]
Llama-2-7B & 5.472 & 17.31 & 6.241 & 8.236 & 6.202 & \textbf{6.178} & 6.933 & 6.061 & \textbf{6.041} \\
Llama-2-13B & 4.884 & 7.521 & 5.587 & 6.259 & 5.509 & \textbf{5.455} & 5.940 & 5.308 & \textbf{5.299} \\
Llama-2-70B & 3.321 & 5.645 & 3.845 & 4.732 & 3.838 & \textbf{3.821} & 4.446 & 3.713 & \textbf{3.706} \\
Llama-3-8B & 6.136 & 86.73 & 8.626 & 38.39 & 8.310 & \textbf{8.161} & 9.973 & 7.518 & \textbf{7.509} \\
Mistral-7B & 5.252 & 10.02 & 6.069 & 7.351 & 6.001 & \textbf{5.968} & 6.428 & 5.713 & \textbf{5.702} \\
Sheared-2.7B & 6.906 & 12.35 & 7.817 & 9.234 & 7.704 & \textbf{7.676} & 8.362 & 7.521 & \textbf{7.507} \\
\midrule
\multicolumn{10}{l}{\textit{2-bit}}\\[1pt]
Llama-2-7B & 5.472 & $1.2{\times}10^{5}$ & 18.80 & 5\,732 & 11.95 & \textbf{10.55} & 723.8 & 10.08 & \textbf{9.534} \\
Llama-2-13B & 4.884 & 84\,299 & 124.8 & 2\,375 & 13.09 & \textbf{8.754} & 94.90 & 7.942 & \textbf{7.561} \\
Llama-2-70B & 3.321 & 25\,999 & 8.094 & 70.09 & 6.131 & \textbf{5.807} & 16.50 & 5.381 & \textbf{5.192} \\
Llama-3-8B & 6.136 & $7.2{\times}10^{5}$ & 438.6 & $2.8{\times}10^{5}$ & 41.18 & \textbf{34.93} & 3\,262 & 17.40 & \textbf{15.91} \\
Mistral-7B & 5.252 & 53\,808 & 42.70 & 1\,622 & 15.83 & \textbf{13.54} & 61.68 & 9.366 & \textbf{8.729} \\
Sheared-2.7B & 6.906 & $1.2{\times}10^{5}$ & 27.43 & 1\,389 & 16.58 & \textbf{14.29} & 93.92 & 12.37 & \textbf{11.73} \\

%% file: tables/tab_zeroshot_lanes.tex
Llama-2-7B & 77.4 & 43.7 & 64.6 & \textbf{66.0} & 45.9 & 67.9 & \textbf{68.4} \\
Llama-2-13B & 79.3 & 42.5 & 59.1 & \textbf{68.5} & 48.8 & 71.9 & \textbf{72.5} \\
Llama-2-70B & 81.7 & 49.1 & 76.7 & \textbf{77.4} & 58.0 & 78.7 & \textbf{79.1} \\
Llama-3-8B & 79.6 & 42.2 & 63.4 & \textbf{63.5} & 43.2 & \textbf{65.1} & 62.3 \\
Mistral-7B & 80.3 & 43.5 & 63.8 & \textbf{66.1} & 47.9 & 70.5 & \textbf{71.2} \\
Sheared-2.7B & 72.8 & 44.4 & 58.1 & \textbf{60.0} & 46.0 & 62.3 & \textbf{63.2} \\

%% file: tables/tab_ladder.tex
\midrule
\multicolumn{5}{l}{\textbf{GPTQ}}\\[1pt]
4 & 5.630 & 5.627 & \textbf{5.607} & $-0.36\%$ \\
3 & 6.264 & 6.261 & \textbf{6.210} & $-0.81\%$ \\
2 & 21.646 & 17.462 & \textbf{14.645} & $-16.14\%$ \\
\midrule
\multicolumn{5}{l}{\textbf{QuIP}}\\[1pt]
4 & 5.504 & 5.505 & \textbf{5.504} & $-0.02\%$ \\
3 & 5.971 & 5.972 & \textbf{5.961} & $-0.19\%$ \\
2 & 10.229 & 10.423 & \textbf{9.775} & $-6.22\%$ \\

%% file: tables/tab_stats_pc.tex
\midrule
\multicolumn{8}{l}{\textbf{QEP + GPTQ}}\\[1pt]
4 & 17/18 & -0.35\% & [-0.44, -0.26] & -0.41\% & -0.59\% & +0.05\% & $<\!10^{-4}$ \\
3 & 18/18 & -0.75\% & [-1.18, -0.44] & -0.46\% & -3.74\% & -0.11\% & $<\!10^{-4}$ \\
2 & 18/18 & -15.47\% & [-19.83, -11.70] & -13.11\% & -37.91\% & -5.21\% & $<\!10^{-4}$ \\
\midrule
\multicolumn{8}{l}{\textbf{QEP + QuIP}}\\[1pt]
4 & 10/18 & -0.02\% & [-0.08, +0.03] & -0.02\% & -0.23\% & +0.21\% & $0.261$ \\
3 & 14/18 & -0.20\% & [-0.30, -0.09] & -0.20\% & -0.73\% & +0.21\% & $0.001$ \\
2 & 18/18 & -5.71\% & [-6.65, -4.87] & -5.25\% & -10.92\% & -2.76\% & $<\!10^{-4}$ \\

%% file: appendix_camera_ready.tex
\section{Experimental setup and implementation}
\label{app:setup}
\label{app:validation}

\subsection{Protocol, models and reporting}
\label{app:setup-protocol}

\textbf{Protocol.} Calibration always uses C4 \citep{raffel2020c4} (128
sequences of 2048 tokens \citep{hubara2021accurate}); evaluation uses
WikiText-2 perplexity \citep{merity2017wikitext} with the standard
2048-token sliding evaluation, and zero-shot accuracy on ARC-Easy
\citep{clark2018arc}, PIQA \citep{bisk2020piqa} and StoryCloze
\citep{mostafazadeh2016storycloze}. Calibration and evaluation data are never
drawn from the same corpus.

\textbf{Models and grid.} Llama-2-7B/13B/70B \citep{touvron2023llama2},
Llama-3-8B \citep{grattafiori2024llama3}, Mistral-7B \citep{jiang2023mistral}
and Sheared-LLaMA-2.7B \citep{xia2024sheared}. All are released in 16-bit
precision except Sheared-LLaMA-2.7B, whose published checkpoint is
\texttt{float32}; we include it so that the conclusions are not drawn
exclusively from checkpoints that have been through a half-precision cast. It
is also the only pruned-and-retrained model in the set, and the smallest.
Bit-widths and granularities: $b\in\{4,3,2\}$, per-channel and group-wise
($g{=}128$), three calibration seeds per configuration. Every table cell is
the \textbf{mean over the three seeds}; paired statistics are computed at the
(model, bits, granularity, seed) level.

\textbf{Statistics.} For a comparison between two configurations $a\to b$, a
pair is one (model, seed) cell run with the same calibration sample, and the
statistic is the relative change $100\,(\ppl_b-\ppl_a)/\ppl_a$. We report the
number of pairs in which $b$ is lower, the mean relative change with a 95\%
percentile-bootstrap confidence interval ($20{,}000$ resamples over the pairs),
the median and range, and the one-sided Wilcoxon signed-rank $p$-value for
$\ppl_b<\ppl_a$. With six models and three seeds there are $n=18$ pairs per (engine, bits,
granularity) row, fewer when a member of a pair has no finite perplexity or
did not complete, in which case $n$ is reported; ``wins'' alone is not a test,
which is why the interval is the primary quantity. The two members of a pair share the
calibration sample but are independent executions of the $k$-means, so the
intervals include its GPU non-determinism.

\textbf{Additional experiments.} A second campaign uses the same models, seeds, calibration samples and hyperparameters. It re-executes the single-pass codebook and \method{} in both lanes, runs \method{} with the decision rule, measures quantization time, and runs GPTVQ; each quantized model is compared with the FP16 model, following \citet{dutta2024accuracy}. \emph{KL} is the mean over positions of $D_{\mathrm{KL}}(P_{\mathrm{FP16}}\,\Vert\,P_{q})$ between the next-token distributions over the full vocabulary, on 16 windows of 2048 tokens of the WikiText-2 test set ($32{,}752$ predictions); \emph{top-1 agreement} is the share of those positions on which the quantized model predicts the token the FP16 model predicts; \emph{flips} is the share of zero-shot questions whose correctness differs between the two models, averaged over ARC-Easy, PIQA and StoryCloze; \emph{C4 perplexity} uses 256 windows of the C4 validation split. No configuration was selected or tuned on any of these quantities, and the decision rule uses calibration data only. Because the campaign is an independent set of executions, its WikiText-2 perplexities (Table~\ref{tab:rule-means}) are close to those of Table~\ref{tab:main} but not identical; the tables of the body report the main campaign, and Appendix~\ref{app:revision} reports the second.

\textbf{Lanes.} Following QEP's reporting style, we organize comparisons as
\emph{lanes} --- RtN, GPTQ and QuIP, each preceded by the QEP correction --- and
ask what each ingredient contributes \emph{within} a lane. GPTQ and QuIP are
also run without QEP, single-pass (cases E3, E4, Q3 and Q4 in
Table~\ref{tab:giant-pc}) and, as an ablation, with the refit (E8-noQEP and
Q8-noQEP, Appendix~\ref{app:noqep}); every other configuration of \method{},
including the main one, is run with QEP. Cross-lane statements are made only
when explicitly marked as such.

\textbf{Effective bits.} Comparisons account for parameter storage:
$\text{bits}_{\text{eff}} = b + \text{overhead}$. A per-channel codebook
stores $2^{b}$ half-precision values per row of $C$ weights, i.e.\ $2^{b}\cdot
16/C$ bits/weight: $0.016$, $0.031$ and $0.063$ at $b=2,3,4$ for $C=4096$.
Group-wise codebooks store the same $2^{b}$ values per 128 weights: $0.5$,
$1.0$ and $2.0$ bits/weight, the basis of Appendix~\ref{app:g128}.

\textbf{Naming convention.} Configurations are labelled with a short code:
\textbf{E$n$} for cases built on the GPTQ engine and \textbf{Q$n$} for cases
built on QuIP's LDLQ, with matching numbers denoting the same configuration on
the two engines up to 11; Q12 and Q13 are the QuIP counterparts of E15 and E16.
\textbf{E8 and Q8 are our method} --- QEP, a learned codebook, and the trajectory refit. Rows added as further ablations keep the number of the configuration they modify and carry a suffix instead of a new number: \mbox{-noQEP} disables the QEP correction (E8-noQEP, Q8-noQEP), and the superscript p4 replaces the LeanQuant-style weighting by LeanQuant's weighting as published (E10$^{\mathrm{p4}}$, E11$^{\mathrm{p4}}$, E13$^{\mathrm{p4}}$, Q10$^{\mathrm{p4}}$, Q11$^{\mathrm{p4}}$). The tag names the published exponent, but the weight is a different quantity, not the same one at another exponent (Appendix~\ref{app:implementation}). Tables~\ref{tab:giant-pc} and~\ref{tab:giant-g128} list every code with its description; the suffixed rows are per-channel only.

\textbf{Pre-specification.} The 18 cases of the grid (E1--E12, Q3--Q8), and
E8/Q8 as the main configuration, were fixed when the grid was designed. The
LeanQuant decomposition (E13, E14, Q10, Q11, and E16, Q13 with the equispaced
initialization) and the ladder (E15, Q12) were added afterwards as ablations,
and the rows without QEP and with LeanQuant's weighting as published (\mbox{-noQEP},
p4) after these; the main configuration was not changed in response to any
of them (\S\ref{sec:results-lean}). The tables of the body report \method{} without the decision rule of \S\ref{sec:method-twopass}; Appendix~\ref{app:rule} reports it with the rule, which changes the result only marginally.

\textbf{Validation, in three separate senses.} (i)~\emph{Equivalence with the
reference}: the GPTQ engine is an adaptation of the reference implementation
whose only change is a pluggable rounding step, and with uniform rounding its
output is bit-identical to that reference (largest absolute difference over
all weights exactly zero); the same holds for the uniform quantizer, the RtN
path and the two-pass wrapper. The QuIP rotation is orthogonal to
$3{\times}10^{-7}$ and round-trips $W$ to $2.9{\times}10^{-6}$, and the batched
zero-shot evaluator agrees with its unbatched reference to $0.0$ on all 11
tasks; 126 numerical and zero-shot checks pass. (ii)~\emph{Determinism of the
replay}: given the stored $\Wstar$, codebooks and $H^{-1}$, a GPTQ pass can be
replayed offline exactly (Appendix~\ref{app:histograms}). (iii)~\emph{Bitwise
reproducibility across independent runs}: this does \emph{not} hold, because
the weighted $k$-means uses non-deterministic GPU kernels; the paired statistics
of \S\ref{sec:results} are computed across independent executions and include
this variability.

\subsection{Implementation details and hyperparameters}
\label{app:implementation}

\textbf{Codebase.} The pipeline is built directly on the reference QEP
codebase, which itself extends the GPTQ reference implementation. The
quantization engine keeps the reference GPTQ helper unchanged in every
numerical respect --- same Hessian damping (1\% of the mean diagonal), same
Cholesky factorization, same block size (128 columns) --- and modifies only
the rounding step, which becomes pluggable (uniform, codebook, or
codebook-with-refit). The GPTQ Hessian factorization is performed in FP32 throughout. And the QEP correction $W\to\Wstar$ ($\alpha=\tfrac12$,
\texttt{mlp.down\_proj} exempt) is called from the reference implementation
unchanged.

\textbf{Weighted $k$-means (per row).} Initialization by empirical quantiles
of the row; assignment by \texttt{searchsorted} against level midpoints;
update by $\omega$-weighted means; empty clusters retain their level; all rows
of a layer solved in parallel on GPU; at most 20 iterations, stopping earlier
when the levels change by less than a relative $10^{-6}$. Weights
$\omega_j=H_{jj}$. The same solver, with the same budget, fits $\mathcal{G}_1$
and $\mathcal{G}_2$; Appendix~\ref{app:layer} examines what a larger budget
buys at layer scale.

\textbf{LeanQuant grids.} LeanQuant \citep{zhang2025leanquant} initializes the
$k$-means on $2^{b}$ equispaced points over the row's range and weights it by
an OBS loss-error term raised to a power $p$. We implement that weight in two
forms, which are different quantities, not one weight at two exponents; both
are computed from the same damped $H$ the engine factorizes, in the engine's
coordinates. \emph{LeanQuant-style} (E10, E11, E13, Q10, Q11) follows their
Eq.~(6) as written, $\omega_j=(1/[H^{-1}]_{jj})^{p}$ with $p=3$, where
$1/[H^{-1}]_{jj}=H_{jj}-h_{-j}^{\top}H_{-j}^{-1}h_{-j}$ is the curvature of
column $j$ once \emph{all} other columns have compensated ($h_{-j}$ and
$H_{-j}$ being the blocks of $H$ for the other columns). \emph{As published}
(the p4 rows) follows their Algorithm~1, which evaluates the weight on the
Cholesky factor of the damped $H^{-1}$ that GPTQ uses,
$\omega_j=[\mathrm{chol}(H^{-1})]_{jj}^{-p}$ with their $p=4$. Since
$[\mathrm{chol}(H^{-1})]_{jj}^{-2}=d_j$, the pivot of \eqref{eq:loss}
(Appendix~\ref{app:layer}), this weight is $d_j^{2}$: the curvature of column
$j$ once only the columns rounded \emph{after} it have compensated, squared. We
did not run the released code; the comparisons in
Appendices~\ref{app:leanquant} and~\ref{app:leanquant-pub} are between
components implemented in our pipeline.

\textbf{QuIP incoherence.} Random butterfly orthogonal matrices $U,V$ are
constructed on GPU, and the rounding step reuses the validated GPTQ engine,
which is exact since LDLQ generalizes GPTQ. Two deliberate, documented
differences from the reference QuIP code: $\operatorname{diag}(W^{\top}W)$ is
computed as $\sum_r (W\odot W)_{r\cdot}$ (identical result, avoids a
$3.3$\,GB allocation on the 70B), and rounding uses our per-row quantizer
rather than the global $2.4\cdot\mathrm{rms}$ scale of the reference
\texttt{qfn=b}. The codebook is fitted, and the trajectory recorded, in the
rotated coordinates in which LDLQ runs; the analysis of \S\ref{sec:theory} is
written for the GPTQ/LDLQ update in whatever coordinates the engine operates,
and we make no claim about invariance of the codebook itself under the
rotation. In the ladder experiments the original $W$ travels through the
\emph{same} rotation as $\Wstar$, so that the comparison isolates the fitting
target.

\textbf{Numerical precision.} The 70B is quantized in \texttt{bfloat16}: in
\texttt{float16} the calibration forward overflows at 80 layers and produces
\texttt{nan}. All other models use \texttt{float16}. Hessian and activation
statistics therefore differ in precision between the 70B and the rest, and we
have not checked whether any of the scale trend in Table~\ref{tab:main} is
attributable to that.

\textbf{Calibration and evaluation.} C4, 128 sequences $\times$ 2048 tokens,
with seeds 2026, 1530 and 2307 controlling the calibration sample; WikiText-2
perplexity with the standard sliding evaluation; zero-shot scoring with a
batched length-normalized evaluator.

\textbf{Hardware and cost.} Every cell runs as an independent job on a single NVIDIA GH200 Grace Hopper Superchip with a 96 GB HBM3 Hopper GPU with 8 CPU cores; host memory 96\,GB for the 7--8B
models, 128\,GB for the 13B and 360\,GB for the 70B. A job quantizes one
(model, width, granularity, seed) cell with all the cases of its family,
reloading the model for each case so that case order cannot influence the
result. Wall-clock is 1--7 hours per job for the 7--13B models and up to 24
hours for the 70B. The complete grid is ${\sim}650$ jobs; this is the cost of
the \emph{ablation}, not of the method, which costs two engine passes. Table~\ref{tab:timing} gives the quantization time of the method alone.

\begin{table}[h]
\caption{Hyperparameters (identical across all lanes unless stated).}
\label{tab:hyper}
\centering
\small
\begin{tabular}{l l}
\toprule
Hessian damping & 1\% of mean diagonal \\
GPTQ block size & 128 columns \\
QEP $\alpha$ & $\tfrac{1}{2}$ (\texttt{down\_proj} exempt) \\
Calibration & C4, 128 seq.\ $\times$ 2048 tokens \\
Seeds & 2026, 1530, 2307 \\
$k$-means weight $\omega$ & $\operatorname{diag}(H)$ \\
$k$-means init / budget & row quantiles (LeanQuant-style cases: equispaced) / 20 iterations \\
LeanQuant-style weight exponent & $p = 3$ or $p=4$ (specified) \\
Bit-widths / granularity & $\{4,3,2\}$ / per-channel and $g{=}128$ \\
\bottomrule
\end{tabular}
\end{table}

\section{Extended related work}
\label{app:related}

\textbf{Quantization beyond post-training weight compression.} This paper quantizes
the weights of a trained model, once and after training. Quantization is equally
central to communication-efficient distributed training, where the quantized
quantities are stochastic gradients or other vectors that workers exchange at
every iteration. For data-parallel SGD, NUQSGD \citep{ramezanikebrya2021nuqsgd}
quantizes normalized gradient coordinates onto nonuniformly spaced levels, with
provable variance and communication guarantees, and ALQ and AMQ
\citep{faghri2020adaptive} adapt the quantization levels during training, because
the statistics of the gradients change as training progresses. Quantized
communication has also been developed for distributed monotone variational
inequalities, which include min--max problems such as the training of generative
adversarial networks: Q-GenX \citep{ramezanikebrya2023distributed} is a quantized
generalized extra-gradient method with optimal complexity and communication
guarantees, and QODA \citep{nguyen2025layerwise} combines optimistic dual
averaging with a layer-wise quantization that adapts to the heterogeneity across
layers and to its evolution over training. Layer-wise adaptivity is also the
focus of GenComp \citep{duric2027gencomp}, which compresses gradients with a
layer-wise adaptive scheme and generalized error estimation. The quantizers of
NUQSGD, ALQ, AMQ, Q-GenX and QODA are unbiased and stochastic, whereas the
rounding in compensation-based PTQ is deterministic; what they share with
\method{} is the principle that quantization levels should be
fitted to the distribution of the values actually quantized, which can drift away
from the distribution the levels were first designed for.

\textbf{Hessian-guided compression.} Second-order information has been used
to decide how to perturb a trained network since Optimal Brain Damage
\citep{lecun1989obd}, which prunes weights by a saliency computed from a
diagonal approximation of the Hessian; Optimal Brain Surgeon
\citep{hassibi1992obs} drops the diagonal assumption. Optimal Brain
Compression \citep{frantar2022obc} made that update tractable for layer-wise
post-training compression, and GPTQ \citep{frantar2023gptq} scaled it to LLMs
with a fixed column order, block-wise updates and a single Cholesky
factorization in place of repeated inversions. In parallel, AdaRound
\citep{nagel2020adaround} and AdaQuant \citep{hubara2021accurate} established
that nearest rounding is not optimal for the layer output; both predate the
LLM scale, but the small-calibration-set protocol they introduced
\citep{hubara2020improving} is the one we inherit.

\textbf{Incoherence processing.} QuIP \citep{chee2023quip} multiplies weights
and Hessian by random orthogonal matrices so that the largest entry is bounded
relative to the average and the outliers dominating the quantization error are
spread across coordinates. QuIP also introduces LDLQ, a rounding algorithm
derived from an LDL decomposition of the Hessian which provably generalizes
GPTQ; LDLQ is the second engine in our experiments, run with the incoherence
preprocessing that accompanies it. QuIP\# \citep{tseng2024quipsharp} obtains
the same guarantees with randomized Hadamard transforms at $O(n\log n)$ and
pairs them with $E_8$ lattice codebooks and end-to-end fine-tuning.

\textbf{Non-uniform grids.} SqueezeLLM \citep{kim2024squeezellm} fits a
per-row grid by $k$-means weighted by Fisher information and stores a small
set of extreme outliers separately in a dense-and-sparse decomposition.
LeanQuant \citep{zhang2025leanquant} keeps the weighted $k$-means but replaces
the Fisher weight by the OBS loss error raised to a power $p$ --- written
$(1/[H^{-1}]_{jj})^{p}$ in their Eq.~(6) and evaluated on the Cholesky factor
of $H^{-1}$ in their Algorithm~1 (Appendix~\ref{app:implementation}) --- and
initializes the $k$-means on an equispaced grid; the two are presented
together, and we separate them in Appendices~\ref{app:leanquant}
and~\ref{app:leanquant-pub}. VPTQ \citep{liu2024vptq} leaves the scalar setting altogether and quantizes vectors of weights jointly against a learned codebook, with fine-tuning of the
centroids and normalization layers; such vector quantizers are complementary
to the scalar grids we study. What all scalar codebook methods share, and what
we change, is that the grid is fitted on the weights the layer starts from.
Orthogonally, AWQ \citep{lin2024awq} protects salient channels by folding a
per-channel scale into the surrounding operations rather than by
compensating error.

\textbf{Inter-layer and intra-layer target drift.} GPTAQ \citep{li2025gptaq}
intervenes in the objective, minimizing
$\Vert WX-\widehat W\widehat X\Vert$ with the full-precision input on one side
and the quantized-model input on the other, so that the sweep compensates the
inherited error as it advances. \citet{li2026rethinking} observe that this is
not the only place the target drifts: at each step, GPTQ and GPTAQ align
against the output of the \emph{already compensated} weights rather than of
the original layer, and they add a compensation-aware term
$(W^{(0)}-W^{(q)})\widetilde X$ to the update, evaluated with uniform
group-wise ($g{=}128$) grids and composed with rotations. Their premise and
ours coincide --- the compensated weights are no longer the weights the
method was fitted for --- and the interventions are on different objects:
they correct what the update is aligned to, we refit the grid on the drifted
values. The two should compose; we have not measured the composition. QEP
\citep{arai2025qep} makes the inter-layer correction explicit and prior to
quantization: two activation streams, one clean and one quantized, are
propagated in parallel, and before the engine touches the layer QEP solves for
a corrected $\Wstar$ minimizing the layer output error given the error already
accumulated upstream. We build on QEP unchanged, taking $\Wstar$ as the
starting point of both engines and inheriting its lane-based reporting. Each
of these methods intervenes on the weights while the quantization grid stays
fixed and fitted in advance; \method{} leaves the weights alone and moves the
grid, and the ablation of the fitting target (\S\ref{sec:ladder}) separates the
two effects.

\textbf{Codebooks fitted during the sweep, and other families.} GPTVQ \citep{vanbaalen2024gptvq} extends GPTQ to non-uniform and vector quantization: the weights are split into groups of columns, the codebook of a group is initialized by a Hessian-weighted EM when the sweep reaches it --- on weights that already carry the compensation of the preceding groups --- and the centroids are updated afterwards with the assignments fixed. Fitting on arrival removes the mismatch \emph{between} groups at the price of one codebook per group; \emph{within} a group the codebook is still fitted before the values it rounds are final, which is the mismatch \method{} addresses for a whole row. The two are therefore complementary, and we compare them at equal protocol in Appendix~\ref{app:gptvq}. QTIP \citep{tseng2024qtip} combines incoherence processing with trellis-coded quantization: its codes are designed in advance for the approximately Gaussian weights that incoherence processing produces, so there is no data-fitted grid whose fitting target could be changed. AQLM \citep{egiazarian2024aqlm} represents groups of weights as sums of learned codewords, found by search and refined by fine-tuning. Neither method fits a scalar codebook on weights before a compensation sweep, so the change that \method{} makes has no counterpart in them: QTIP has no data-fitted grid, and AQLM's codewords are refined by fine-tuning after quantization. We therefore treat them as different families and do not compare with them.

\textbf{Closed-loop quantizer design.} A compensation sweep is a predictive quantizer: what is rounded at step $i$ is the weight plus a linear function of the earlier rounding errors. The design of such quantizers is known to be difficult precisely because of this loop: a codebook designed in open loop, on the unperturbed source, is mismatched to what the loop presents to it, and iterating the design in closed loop is guaranteed neither to be stable nor to converge \citep{khalil2001asymptotic}. \S\ref{sec:theory} and Appendix~\ref{app:closedloop} place \method{} in this picture: a refit inspired by closed-loop design, with a decision rule in place of a convergence guarantee.

\textbf{Group-wise and block-scaled formats.} Group-wise grids and the block-scaled formats MXFP4 and NVFP4 \citep{rouhani2023microscaling,nvidia2025nvfp4}, in which blocks of 32 or 16 elements share a scale on a fixed 4-bit floating-point grid, calibrate each group separately. Inside a compensation sweep such a grid can be computed when its group is reached, on already-compensated weights; \S\ref{sec:method-scope} and Appendix~\ref{app:pc-vs-g128} discuss why this leaves \method{} little to correct and what it costs in storage.

\textbf{Evaluating compressed models.} \citet{dutta2024accuracy} show that accuracy and perplexity can stay close to those of the uncompressed model while a substantial share of individual answers changes, and recommend discrepancy metrics --- KL divergence and flips --- alongside them. We report both, with top-1 agreement, in \S\ref{sec:results-2bit} and Appendix~\ref{app:metrics}.

\section{Layer-level analysis}
\label{app:theory-extra}

This appendix looks at single weight matrices. \S\ref{app:histograms} measures
what the two passes do to one matrix; \S\ref{app:propagation} derives, from
the layer-wise error bound of \citet{chee2023quip}, why the QEP correction
grows with depth; \S\ref{app:layer} replays both passes on the dumped matrix
under alternative codebook solvers, which is as far as this paper takes the
weighting question of \S\ref{sec:theory}. Everything here comes from one matrix
of one model, dumped from a single run: it makes the mechanism visible and
tests the alternatives at layer scale; the quantitative claims of the paper
rest on \S\ref{sec:results}.

\subsection{The four states of a weight matrix}
\label{app:histograms}

\begin{figure}[t]
\centering
\begin{subfigure}[t]{0.47\linewidth}
  \centering
  \includegraphics[width=\linewidth]{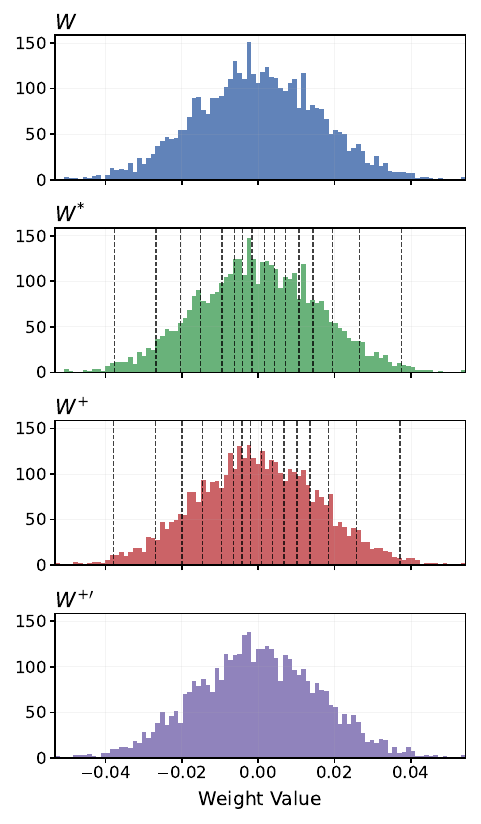}
  \caption{\textbf{Block 0} (channel 3795). The activations entering this block
  are exact, so QEP has almost nothing to correct: $\Wstar$ is a $1.1\%$
  displacement of $W$. The grid moves visibly between the two passes.}
\end{subfigure}
\hfill
\begin{subfigure}[t]{0.47\linewidth}
  \centering
  \includegraphics[width=\linewidth]{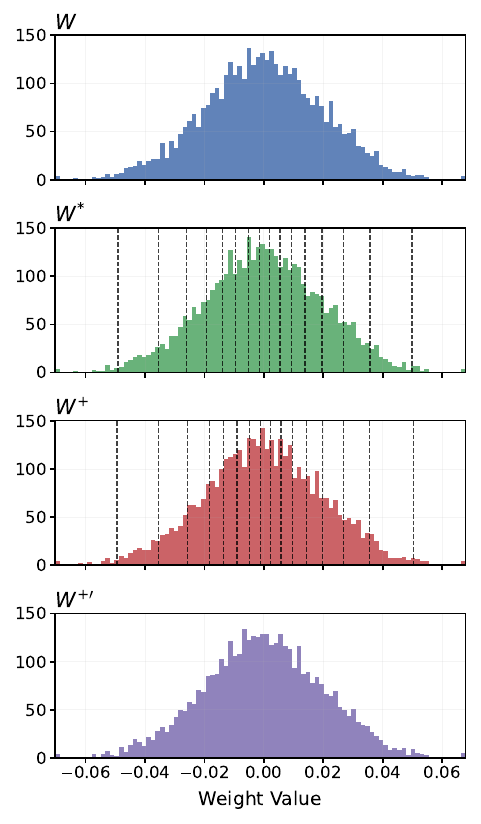}
  \caption{\textbf{Block 31} (channel 10900). Behind 31 already-quantized
  blocks, QEP has real inherited error to absorb and its displacement grows by
  $72\%$ while GPTQ's shrinks.}
\end{subfigure}
\caption{\textbf{The four states of a weight matrix, and the grids fitted on
them.} One output channel of \texttt{mlp.gate\_proj} in Llama-2-7B at 4 bits,
per-channel, first and last transformer block. From top to bottom: $W$;
$\Wstar$ with the 16 centroids of the first pass (dashed); $\Wplus$ with the
centroids of the second pass, refitted on $\Wplus$; and $\Wplusp$, on which no
grid is fitted. Both codebooks are the $H_{jj}$-weighted $k$-means the method
uses. To the eye the four distributions are almost the same --- variance
changes by at most $2.2\%$ --- yet the weights travel up to $10\%$ in relative
norm (Table~\ref{tab:hist-stats}).}
\label{fig:hist-states}
\end{figure}

We dump $W$, $\Wstar$ and $\Wplus$ --- and reconstruct a fourth state,
$\Wplusp$ --- for a single dense matrix of Llama-2-7B
(\texttt{mlp.gate\_proj}, $11008\times4096$, 4-bit per-channel codebook), at
the first and the last transformer block. Figure~\ref{fig:hist-states} plots
one output channel (the row whose $L_2$ norm is the median of the matrix, a
rule fixed before looking at any histogram); every number below is measured on
the full matrix.

\textbf{The moments barely move; the weights do.} Across both blocks no
variance changes by more than $2.2\%$, while relative displacements reach
$10.3\%$ (Table~\ref{tab:hist-stats}). The passes move individual weights, not
the ensemble --- the kind of change a second-order summary cannot see and a
codebook refit can exploit.

\textbf{The QEP correction is the only displacement that grows with depth.}
Every other quantity in Table~\ref{tab:hist-stats} shrinks between block 0 and
block 31. The QEP displacement goes from $1.07\%$ to $1.84\%$, as the bound of
\S\ref{app:propagation} predicts: the size of the correction is governed by
$\|W_l\delta_l\|$, and the inherited mismatch $\delta_l$ accumulates with
depth. The decay of the compensation displacement we report without
explanation; two blocks of one matrix establish no relationship between the
two trends.

\textbf{The refit is not a rescaling.} Averaged over all $11008$ channels, in
units of each channel's own $\sigma(\Wstar)$, the centroids move $4.86\%$
between the two passes at block 0 and $2.37\%$ at block 31. Scaling each
first-pass grid by its own $\sigma(\Wplus)/\sigma(\Wstar)$ --- the best a pure
dilation can do --- leaves $98\%$ of that movement in place ($4.74\%$ and
$2.33\%$). The second pass relocates levels rather than scaling them.

\textbf{Directions.} Define $\Delta_{\mathrm{QEP}}:=\Wstar-W$,
$\Delta_1:=\Wplus-\Wstar$, $\Delta_2:=\Wplusp-\Wstar$ and
$\Delta_{\mathrm{refit}}:=\Wplusp-\Wplus=\Delta_2-\Delta_1$, the last being the
tensor whose $D$-norm enters the bound \eqref{eq:bound}.
Table~\ref{tab:hist-angles} gives the angles between them. Every angle
involving $\Delta_{\mathrm{QEP}}$ lies between $88.9^{\circ}$ and
$91.8^{\circ}$: the inter-layer correction and the intra-layer sweep draw on
disjoint information ($\delta=X-\hat X$ on one side, this layer's rounding
errors propagated by $H^{-1}$ on the other) and move the weights in very
nearly orthogonal directions, which is consistent with their gains being
additive. The two passes, which share the sweep and differ only in the grid,
are $64^{\circ}$ and $51^{\circ}$ apart with $\|\Delta_2\|$ within $1\%$ of
$\|\Delta_1\|$: the refit changes the destination of the trajectory rather
than its length. We report these as measurements on one matrix and draw no
further geometric conclusion from them.

\begin{table}[!t]
\caption{\textbf{Moments and displacement of the four states.} Relative change
of the variance with respect to $W$ and relative $L_2$ displacement of each
step. ``channel'' is the single row plotted in Figure~\ref{fig:hist-states};
``matrix'' is the full $11008\times4096$ tensor (variance ratios on the
$2\times10^{6}$ entries retained by the dump, displacements and angles on
every weight).}
\label{tab:hist-stats}
\centering
\small
\begin{tabular}{l rr rr}
\toprule
& \multicolumn{2}{c}{block 0} & \multicolumn{2}{c}{block 31} \\
\cmidrule(lr){2-3}\cmidrule(lr){4-5}
& channel & matrix & channel & matrix \\
\midrule
$\operatorname{Var}(\Wstar)/\operatorname{Var}(W) - 1$   & $-0.01\%$ & $+0.28\%$ & $-0.40\%$ & $-0.56\%$ \\
$\operatorname{Var}(\Wplus)/\operatorname{Var}(W) - 1$   & $+1.61\%$ & $+2.22\%$ & $+0.05\%$ & $+0.03\%$ \\
$\operatorname{Var}(\Wplusp)/\operatorname{Var}(W) - 1$  & $+1.58\%$ & $+2.14\%$ & $+0.37\%$ & $-0.00\%$ \\
\midrule
$\|\Wstar - W\| / \|W\|$ \hfill (QEP)                    & $0.72\%$ & $1.07\%$ & $1.45\%$ & $1.84\%$ \\
$\|\Wplus - \Wstar\| / \|\Wstar\|$ \hfill (pass 1)       & $9.06\%$ & $9.93\%$ & $6.33\%$ & $6.09\%$ \\
$\|\Wplusp - \Wstar\| / \|\Wstar\|$ \hfill (pass 2)      & $9.06\%$ & $9.84\%$ & $6.42\%$ & $6.06\%$ \\
$\|\Wplusp - \Wplus\| / \|\Wplus\|$ \hfill (trajectory)  & $8.73\%$ & $10.35\%$ & $4.86\%$ & $5.23\%$ \\
\bottomrule
\end{tabular}
\end{table}

\begin{table}[!th]
\caption{\textbf{Angles between the elementary displacements}, in degrees, for
the same layer as Table~\ref{tab:hist-stats}. ``matrix'' uses the
$2\times10^{6}$ entries the dump retains for pairs involving $W$ (validated to
$0.13^{\circ}$ on the three pairs where the exact angle is available). The
last two rows follow from $\angle(\Delta_1,\Delta_2)$ and the norms.}
\label{tab:hist-angles}
\centering
\small
\begin{tabular}{l l rr rr}
\toprule
& & \multicolumn{2}{c}{block 0} & \multicolumn{2}{c}{block 31} \\
\cmidrule(lr){3-4}\cmidrule(lr){5-6}
angle & between & channel & matrix & channel & matrix \\
\midrule
$\angle(\Delta_{\mathrm{QEP}}, \Delta_1)$ & QEP and pass 1
  & $91.8^{\circ}$ & $88.9^{\circ}$ & $90.9^{\circ}$ & $91.0^{\circ}$ \\
$\angle(\Delta_{\mathrm{QEP}}, \Delta_2)$ & QEP and pass 2
  & $90.8^{\circ}$ & $89.1^{\circ}$ & $90.2^{\circ}$ & $90.9^{\circ}$ \\
$\angle(\Delta_{\mathrm{QEP}}, \Delta_{\mathrm{refit}})$ & QEP and the refit
  & $88.9^{\circ}$ & $90.2^{\circ}$ & $89.2^{\circ}$ & $89.9^{\circ}$ \\
$\angle(\Delta_1, \Delta_2)$ & the two passes
  & $58.1^{\circ}$ & $63.7^{\circ}$ & $44.9^{\circ}$ & $51.0^{\circ}$ \\
\midrule
\multicolumn{6}{l}{\textit{derived from the rows above}}\\[1pt]
$\angle(\Delta_1, \Delta_{\mathrm{refit}})$ & pass 1 and the refit
  & --- & $122^{\circ}$ & --- & $116^{\circ}$ \\
$\angle(\Delta_2, \Delta_{\mathrm{refit}})$ & pass 2 and the refit
  & --- & $59^{\circ}$ & --- & $65^{\circ}$ \\
\bottomrule
\end{tabular}
\end{table}

\textbf{Where $\Wplusp$ comes from, and what is exact.} Three of the four
states are dumped during quantization; $\Wplusp$ is reconstructed offline.
GPTQ is row-independent given the inverse Hessian --- the update
$W_{:,i:}\mathrel{-}=e\otimes H^{-1}_{i,i:}$ never mixes rows --- so $\Wstar$,
the codebooks and $H^{-1}$ suffice to replay a pass, and replaying pass~1 under
this procedure reproduces the stored $\Wplus$ bit for bit on both blocks. That
exactness is a property of the replay (deterministic arithmetic on stored
inputs), not of the pipeline (Appendix~\ref{app:setup-protocol}, sense~(iii)):
between two executions of the identical configuration the Hessian diagonal
moves by $0.2$--$0.4\%$ in median, and the centroid movements above are the
most sensitive quantity and should be read as magnitudes.

\subsection{Why the QEP correction grows with depth}
\label{app:propagation}

\textbf{Setup.} Consider an $L$-layer network $X_1=X$,
$X_{l+1}=\sigma_l(W_lX_l)$ and its quantized counterpart
$\widehat X_{l+1}=\sigma_l(\widehat W_l\widehat X_l)$, each $\sigma_l$
being $\gamma_l$-Lipschitz in the Frobenius norm, with end-to-end outputs
$f(X):=X_{L+1}$ and $h(X):=\widehat X_{L+1}$. Write
$\delta_l:=X_l-\widehat X_l$ for the inherited activation mismatch at the
input of layer $l$; it is zero at the embedding and grows as layers are
quantized. Let $\widehat H_l:=\widehat X_l\widehat X_l^{\top}$ and
$P_l:=\widehat X_l^{\top}\widehat H_l^{-1}\widehat X_l$, the orthogonal
projector onto the row space of $\widehat X_l$ (rank at most $C=4096$ inside
an $N=262{,}144$-dimensional token space in our setting). QEP replaces $W_l$
by $\Wstar_l=W_l+W_l\delta_l\widehat X_l^{\top}\widehat H_l^{-1}$, i.e.\ the
QEP update of \S\ref{sec:background} with $\alpha=1$ as in the derivations of
\citet{arai2025qep}; the practical $\alpha=\tfrac12$ scales the correction
without affecting the argument.

\textbf{What QEP removes.} Inserting $\pm\Wstar_L\widehat X_L$ into
$\|X_{L+1}-\widehat X_{L+1}\|\le\gamma_L\|W_LX_L-\widehat W_L\widehat X_L\|$
gives
\begin{equation}
\|X_{L+1}-\widehat X_{L+1}\|
 \le \underbrace{\gamma_L\|W_L\delta_L(I-P_L)\|}_{\text{inherited, after QEP}}
 + \underbrace{\gamma_L\|\Wstar_L\widehat X_L-\widehat W_L\widehat X_L\|}_{\text{rounding}},
\label{eq:split}
\end{equation}
since $W_LX_L-\Wstar_L\widehat X_L=W_L\delta_L(I-P_L)$. Without QEP the first
term would be $\gamma_L\|W_L\delta_L\|$; the correction replaces it by its
projection onto the complement of the calibration row space. Since $I-P_L$ is
non-expansive, $\|W_L\delta_L(I-P_L)\|\le\|W_L\|\,\|X_L-\widehat X_L\|$, and
unrolling the recursion to the input leaves one rounding term per layer:
\begin{equation}
\|f(X)-h(X)\|\le\sum_{l=1}^{L}\Bigl(\prod_{k=l+1}^{L}\gamma_k\|W_k\|\Bigr)
\gamma_l\bigl\|\Wstar_l\widehat X_l-\widehat W_l\widehat X_l\bigr\|.
\label{eq:unroll}
\end{equation}
The recursion uses the weakened $\|W_l\delta_l\|$ rather than
$\|W_l\delta_l(I-P_l)\|$, so \eqref{eq:unroll} does not credit QEP for its
projection and is conservative about it.

\textbf{What this locates.} The size of the correction QEP must apply at layer
$l$ is governed by $\|W_l\delta_l\|$, and $\delta_l$ accumulates with depth by
construction --- the trend measured in \S\ref{app:histograms}. Every summand of
\eqref{eq:unroll} is a rounding error of exactly the form \eqref{eq:loss}
minimizes, in which $\Wstar_l$ is fixed and the only quantity the grid controls
is $\widehat W_l$: the codebook can act on this bound only through the rounding
term, and QEP only through the inherited term, which is why the two compose.
The bound does not rank codebooks fitted on $W$, $\Wstar$ or $\Wplus$; that
ranking is the empirical content of the ablation of the fitting target
(\S\ref{sec:ladder}). This analysis is the standard Lipschitz unrolling of a
layer-wise network specialized to QEP-corrected weights and is not a
contribution of this work.

\subsection{Alternative codebook solvers, replayed at layer scale}
\label{app:layer}

Three objections to \S\ref{sec:theory} can be tested on the dumped matrix,
because a GPTQ pass can be replayed exactly from $\Wstar$, the codebook and
$H^{-1}$ (\S\ref{app:histograms}). We use that replay to evaluate the
\emph{true} layer objective $\mathcal{L}(\mathcal{G})$ of \eqref{eq:loss} ---
not perplexity --- for codebooks obtained in different ways, on
\texttt{mlp.gate\_proj} of Llama-2-7B at blocks 0 and 31, at 4 and 2 bits.
Before anything is measured, two checks pass: the identity
$\operatorname{tr}(EHE^{\top})=\sum_{r,k}d_k\operatorname{dist}(\Wplus_{rk},\mathcal{G}_r)^2$
of \eqref{eq:loss} holds to seven significant digits with
$d_k=1/[\mathrm{chol}(H^{-1})]_{kk}^{2}$, and the CPU reimplementation of the
$k$-means reproduces the dumped 4-bit codebook to $7{\times}10^{-4}$ of its
range (the residual is the GPU non-determinism noted in
Appendix~\ref{app:setup-protocol}). All variants below use the same
$\Wstar$, $H^{-1}$ and replay; $\mathcal{L}$ is reported relative to the
single-pass codebook of the pipeline ($\mathcal{G}_1$: $H_{jj}$ weighting,
quantile initialization, 20 iterations).

\begin{table}[h]
\caption{\textbf{Alternative codebook solvers at layer scale.} True layer
objective $\mathcal{L}(\mathcal{G})$ of \eqref{eq:loss} after a full GPTQ
replay, relative to the pipeline's single-pass codebook $\mathcal{G}_1$
(lower is better), on \texttt{mlp.gate\_proj} of Llama-2-7B. ``1P'' fits on
$\Wstar$; ``2P'' refits on the trajectory $\Wplus(\mathcal{G}_1)$ and reruns
the pass; ``3P'' refits again on the trajectory of that second pass. The
frozen-trajectory loss $\Phi(\mathcal{G}\mid\Wplus)$ of
Proposition~\ref{prop:frozen} is given alongside for the refits.}
\label{tab:layer}
\centering
\small
\setlength{\tabcolsep}{4pt}
\begin{tabular}{l l rr rr}
\toprule
 & & \multicolumn{2}{c}{block 0} & \multicolumn{2}{c}{block 31} \\
\cmidrule(lr){3-4}\cmidrule(lr){5-6}
bits & codebook & $\mathcal{L}/\mathcal{L}_1$ & $\Phi/\mathcal{L}_1$ & $\mathcal{L}/\mathcal{L}_1$ & $\Phi/\mathcal{L}_1$ \\
\input{tables/tab_layer_weighting.tex} 
\bottomrule
\end{tabular}
\end{table}

\input{tables/tab_layer_weighting_text.tex}

\section{Additional results}
\label{app:extra-results}

\subsection{Complete grid, all cases}
\label{app:giant}

The two tables below are the raw material for the rest of the paper. Rows are
configuration codes --- E$n$ on the GPTQ engine, Q$n$ on QuIP's LDLQ (naming
convention in Appendix~\ref{app:setup-protocol}); E8 and Q8 are our method.
Cells are the mean of three calibration seeds; the markers are defined in the caption of Table~\ref{tab:giant-pc}. In Table~\ref{tab:giant-pc} each bit-width block opens with the two rows without QEP (Appendix~\ref{app:noqep}) and closes with the five rows with LeanQuant's weighting as published (Appendix~\ref{app:leanquant-pub}); these seven rows were added as further ablations and are per-channel only. The two tables are not comparable cell by cell: at $g{=}128$ a codebook stores one set of levels per 128 columns rather than one per row, so its parameter overhead is two orders of magnitude larger (\S\ref{app:g128}).

{\scriptsize
\setlength{\tabcolsep}{4pt}
\begin{longtable}{l rrrrrr}
\caption{All cases, \textbf{per-channel}, WikiText-2 perplexity (mean of 3 seeds). Bold = best method per model within each bit-width block among the rows without a suffix; the seven rows added during revision (\mbox{-noQEP}, p4) are not considered. $^{\dagger}$: mean over the seeds with finite perplexity; div.: no seed with finite perplexity; $^{\ddagger}$: mean of two seeds, the third run did not complete (a job failure on a shared GPU, not a divergence); empty cell: not shown because of numerical divergence in at least one seed. ``LeanQuant grid'' (E10, Q10) and ``Lean weight'' (E13) denote the LeanQuant-style weighting of Appendix~\ref{app:implementation}; the p4 rows use LeanQuant's weighting as published.}\label{tab:giant-pc}\\
\toprule
Case & Llama-2-7B & Llama-2-13B & Llama-2-70B & Llama-3-8B & Mistral-7B & Sheared-2.7B \\
\endfirsthead
\multicolumn{7}{l}{\small\itshape Table~\ref{tab:giant-pc} continued}\\
\toprule
Case & Llama-2-7B & Llama-2-13B & Llama-2-70B & Llama-3-8B & Mistral-7B & Sheared-2.7B \\
\endhead
\bottomrule
\endfoot
\input{tables/tab_giant_pc.tex} 
\end{longtable}
}

{\scriptsize
\setlength{\tabcolsep}{4pt}
\begin{longtable}{l rrrrrr}
\caption{All cases, \textbf{group-wise $g{=}128$}, WikiText-2 perplexity (mean of 3 seeds). Bold = best method per model within each bit-width block. Codebook cases at $g{=}128$ carry a large parameter overhead, \S\ref{app:g128}; comparisons within this table are \emph{not} at equal storage budget.}\label{tab:giant-g128}\\
\toprule
Case & Llama-2-7B & Llama-2-13B & Llama-2-70B & Llama-3-8B & Mistral-7B & Sheared-2.7B \\
\endfirsthead
\multicolumn{7}{l}{\small\itshape Table~\ref{tab:giant-g128} continued}\\
\toprule
Case & Llama-2-7B & Llama-2-13B & Llama-2-70B & Llama-3-8B & Mistral-7B & Sheared-2.7B \\
\endhead
\bottomrule
\endfoot
\input{tables/tab_giant_g128.tex} 
\end{longtable}
}

\subsection{Seed-level statistics}
\label{app:stats}

\begin{table}[h]
\caption{\textbf{2-bit per-channel cells with seed-level standard deviation}
(WikiText-2 perplexity, mean $\pm$ std over 3 seeds). The standard deviation
combines calibration-sample variation and the GPU non-determinism of the
$k$-means.}
\label{tab:main-std}
\centering
\small
\setlength{\tabcolsep}{5pt}
\begin{tabular}{l r rr rr}
\toprule
 & & \multicolumn{2}{c}{QEP + GPTQ} & \multicolumn{2}{c}{QEP + QuIP} \\
\cmidrule(lr){3-4}\cmidrule(lr){5-6}
Model & FP16 & codebook & \textbf{+2P} & codebook & \textbf{+2P} \\
\midrule
\input{tables/tab_main_2bit_std.tex} 
\bottomrule
\end{tabular}
\end{table}

\begin{table}[h]
\caption{\textbf{The refit at seed level, group-wise $g{=}128$}: same
statistics as Table~\ref{tab:stats}. The refit is slightly harmful at every
width.}
\label{tab:stats-g128}
\centering
\small
\setlength{\tabcolsep}{4pt}
\begin{tabular}{l r r r r r r r}
\toprule
bits & wins & mean $\Delta$ & 95\% CI & median & min & max & $p$ \\
\input{tables/tab_stats_g128.tex} 
\bottomrule
\end{tabular}
\end{table}

\begin{table}[h]
\caption{\textbf{Ablating the fitting target at seed level.} Each step is a
paired comparison over the 18 (model, seed) cells of a width: wins, mean
relative change with 95\% bootstrap CI, and one-sided Wilcoxon $p$ (H$_1$:
right-hand tensor lower). The first step is never significant; the second is
significant at every width on GPTQ and at 3 and 2 bits on QuIP.
Figure~\ref{fig:ladder} plots the corresponding means.}
\label{tab:ladder-stats}
\centering
\small
\setlength{\tabcolsep}{4pt}
\begin{tabular}{l rlr rlr}
\toprule
 & \multicolumn{3}{c}{fit on $W$ $\to$ fit on $\Wstar$} & \multicolumn{3}{c}{fit on $\Wstar$ $\to$ fit on $\Wplus$} \\
\cmidrule(lr){2-4}\cmidrule(lr){5-7}
bits & wins & mean [95\% CI] & $p$ & wins & mean [95\% CI] & $p$ \\
\input{tables/tab_ladder_stats.tex} 
\bottomrule
\end{tabular}
\end{table}

\begin{figure}[h]
\centering
\includegraphics[width=\linewidth]{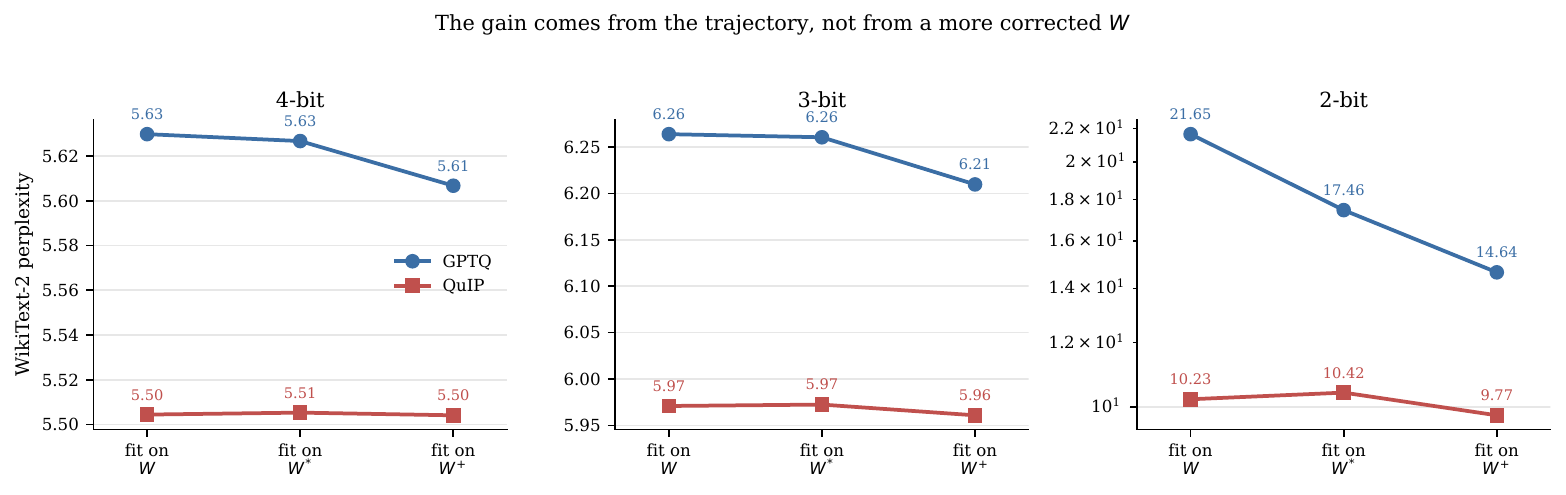}
\caption{\textbf{Ablating the fitting target}, mean WikiText-2 perplexity over
six models and three seeds as the \emph{only} change is the tensor the codebook
is fitted on (per-channel; log scale at 2 bits); the same numbers as
Table~\ref{tab:ladder}. Fitting on $\Wstar$ instead of $W$ gives no consistent
improvement on either engine; fitting on the trajectory $\Wplus$ carries the
effect.}
\label{fig:ladder}
\end{figure}

\subsection{Two-pass sufficiency: a third pass does not help}
\label{app:threepass}

\begin{table}[h]
\caption{Two versus three passes (QEP+GPTQ lane, per-channel). Left: per-model
means of 3 seeds. Right: seed-level comparison E8 $\to$ E9 (wins for the third
pass, mean relative change with 95\% CI, median, one-sided Wilcoxon $p$ for
E9 lower).}
\label{tab:threepass}
\centering
\small
\setlength{\tabcolsep}{4pt}
\begin{minipage}[t]{0.485\linewidth}
\centering
\footnotesize
\setlength{\tabcolsep}{2.5pt}
\begin{tabular}{l rrr}
\toprule
Model & 2 passes (E8) & 3 passes (E9) & $\Delta$ \\
\input{tables/tab_threepass.tex} 
\bottomrule
\end{tabular}
\end{minipage}\hfill
\begin{minipage}[t]{0.505\linewidth}
\centering
\footnotesize
\setlength{\tabcolsep}{2.5pt}
\begin{tabular}{l rrrrr}
\toprule
bits & wins & mean & 95\% CI & median & $p$ \\
\midrule
\input{tables/tab_threepass_stats.tex} 
\bottomrule
\end{tabular}
\end{minipage}
\end{table}

A third pass, refitting on the trajectory of the second, adds nothing at 4 and
3 bits (6/18 and 9/18 wins, CIs straddling zero) and is slightly \emph{worse}
at 2 bits ($+2.5\%$, 95\% CI $[+1.2,+3.9]$, 4/18 wins). Two passes are
therefore an empirical design choice justified by this table, not a
convergence claim: the grids do not settle. Measured on
\texttt{mlp.gate\_proj} of Llama-2-7B in units of each channel's own
$\sigma(\Wstar)$, the second grid sits $4.86\%$ from the first at block 0 and
$2.37\%$ at block 31, and a third grid sits $4.78\%$ and $2.10\%$ from the
second --- essentially the same step; per channel the third step is
\emph{larger} than the second in $49\%$ and $39\%$ of channels, which a
contraction would not produce. The refit is the one-off correction of a
specific mismatch --- a grid fitted on $\Wstar$ used to round values drawn from
$\Wplus$ --- and once it is closed further refits chase a trajectory that moves
as much as ever without improving the objective (Appendix~\ref{app:layer}
measures the same at layer scale).

\subsection{Group-wise codebooks and effective bits}
\label{app:g128}

Comparisons at \emph{nominal} bit-width are misleading once a codebook is
stored per group rather than per row. A per-channel codebook stores $2^{b}$
half-precision levels for every $C$ weights ($0.016$--$0.063$ bits/weight at
$C{=}4096$); a $g{=}128$ codebook stores the same $2^{b}$ levels for every 128
weights, an overhead of $2^{b}\cdot16/128$ bits/weight: $0.5$ bits at $b{=}2$,
$1.0$ at $b{=}3$ and $2.0$ at $b{=}4$. A ``4-bit'' group-wise codebook is a
6-bit method in storage.

\begin{figure}[h]
\centering
\includegraphics[width=\linewidth]{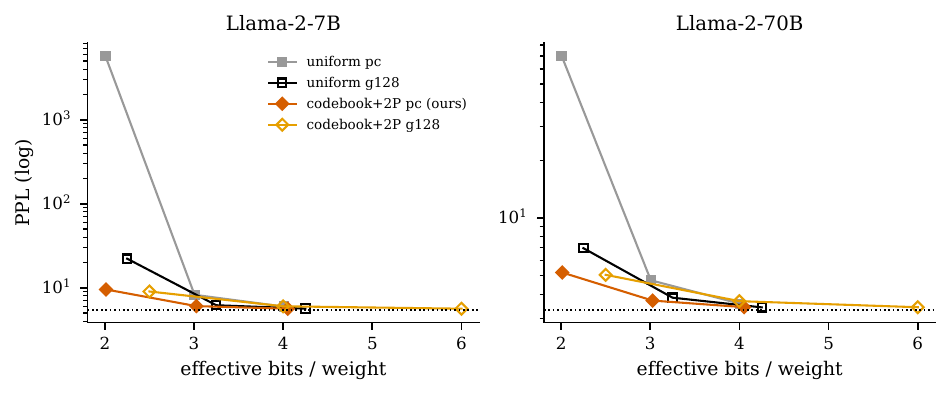}
\caption{Perplexity versus \textbf{effective} bits per weight (storage
overhead included), Llama-2-7B and Llama-2-70B. The per-channel codebook+2P
lane Pareto-dominates; the $g{=}128$ codebook (hollow diamonds) is shifted
right by its parameter cost.}
\label{fig:effbits}
\end{figure}

Table~\ref{tab:g128} reports the group-wise results at nominal bits;
Figure~\ref{fig:effbits} replots them against effective bits. Once the
overhead is charged, the per-channel codebook lane Pareto-dominates. The refit
is not neutral at $g{=}128$: it is slightly harmful at every width
(Table~\ref{tab:stats-g128}; $+0.1$--$0.2\%$ at 4 bits, $+0.6\%$ at 3, $+1.7$--$2.6\%$
at 2, losing 16--18 of 18 pairs). We do not have a tested explanation; the
candidate we would test first is that a codebook fitted on 128 trajectory
values is fitted on a sample small enough that the second pass's trajectory
moves it by more than the refit gained, which is the perturbation term of
\eqref{eq:bound} dominating. A second explanation, which we consider the main one, is structural: in our pipeline the grid of a group is fitted when the sweep reaches that group, on weights that have already absorbed the compensation of all earlier groups. A group-wise grid is thus calibrated on the trajectory by construction, and only the drift accumulated \emph{within} its 128 columns is left for a refit to correct, so the refit adds the variability of a second fit without a mismatch to remove. Appendix~\ref{app:pc-vs-g128} compares the per-channel codebook with \method{} against the uniform group-wise grid at their actual storage. We therefore report per-channel throughout the
body and treat the group-wise grid as an ablation.

\begin{table}[h]
\caption{Group-wise ($g{=}128$) results at \emph{nominal} bits (mean of 3
seeds). Codebook columns carry $+2^{b}\cdot16/128$ bits/weight of overhead.}
\label{tab:g128}
\centering
\small
\setlength{\tabcolsep}{4pt}
\begin{tabular}{l rrr rrr}
\toprule
 & \multicolumn{3}{c}{QEP + GPTQ} & \multicolumn{3}{c}{QEP + QuIP} \\
\cmidrule(lr){2-4}\cmidrule(lr){5-7}
Model & unif. & codebk & +2P & unif. & codebk & +2P \\
\input{tables/tab_g128.tex} 
\bottomrule
\end{tabular}
\end{table}

\subsection{The refit without QEP}
\label{app:noqep}

\method{} is evaluated on top of QEP throughout the body. To test whether the
refit depends on that correction, E8-noQEP and Q8-noQEP run E8 and Q8 with QEP
disabled: the codebook is fitted on $W$, the engine sweeps from $W$, the
codebook is refitted on that trajectory, and the second pass restarts from $W$.
Their single-pass references are E4 and Q4; calibration samples, seeds and all
other settings are those of the rest of the grid. Table~\ref{tab:noqep} gives
the four combinations averaged over models, Table~\ref{tab:noqep-stats} the
paired statistics, and Table~\ref{tab:giant-pc} the per-model values.

\begin{table}[h]
\caption{\textbf{The refit with and without QEP} (per-channel, WikiText-2
perplexity, mean over six models and three seeds; bold = best in the row).
Without QEP the codebook is fitted on $W$ and both passes start from $W$ (E4,
E8-noQEP; Q4, Q8-noQEP); with QEP they start from $\Wstar$ (E6, E8; Q6, Q8).}
\label{tab:noqep}
\centering
\small
\begin{tabular}{l rr rr}
\toprule
 & \multicolumn{2}{c}{without QEP} & \multicolumn{2}{c}{with QEP} \\
\cmidrule(lr){2-3}\cmidrule(lr){4-5}
bits & 1 pass & +2P & 1 pass & \textbf{+2P} \\
\midrule
\multicolumn{5}{l}{\textbf{GPTQ}}\\[1pt]
4 & 5.690 & 5.664 & 5.627 & \textbf{5.607} \\
3 & 6.437 & 6.370 & 6.261 & \textbf{6.210} \\
2 & 21.142 & 18.153 & 17.462 & \textbf{14.645} \\
\midrule
\multicolumn{5}{l}{\textbf{QuIP}}\\[1pt]
4 & 5.525 & 5.522 & 5.505 & \textbf{5.504} \\
3 & 6.032 & 6.023 & 5.972 & \textbf{5.961} \\
2 & 11.249 & 10.529 & 10.423 & \textbf{9.775} \\
\bottomrule
\end{tabular}
\end{table}

\begin{table}[h]
\caption{\textbf{The refit without QEP, at seed level.} Paired comparisons over
the 18 (model, seed) cells of a width, as in Table~\ref{tab:stats}: wins, mean
relative change with 95\% bootstrap CI, and one-sided Wilcoxon $p$ (H$_1$:
right-hand configuration lower). Left: the refit when QEP is disabled (E4
$\to$ E8-noQEP, Q4 $\to$ Q8-noQEP); right: QEP when the refit is applied
(E8-noQEP $\to$ E8, Q8-noQEP $\to$ Q8). The refit with QEP is in
Table~\ref{tab:stats}.}
\label{tab:noqep-stats}
\centering
\small
\setlength{\tabcolsep}{4pt}
\begin{tabular}{l rlr rlr}
\toprule
 & \multicolumn{3}{c}{refit without QEP} & \multicolumn{3}{c}{QEP with the refit} \\
\cmidrule(lr){2-4}\cmidrule(lr){5-7}
bits & wins & mean [95\% CI] & $p$ & wins & mean [95\% CI] & $p$ \\
\midrule
\multicolumn{7}{l}{\textbf{GPTQ}}\\[1pt]
4 & 17/18 & -0.47\% [-0.58, -0.34] & $<\!10^{-4}$ & 15/18 & -0.88\% [-1.28, -0.47] & $<\!10^{-4}$ \\
3 & 16/18 & -1.10\% [-1.50, -0.69] & $<\!10^{-3}$ & 15/18 & -2.19\% [-2.91, -1.47] & $<\!10^{-4}$ \\
2 & 18/18 & -16.14\% [-20.57, -12.05] & $<\!10^{-4}$ & 17/18 & -17.02\% [-22.76, -11.82] & $<\!10^{-4}$ \\
\midrule
\multicolumn{7}{l}{\textbf{QuIP}}\\[1pt]
4 & 12/18 & -0.05\% [-0.11, +0.01] & $0.054$ & 17/18 & -0.30\% [-0.38, -0.22] & $<\!10^{-4}$ \\
3 & 10/18 & -0.14\% [-0.30, +0.02] & $0.132$ & 18/18 & -0.99\% [-1.22, -0.75] & $<\!10^{-4}$ \\
2 & 18/18 & -6.38\% [-7.38, -5.47] & $<\!10^{-4}$ & 18/18 & -6.72\% [-8.37, -5.07] & $<\!10^{-4}$ \\
\bottomrule
\end{tabular}
\end{table}

\textbf{The refit does not depend on QEP.} Without QEP the refit lowers 2-bit
perplexity in all 36 pairs, by $16.1\%$ with GPTQ (95\% CI $[-20.6,-12.1]$)
and $6.4\%$ with QuIP ($[-7.4,-5.5]$), against $15.5\%$ and $5.7\%$ with QEP
(Table~\ref{tab:stats}). At 3 and 4 bits the gains are small, as in
Table~\ref{tab:stats}: significant with GPTQ ($-1.10\%$ and $-0.47\%$) and
not with QuIP ($p=0.13$ at 3 bits and $0.054$ at 4), whereas with QEP the
QuIP refit is significant at 3 bits. Pair by pair, the difference
between the refit's gain without and with QEP has a 95\% CI containing zero at
every width on both engines; the largest mean difference is $0.7$ points, at 2
bits.

\textbf{Nor does QEP depend on the refit.} Adding QEP to the two-pass
configuration lowers 2-bit perplexity by $17.0\%$ with GPTQ and $6.7\%$ with
QuIP, against $17.6\%$ and $7.4\%$ in the single pass (E4 $\to$ E6, Q4 $\to$
Q6), and helps in 34 of the 36 two-pass cells; the exceptions are Llama-2-70B
with GPTQ at 3 and 4 bits, and at 4 bits QEP does not help that single pass
either (\S\ref{sec:results-2bit}). The two corrections therefore compose
approximately additively --- together they lower 2-bit perplexity by $30.7\%$
with GPTQ and $12.7\%$ with QuIP relative to E4 and Q4 --- which is consistent
with the near-orthogonal displacements measured on one layer
(Table~\ref{tab:hist-angles}).

\subsection{Negative result: the two-pass on a uniform grid}
\label{app:uniform-negative}

Nothing in the definition of the refit requires a codebook. Replacing the
weighted $k$-means by a (scale, zero-point) pair in Algorithm~\ref{alg:2ptc}
gives a uniform two-pass, and under our implementation it fails badly
(Table~\ref{tab:uniform-negative}). The mechanism we propose is that a uniform
grid is determined by the \emph{range} it must span; $\Wplus$ has heavier
tails than $\Wstar$, so refitting on the trajectory widens the range, and a
wider range at fixed bit-width means coarser steps everywhere, including in
the dense region near zero, with nothing bought in return because a uniform
grid cannot place levels where the trajectory concentrates. We note an
alternative we have not excluded: at 2 bits the uniform first pass is already
close to divergence, and the second pass may simply amplify an unstable
starting point. Either way the conclusion is the one stated in
\S\ref{sec:method-scope}: trajectory refitting is effective with learned
codebooks and destabilizes uniform grids in our setting.

\begin{table}[h]
\caption{The same two-pass refit on a uniform grid and on a learned codebook
(QEP+GPTQ lane, per-channel, mean of 3 seeds). The refit helps the codebook
and destroys the uniform grid.}
\label{tab:uniform-negative}
\centering
\small
\begin{tabular}{l rr rr}
\toprule
 & \multicolumn{2}{c}{uniform grid} & \multicolumn{2}{c}{learned codebook} \\
\cmidrule(lr){2-3}\cmidrule(lr){4-5}
Model & 1 pass (E5) & 2 passes (E7) & 1 pass (E6) & 2 passes (E8) \\
\input{tables/tab_uniform_negative.tex} 
\bottomrule
\end{tabular}
\end{table}

\subsection{LeanQuant-style grids inside our pipeline}
\label{app:leanquant}

\begin{table}[h]
\caption{\textbf{Our grid versus the LeanQuant-style grid}, with and without
the trajectory refit (per-channel, mean over six models and three seeds; bold
= best in the row). Their grid is stronger at 4 bits and comparable at 3; at 2
bits ours dominates, and their weighting is actively harmful under the refit.}
\label{tab:leanquant-lanes}
\centering
\small
\begin{tabular}{l rr rr}
\toprule
 & \multicolumn{2}{c}{our grid} & \multicolumn{2}{c}{LeanQuant-style grid} \\
\cmidrule(lr){2-3}\cmidrule(lr){4-5}
bits & 1 pass & \textbf{+2P} & 1 pass & +2P \\
\input{tables/tab_leanquant_lanes.tex} 
\bottomrule
\end{tabular}
\end{table}

\textbf{Their weighting does not survive the refit.} The two-pass that
improves our grid on every model at 2 bits produces isolated blow-ups on
theirs --- Llama-2-13B from $11.5$ to $133$ on the GPTQ engine (E10 vs E11)
--- and on the QuIP engine the failure is systematic: three of six models
exceed perplexity $22$, while our configuration stays below $12$ on the same
three (Q11 vs Q8, Table~\ref{tab:lean-quip}). The mechanism we propose is the
one behind the uniform failure: refitting on a wider-tailed trajectory needs a
grid that spreads levels by density, and a $p=3$ weight concentrates them so
aggressively that the refitted grid destabilizes. In aggregate at
2 bits our full method reaches $14.65$ against $40.87$ for their grid under
GPTQ, and $9.78$ against $24.12$ under QuIP.

\textbf{Their weighting is worse.} At fixed initialization (E6 vs E13 in
Table~\ref{tab:lean-permodel}), our weighting is better in all 18 model--width
cells, and theirs alone degrades sharply or diverges: at 2 bits Llama-2-13B
reaches perplexity $378$ and Llama-3-8B $103$.

\textbf{Their initialization is better.} At fixed weighting (E6 vs E14), the
equispaced initialization wins in 17 of 18 model--width cells: in all six at 3
bits ($-2.7\%$ in mean) and at 4 bits ($-1.4\%$), and in five of six at 2 bits,
where the effect is less consistent ($-9.7\%$ in mean, 15 of 18 pairs).
Table~\ref{tab:init-refit} isolates it under the refit.

\textbf{The configuration we did not adopt.} Our weighting with \emph{their}
initialization, refit included (E16), beats E8 in 15 of 18 model--width cells
(all six at 4 bits, all six at 3, three of six at 2, where Q8 beats Q13 on the
QuIP engine). \S\ref{sec:results-lean} discusses why E8 remains the main
configuration.

\begin{table}[h]
\caption{Every combination of the two LeanQuant-style changes, \textbf{per
model}, WikiText-2 perplexity at 2 bits per-channel (mean of 3 seeds; bold =
best in the row). The first four columns are single-pass; the last three add
the trajectory refit. E6 vs E14 isolates the initialization at fixed
weighting, E6 vs E13 the weighting at fixed initialization. The fourth
refitted combination --- their weighting with our initialization --- is absent
by choice: single-pass it is already the worst configuration in the table.}
\label{tab:lean-permodel}
\centering
\small
\setlength{\tabcolsep}{3.5pt}
\begin{tabular}{l rrrr rrr}
\toprule
 & \multicolumn{4}{c}{single pass} & \multicolumn{3}{c}{+ trajectory refit} \\
\cmidrule(lr){2-5}\cmidrule(lr){6-8}
 & \multicolumn{2}{c}{our weight} & \multicolumn{2}{c}{their weight}
 & \multicolumn{2}{c}{our weight} & their weight \\
\cmidrule(lr){2-3}\cmidrule(lr){4-5}\cmidrule(lr){6-7}\cmidrule(lr){8-8}
Model & our init & their init & our init & their init
 & our init & their init & their init \\
 & (E6) & (E14) & (E13) & (E10) & \textbf{(E8)} & (E16) & (E11) \\
\midrule
\input{tables/tab_lean_permodel_b2.tex} 
\bottomrule
\end{tabular}
\end{table}

\begin{table}[h]
\caption{Our quantile initialization versus the equispaced one, \textbf{both
with the trajectory refit applied}, per model and width (per-channel, mean of
3 seeds; bold = better of the pair). Weighting, solver, engine and number of
passes are identical; only the $k$-means starting point differs.}
\label{tab:init-refit}
\centering
\small
\setlength{\tabcolsep}{4pt}
\begin{tabular}{l rr rr rr}
\toprule
 & \multicolumn{2}{c}{4 bits} & \multicolumn{2}{c}{3 bits} & \multicolumn{2}{c}{2 bits} \\
\cmidrule(lr){2-3}\cmidrule(lr){4-5}\cmidrule(lr){6-7}
Model & ours & equisp. & ours & equisp. & ours & equisp. \\
\midrule
\input{tables/tab_init_under_refit.tex} 
\bottomrule
\end{tabular}
\end{table}

\begin{table}[h]
\caption{The same comparison as Table~\ref{tab:lean-permodel} with QuIP's
LDLQ as the engine, per model, 2 bits per-channel (mean of 3 seeds; bold =
best in the row).}
\label{tab:lean-quip}
\centering
\small
\setlength{\tabcolsep}{4pt}
\begin{tabular}{l rr rrr}
\toprule
 & \multicolumn{2}{c}{single pass} & \multicolumn{3}{c}{+ trajectory refit} \\
\cmidrule(lr){2-3}\cmidrule(lr){4-6}
 & our weight & their weight & our weight & our weight & their weight \\
Model & our init (Q6) & their init (Q10) & \textbf{our init (Q8)}
 & their init (Q13) & their init (Q11) \\
\midrule
\input{tables/tab_lean_quip_b2.tex} 
\bottomrule
\end{tabular}
\end{table}

\subsection{LeanQuant's weighting as published}
\label{app:leanquant-pub}

The LeanQuant-style weighting of Appendix~\ref{app:leanquant} follows Eq.~(6)
of \citet{zhang2025leanquant}. Their Algorithm~1 evaluates the weight on the
Cholesky factor of the damped $H^{-1}$ instead,
$[\mathrm{chol}(H^{-1})]_{jj}^{-p}$ with $p=4$ for all models, which equals
$d_j^{2}$ with $d_j$ the pivot of \eqref{eq:loss}
(Appendix~\ref{app:implementation}): a different quantity from
$(1/[H^{-1}]_{jj})^{3}$, not the same weight at another exponent. We run it
with LeanQuant's equispaced initialization --- LeanQuant's grid as published ---
single-pass (E10$^{\mathrm{p4}}$, Q10$^{\mathrm{p4}}$) and with the refit
(E11$^{\mathrm{p4}}$, Q11$^{\mathrm{p4}}$), and, to separate weighting from
initialization as in Appendix~\ref{app:leanquant}, with our quantile
initialization (E13$^{\mathrm{p4}}$, which is not LeanQuant's method).
Everything else is as in the rest of the grid. Table~\ref{tab:leanquant-pub}
gives the means over models, Table~\ref{tab:leanquant-pub-stats} the paired
statistics, and Table~\ref{tab:giant-pc} the per-model values. Six Llama-2-70B
runs did not complete because the GPU, shared with another job, ran out of
memory (E10$^{\mathrm{p4}}$ at 3 and 4 bits, E11$^{\mathrm{p4}}$ at 3 bits,
Q10$^{\mathrm{p4}}$ at every width); those cells are means of two seeds and the
pairs involving them are dropped, hence the rows with 17 pairs.

\begin{table}[h]
\caption{\textbf{Our grid versus LeanQuant's grid as published}, with and
without the trajectory refit (per-channel, WikiText-2 perplexity, mean over six
models and three seeds; bold = best in the row). Same layout as
Table~\ref{tab:leanquant-lanes}, whose LeanQuant-style columns use the
weighting of their Eq.~(6). $^{\ddagger}$: the mean includes a Llama-2-70B cell
over two seeds.}
\label{tab:leanquant-pub}
\centering
\small
\begin{tabular}{l rr rr}
\toprule
 & \multicolumn{2}{c}{our grid} & \multicolumn{2}{c}{LeanQuant as published} \\
\cmidrule(lr){2-3}\cmidrule(lr){4-5}
bits & 1 pass & \textbf{+2P} & 1 pass & +2P \\
\midrule
\multicolumn{5}{l}{\textbf{GPTQ}}\\[1pt]
4 & 5.627 & 5.607 & \textbf{5.580}$^{\ddagger}$ & 5.581 \\
3 & 6.261 & 6.210 & \textbf{6.164}$^{\ddagger}$ & 6.173$^{\ddagger}$ \\
2 & 17.462 & \textbf{14.645} & 16.664 & 100.831 \\
\midrule
\multicolumn{5}{l}{\textbf{QuIP}}\\[1pt]
4 & 5.505 & \textbf{5.504} & 5.504$^{\ddagger}$ & 5.505 \\
3 & 5.972 & 5.961 & \textbf{5.928}$^{\ddagger}$ & 5.931 \\
2 & 10.423 & \textbf{9.775} & 10.355$^{\ddagger}$ & 24.216 \\
\bottomrule
\end{tabular}
\end{table}

\begin{table}[h]
\caption{\textbf{LeanQuant as published at seed level.} Left: \method{} against
LeanQuant's grid as published (E10$^{\mathrm{p4}}$ $\to$ E8,
Q10$^{\mathrm{p4}}$ $\to$ Q8); right: the refit applied to that grid
(E10$^{\mathrm{p4}}$ $\to$ E11$^{\mathrm{p4}}$, Q10$^{\mathrm{p4}}$ $\to$
Q11$^{\mathrm{p4}}$). Same statistics as Table~\ref{tab:stats}; for the refit the median is
also given, because single blow-ups dominate its mean at 2 bits. Pairs involving a
run that did not complete are dropped.}
\label{tab:leanquant-pub-stats}
\centering
\footnotesize
\setlength{\tabcolsep}{3pt}
\begin{tabular}{l rlr rlrr}
\toprule
 & \multicolumn{3}{c}{LeanQuant as published $\to$ \method{}} & \multicolumn{4}{c}{LeanQuant as published $\to$ + refit} \\
\cmidrule(lr){2-4}\cmidrule(lr){5-8}
bits & wins & mean [95\% CI] & $p$ & wins & mean [95\% CI] & median & $p$ \\
\midrule
\multicolumn{8}{l}{\textbf{QEP + GPTQ}}\\[1pt]
4 & 3/17 & +0.54\% [+0.33, +0.74] & $1.000$ & 6/17 & +0.04\% [-0.07, +0.14] & +0.05\% & $0.694$ \\
3 & 6/17 & +0.72\% [-0.18, +1.65] & $0.811$ & 7/17 & +0.11\% [-0.17, +0.40] & +0.21\% & $0.771$ \\
2 & 18/18 & -12.96\% [-16.36, -9.49] & $<\!10^{-4}$ & 7/18 & +795.29\% [+4.89, +1765.20] & +3.06\% & $0.973$ \\
\midrule
\multicolumn{8}{l}{\textbf{QEP + QuIP}}\\[1pt]
4 & 7/17 & +0.02\% [-0.11, +0.13] & $0.756$ & 7/17 & +0.02\% [-0.05, +0.08] & +0.01\% & $0.741$ \\
3 & 2/17 & +0.54\% [+0.40, +0.68] & $1.000$ & 9/17 & +0.04\% [-0.07, +0.17] & -0.00\% & $0.771$ \\
2 & 17/17 & -5.35\% [-6.24, -4.49] & $<\!10^{-4}$ & 5/17 & +135.62\% [+65.77, +212.82] & +103.29\% & $0.999$ \\
\bottomrule
\end{tabular}
\end{table}

\textbf{At 2 bits \method{} beats LeanQuant as published.} \method{} is below
LeanQuant's grid on every model with both engines and in all 35 (model, seed)
pairs, by $13.0\%$ with GPTQ (95\% CI $[-16.4,-9.5]$) and $5.3\%$ with QuIP
($[-6.2,-4.5]$).

Our weighting already gives the better single pass at the same equispaced initialization, so this gain is not only the correction of a weak first-pass grid but also that of the open-loop
to closed-loop mismatch of \S\ref{sec:theory}, which is largest at low bit-widths.

\textbf{The published form is the stronger baseline.} With GPTQ, replacing the
LeanQuant-style weighting by the published one lowers perplexity at every width
(E10 $\to$ E10$^{\mathrm{p4}}$: $-0.34\%$, $-0.95\%$ and $-9.1\%$ at 4, 3 and 2
bits, 47 of 52 pairs); with QuIP the two forms are within $0.12\%$ of each
other. The conclusions of Appendix~\ref{app:leanquant} hold against it: at
fixed initialization our weighting is better (E14 below E10$^{\mathrm{p4}}$ in
all 18 model--width cells and 51 of 52 pairs; E6 below E13$^{\mathrm{p4}}$ in
all 16 reported cells), and their initialization is better at fixed weighting
(E10$^{\mathrm{p4}}$ below E13$^{\mathrm{p4}}$ in all 16 reported cells).

\textbf{At 3 and 4 bits their grid is as good as ours or better.} Against
LeanQuant as published, \method{} is worse by $0.54\%$ with GPTQ at 4 bits and
by $0.54\%$ with QuIP at 3 bits (CIs above zero), and tied in the other two
cells. This is the regime in which the equispaced initialization also improves
our own configuration (E16 against E8, \S\ref{sec:results-lean}).

\textbf{The refit does not improve their grid.} At 3 and 4 bits it leaves
LeanQuant's grid unchanged (mean changes within $0.11\%$, CIs containing
zero). At 2 bits it degrades it, as it degrades the LeanQuant-style grid
(Appendix~\ref{app:leanquant}): with GPTQ, Llama-2-13B goes from $10.58$ to
$511$ and the median pair worsens by $3.1\%$; with QuIP, perplexity rises on
four of six models and the median pair doubles ($+103\%$), with Llama-2-7B,
Mistral-7B and Sheared-2.7B above $24$ --- the three models on which the
LeanQuant-style grid fails under the refit (Table~\ref{tab:lean-quip}).

\textbf{Their weighting with our initialization is numerically fragile.}
E13$^{\mathrm{p4}}$ is worse than both E10$^{\mathrm{p4}}$ and E6 in every
reported cell. On Llama-2-7B it produced no finite perplexity at 3 bits (all
three seeds) and at 4 bits (one seed), and those cells are left empty in
Table~\ref{tab:giant-pc}. In further executions of the failing seeds most runs
diverged again and some completed (perplexity $6.81$ and $6.86$ at 3 bits,
$6.04$ at 4 bits), consistent with the run-to-run GPU non-determinism of
Appendix~\ref{app:setup-protocol} acting on a fragile configuration; we
therefore report no value rather than a mean over the runs that happened to
converge.

\subsection{Zero-shot results in full}
\label{app:zeroshot}

\begin{figure}[h]
\centering
\includegraphics[width=\linewidth]{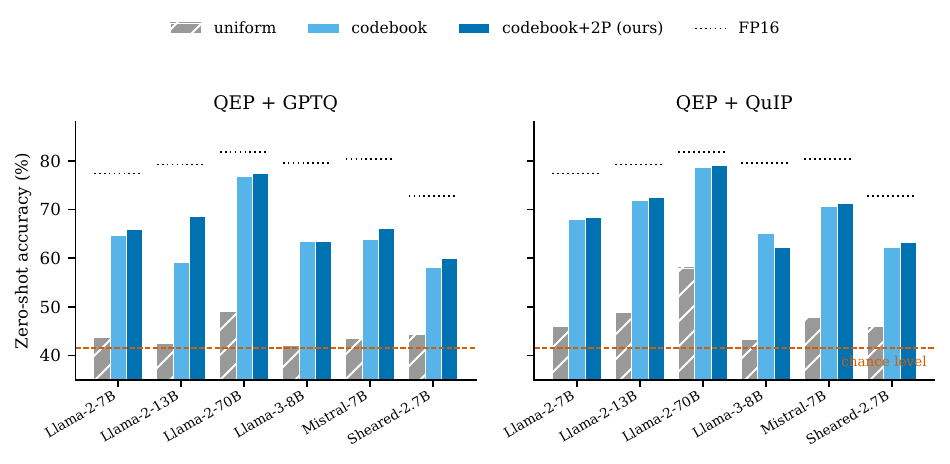}
\caption{Zero-shot accuracy at 2 bits (average of ARC-Easy, PIQA and
StoryCloze; per-channel, mean of 3 seeds), both engine lanes. Dotted lines
are the FP16 references; the dashed line is chance level.}
\label{fig:zeroshot}
\end{figure}

Figure~\ref{fig:zeroshot} and Tables~\ref{tab:zeroshot-full}--\ref{tab:zeroshot-b4}
break down by task the averages reported in \S\ref{sec:results-2bit}. At 2 bits,
the uniform lane is close to the $25\%$ chance level on ARC-Easy ($24.9$--$31.4\%$)
on every model except Llama-2-70B with QuIP ($44.0\%$), consistently with the
perplexities between $61.7$ and $2.8{\times}10^{5}$ those configurations
produce. At 4 bits the learned-codebook lanes, with or without the refit, are
within two points of FP16 on every task (Table~\ref{tab:fp16}), and the
differences between them carry little information.

\begin{table}[h]
\caption{Per-task zero-shot accuracy (\%) at \textbf{2 bits}, per-channel,
mean of 3 seeds, both engine lanes. u = uniform grid, cb = learned codebook,
2P = codebook + trajectory refit. Chance is 25\% for ARC-Easy and 50\% for
PIQA and StoryCloze.}
\label{tab:zeroshot-full}
\centering
\small
\setlength{\tabcolsep}{3.5pt}
\begin{tabular}{l rrr rrr rrr}
\toprule
 & \multicolumn{3}{c}{ARC-Easy} & \multicolumn{3}{c}{PIQA} & \multicolumn{3}{c}{StoryCloze} \\
\cmidrule(lr){2-4}\cmidrule(lr){5-7}\cmidrule(lr){8-10}
Model & u & cb & 2P & u & cb & 2P & u & cb & 2P \\
\input{tables/tab_zeroshot_tasks_b2.tex} 
\bottomrule
\end{tabular}
\end{table}

\begin{table}[h]
\caption{Per-task zero-shot accuracy (\%) at \textbf{3 bits}, per-channel,
both lanes. Same column key as Table~\ref{tab:zeroshot-full}.}
\label{tab:zeroshot-b3}
\centering
\small
\setlength{\tabcolsep}{3.5pt}
\begin{tabular}{l rrr rrr rrr}
\toprule
 & \multicolumn{3}{c}{ARC-Easy} & \multicolumn{3}{c}{PIQA} & \multicolumn{3}{c}{StoryCloze} \\
\cmidrule(lr){2-4}\cmidrule(lr){5-7}\cmidrule(lr){8-10}
Model & u & cb & 2P & u & cb & 2P & u & cb & 2P \\
\input{tables/tab_zeroshot_tasks_b3.tex} 
\bottomrule
\end{tabular}
\end{table}

\begin{table}[h]
\caption{Per-task zero-shot accuracy (\%) at \textbf{4 bits}, per-channel,
both lanes. Same column key as Table~\ref{tab:zeroshot-full}.}
\label{tab:zeroshot-b4}
\centering
\small
\setlength{\tabcolsep}{3.5pt}
\begin{tabular}{l rrr rrr rrr}
\toprule
 & \multicolumn{3}{c}{ARC-Easy} & \multicolumn{3}{c}{PIQA} & \multicolumn{3}{c}{StoryCloze} \\
\cmidrule(lr){2-4}\cmidrule(lr){5-7}\cmidrule(lr){8-10}
Model & u & cb & 2P & u & cb & 2P & u & cb & 2P \\
\input{tables/tab_zeroshot_tasks_b4.tex} 
\bottomrule
\end{tabular}
\end{table}

\begin{table}[h]
\caption{FP16 baselines used throughout (WikiText-2 perplexity; zero-shot
\% accuracy per task).}
\label{tab:fp16}
\centering
\small
\begin{tabular}{l r rrr}
\toprule
Model & PPL & ARC-Easy & PIQA & StoryCloze \\
\midrule
Llama-2-7B   & 5.472 & 76.3 & 78.1 & 77.8 \\
Llama-2-13B  & 4.884 & 79.4 & 79.1 & 79.2 \\
Llama-2-70B  & 3.321 & 82.7 & 82.2 & 80.3 \\
Llama-3-8B   & 6.136 & 80.3 & 79.7 & 78.7 \\
Mistral-7B   & 5.252 & 80.9 & 80.6 & 79.4 \\
Sheared-2.7B & 6.906 & 67.3 & 76.2 & 74.8 \\
\bottomrule
\end{tabular}
\end{table}

\section{Decision rule, discrepancy metrics, cost and further comparisons}
\label{app:revision}

Unless stated otherwise, the results in this appendix come from the second campaign described in Appendix~\ref{app:setup-protocol}: six models, three seeds, three bit-widths, both lanes, per-channel.

\subsection{Layer-level evidence and the decision rule}
\label{app:rule}

In the runs with the decision rule, every quantized layer records the
layer objective \eqref{eq:objective} of the first-pass output, $\mathcal{L}(\mathcal{G}_1)$, and of
the second-pass output, $\mathcal{L}(\mathcal{G}_2)$, both evaluated with the Hessian the engine
uses; the frozen-trajectory objective $\Phi(\mathcal{G}_2\mid\Wplus)$; and the displacement
$\Vert\Wplusp-\Wplus\Vert_D$ of \eqref{eq:bound}. The layer then keeps pass 2 only if
$\mathcal{L}(\mathcal{G}_2)<\mathcal{L}(\mathcal{G}_1)$. There are $31{,}248$ layers: $5{,}208$ per
engine and width. The identity \eqref{eq:loss} holds on them with a median relative error of
$5\times10^{-7}$, and below $10^{-3}$ in $99.5\%$ of them.

\begin{table}[!ht]
\caption{\textbf{Layer losses of the two passes.} Share of layers in which the second pass has the
lower layer objective, over all layers and as a range over the six models; median ratio
$\mathcal{L}(\mathcal{G}_2)/\mathcal{L}(\mathcal{G}_1)$; and share of layers in which the sign of
$\Phi(\mathcal{G}_2\mid\Wplus)-\mathcal{L}(\mathcal{G}_1)$ predicts which pass is better. Left: our
grid, in the runs that apply the decision rule. Right: LeanQuant's grid as published
(Appendix~\ref{app:leanquant-pub}), measured inside runs of a guarded variant that we do not
otherwise report.}
\label{tab:layers}
\centering
\small
\setlength{\tabcolsep}{4pt}
\begin{tabular}{l r rrrr rr}
\toprule
 & & \multicolumn{4}{c}{our grid} & \multicolumn{2}{c}{LeanQuant as published} \\
\cmidrule(lr){3-6}\cmidrule(lr){7-8}
bits & layers & pass 2 lower & per model & median ratio & $\Phi$ sign & pass 2 lower & $\Phi$ sign \\
\midrule
\multicolumn{8}{l}{\textbf{QEP + GPTQ}}\\[1pt]
4 & 5{,}208 & 99.23\% & 97.2--99.9\% & 0.992 & 99.4\% & 12.1\% & 23.8\% \\
3 & 5{,}208 & 99.33\% & 97.6--100.0\% & 0.995 & 99.3\% & 12.6\% & 49.5\% \\
2 & 5{,}208 & 98.27\% & 96.1--99.6\% & 0.990 & 97.5\% & 50.1\% & 88.6\% \\
\midrule
\multicolumn{8}{l}{\textbf{QEP + QuIP}}\\[1pt]
4 & 5{,}208 & 99.98\% & 99.9--100.0\% & 0.995 & 100.0\% & 0.1\% & 42.1\% \\
3 & 5{,}208 & 99.65\% & 99.4--99.8\% & 0.997 & 99.9\% & 0.2\% & 58.5\% \\
2 & 5{,}208 & 99.81\% & 99.0--100.0\% & 0.992 & 99.6\% & 99.0\% & 99.0\% \\
\bottomrule
\end{tabular}
\end{table}

\begin{figure}[h]
\centering
\includegraphics[width=\linewidth]{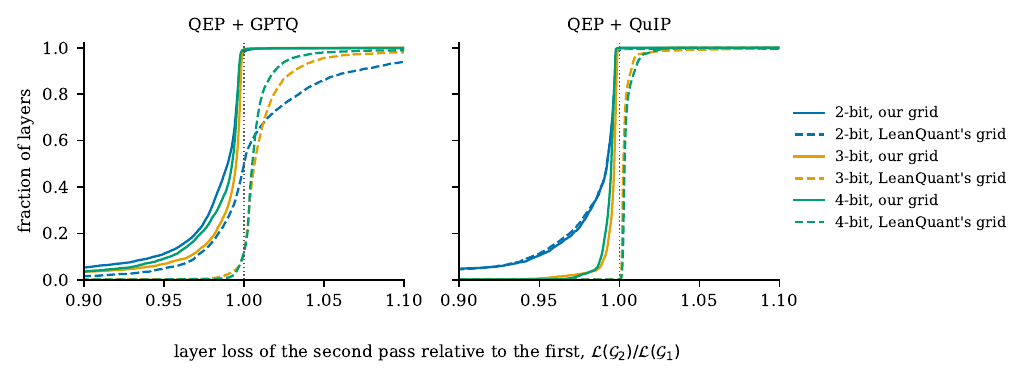}
\caption{\textbf{Layer loss of the second pass relative to the first}, cumulative distribution
over the $5{,}208$ layers of each engine and width. Values left of the dotted line are layers in
which the refit lowers the layer objective. Solid: our grid; dashed: LeanQuant's grid as
published. $97\%$ of the layers fall inside the plotted range.}
\label{fig:layer-ratio}
\end{figure}

The second pass lowers the layer objective in $99.4\%$ of all layers, and in at least $96.1\%$ of
the layers of each model at each width (Table~\ref{tab:layers}). The reduction itself is modest:
$0.3$--$1.0\%$ per layer in median and, summed over the layers of a model, $1.2$--$1.8\%$ with GPTQ
and $0.3$--$1.0\%$ with QuIP, with a reduction in all 108 runs. It is smallest with QuIP at 3 and
4 bits, the two cells in which Table~\ref{tab:stats} finds little or no change in perplexity. A
refit can therefore win in $99.98\%$ of layers and leave perplexity unchanged: at 4 bits the
quantized model is already close to FP16, and a $0.4\%$ lower layer loss is below the run-to-run
variability reported at the end of this section. At 2 bits the same relative reduction acts on an
error an order of magnitude larger (Appendix~\ref{app:closedloop}). In the 194 layers in which the
first pass is better, the second is worse by $0.3\%$ in median and by $5\%$ at the 90th percentile,
and the worst layer loses a factor $2.4$; these are the layers in which the rule intervenes.

\begin{table}[h]
\caption{\textbf{By how much the second pass lowers the layer loss} (our grid; reduction
$1-\mathcal{L}(\mathcal{G}_2)/\mathcal{L}(\mathcal{G}_1)$). Median and mean over the $5{,}208$ layers
of each engine and width; and reduction of the loss summed over the layers of a model, as median
and range over the 18 runs.}
\label{tab:layer-reduction}
\centering
\small
\begin{tabular}{l rr rr}
\toprule
 & \multicolumn{2}{c}{per layer} & \multicolumn{2}{c}{summed over the model} \\
\cmidrule(lr){2-3}\cmidrule(lr){4-5}
bits & median & mean & median over runs & range over runs \\
\midrule
\multicolumn{5}{l}{\textbf{QEP + GPTQ}}\\[1pt]
4 & 0.8\% & 2.4\% & 1.8\% & 0.3\% to 2.3\% \\
3 & 0.5\% & 1.9\% & 1.2\% & 0.4\% to 1.3\% \\
2 & 1.0\% & 2.9\% & 1.7\% & 0.1\% to 2.0\% \\
\midrule
\multicolumn{5}{l}{\textbf{QEP + QuIP}}\\[1pt]
4 & 0.5\% & 0.7\% & 0.4\% & 0.4\% to 0.5\% \\
3 & 0.3\% & 0.5\% & 0.3\% & 0.3\% to 0.3\% \\
2 & 0.8\% & 3.2\% & 1.0\% & 0.8\% to 1.2\% \\
\bottomrule
\end{tabular}
\end{table}

\textbf{The frozen objective is an accurate predictor, the bound is not a usable test.} On our
grid $\Phi(\mathcal{G}_2\mid\Wplus)$ predicts $\mathcal{L}(\mathcal{G}_2)$ with a median error of
$0.25\%$ of $\mathcal{L}(\mathcal{G}_1)$ ($0.17$--$0.48\%$ across engines and widths), and its sign
identifies the better pass in $99.3\%$ of layers. The bound \eqref{eq:bound} holds in every layer,
but the displacement it involves is $0.30$--$0.86\sqrt{\mathcal{L}(\mathcal{G}_1)}$ (5th--95th
percentile), two orders of magnitude above the gain it would have to certify: the condition
\begin{equation*}
\sqrt{\mathcal{L}(\mathcal{G}_1)}-\sqrt{\Phi(\mathcal{G}_2\mid\Wplus)}\;\ge\;\Vert\Wplusp-\Wplus\Vert_D ,
\end{equation*}
which by \eqref{eq:bound} would suffice for $\mathcal{L}(\mathcal{G}_2)\le\mathcal{L}(\mathcal{G}_1)$, is met in none of the $31{,}248$ layers. This is why the rule compares the two losses directly
rather than relying on \eqref{eq:bound}.

\textbf{On LeanQuant's grid the rerun usually loses.} With LeanQuant's grid as published the
picture reverses (right-hand columns of Table~\ref{tab:layers}): with GPTQ the second pass has the
higher layer loss in half of the layers at 2 bits and in $87$--$88\%$ at 3 and 4 bits; with QuIP it
has the higher loss in more than $99.8\%$ of layers at 3 and 4 bits. There the frozen objective is
no longer informative. Its
$k$-means weights are $d_j^{2}$ (Appendix~\ref{app:implementation}), so its refit minimizes an
objective other than the $d$-weighted one of \eqref{eq:loss}. We state this as the candidate
explanation. One cell does not fit either account and we leave it open: with
QuIP at 2 bits the second pass lowers the layer loss in $99.0\%$ of layers on LeanQuant's grid,
yet perplexity degrades (Table~\ref{tab:leanquant-pub-stats}). A lower layer objective in every
layer is therefore not sufficient for a lower perplexity, and a layer-level rule cannot prevent a
failure of that kind.

\begin{table}[h]
\caption{\textbf{Single pass, \method{}, and \method{} with the decision rule} (per-channel, mean
over six models and three seeds, second campaign). PPL on WikiText-2 and on C4 validation data; KL
divergence from, and top-1 agreement with, the FP16 model; average zero-shot accuracy; flips.}
\label{tab:rule-means}
\centering
\small
\setlength{\tabcolsep}{5pt}
\begin{tabular}{l l rr rr rr}
\toprule
bits & method & PPL & C4 PPL & KL & top-1 (\%) & acc.\ (\%) & flips (\%) \\
\midrule
\multicolumn{8}{l}{\textbf{QEP + GPTQ}}\\[1pt]
4 & codebook & 5.627 & 7.575 & 0.052 & 91.4 & 78.0 & 3.66 \\
 & +2P & 5.605 & 7.557 & 0.049 & 91.7 & 78.1 & 3.52 \\
 & +2P + rule & 5.607 & 7.555 & 0.049 & 91.7 & 78.1 & 3.47 \\
\addlinespace[2pt]
3 & codebook & 6.257 & 8.217 & 0.152 & 84.9 & 76.5 & 6.22 \\
 & +2P & 6.202 & 8.169 & 0.143 & 85.5 & 76.7 & 5.81 \\
 & +2P + rule & 6.214 & 8.169 & 0.145 & 85.3 & 76.7 & 5.79 \\
\addlinespace[2pt]
2 & codebook & 17.04 & 15.68 & 1.074 & 59.4 & 64.2 & 19.99 \\
 & +2P & 15.05 & 13.83 & 0.880 & 62.9 & 67.0 & 17.11 \\
 & +2P + rule & 15.10 & 13.89 & 0.880 & 62.7 & 66.8 & 17.23 \\
\midrule
\multicolumn{8}{l}{\textbf{QEP + QuIP}}\\[1pt]
4 & codebook & 5.505 & 7.461 & 0.031 & 93.3 & 78.2 & 2.52 \\
 & +2P & 5.505 & 7.460 & 0.031 & 93.3 & 78.1 & 2.51 \\
 & +2P + rule & 5.504 & 7.459 & 0.031 & 93.3 & 78.2 & 2.52 \\
\addlinespace[2pt]
3 & codebook & 5.971 & 7.965 & 0.108 & 87.3 & 77.0 & 4.91 \\
 & +2P & 5.967 & 7.954 & 0.107 & 87.4 & 77.1 & 4.77 \\
 & +2P + rule & 5.957 & 7.956 & 0.107 & 87.4 & 77.0 & 4.80 \\
\addlinespace[2pt]
2 & codebook & 10.38 & 11.92 & 0.617 & 69.2 & 69.4 & 14.21 \\
 & +2P & 9.80 & 11.46 & 0.564 & 70.6 & 70.0 & 13.54 \\
 & +2P + rule & 9.78 & 11.46 & 0.562 & 70.7 & 70.1 & 13.50 \\
\bottomrule
\end{tabular}
\end{table}

\begin{table}[h]
\caption{\textbf{The decision rule at seed level} (WikiText-2 perplexity; same statistics as
Table~\ref{tab:stats}, $n=18$ pairs per row). Left: \method{} $\to$ \method{} with the rule. Right:
single-pass codebook $\to$ \method{} with the rule.}
\label{tab:rule-stats}
\centering
\small
\setlength{\tabcolsep}{4pt}
\begin{tabular}{l rlr rlr}
\toprule
 & \multicolumn{3}{c}{\method{} $\to$ + rule} & \multicolumn{3}{c}{single pass $\to$ \method{} + rule} \\
\cmidrule(lr){2-4}\cmidrule(lr){5-7}
bits & wins & mean [95\% CI] & $p$ & wins & mean [95\% CI] & $p$ \\
\midrule
\multicolumn{7}{l}{\textbf{QEP + GPTQ}}\\[1pt]
4 & 7/18 & +0.04\% [-0.02, +0.10] & $0.886$ & 17/18 & -0.35\% [-0.43, -0.27] & $<\!10^{-4}$ \\
3 & 12/18 & +0.12\% [-0.16, +0.45] & $0.500$ & 16/18 & -0.69\% [-0.91, -0.45] & $<\!10^{-4}$ \\
2 & 7/18 & +0.82\% [-0.44, +2.15] & $0.909$ & 18/18 & -12.75\% [-17.20, -8.92] & $<\!10^{-4}$ \\
\midrule
\multicolumn{7}{l}{\textbf{QEP + QuIP}}\\[1pt]
4 & 12/18 & -0.02\% [-0.08, +0.04] & $0.196$ & 11/18 & -0.03\% [-0.08, +0.02] & $0.152$ \\
3 & 14/18 & -0.16\% [-0.24, -0.06] & $0.002$ & 14/18 & -0.22\% [-0.33, -0.10] & $0.002$ \\
2 & 9/18 & -0.14\% [-0.58, +0.29] & $0.320$ & 18/18 & -5.34\% [-6.13, -4.60] & $<\!10^{-4}$ \\
\bottomrule
\end{tabular}
\end{table}

\textbf{End to end, the rule is neutral on our grid.} The rule keeps the first-pass codebook in at
least one layer in 65 of the 108 runs and in $0.6\%$ of layers overall. Against \method{} without
it, the mean change in perplexity is between $-0.16\%$ and $+0.82\%$, with a confidence interval
that contains zero in five of six cells and favours the rule in the sixth (QuIP at 3 bits;
Table~\ref{tab:rule-stats}); the other metrics agree (Table~\ref{tab:rule-means}). Against the
single pass, \method{} with the rule keeps the gains of Table~\ref{tab:stats}. The guarantee the
rule provides is per layer and conditional on the inputs the layer receives: a different choice
in one layer changes the inputs of the following ones, so it does not transfer to the network
output, and the $+0.8\%$ (not significant) with GPTQ at 2 bits is a reminder of that. We therefore
present the rule as a safeguard whose cost is negligible, not as a source of improvement.

\subsection{Open-loop and closed-loop fitting}
\label{app:closedloop}

\textbf{Why the rerun is not guaranteed to improve.} In Lloyd's algorithm the assignment step and
the centroid step minimize the same objective, so each iteration descends. In \method{} the
centroid step (the refit) minimizes $\Phi(\cdot\mid\Wplus)$, but the ``assignment'' step is a rerun
of the engine: a greedy sweep with error feedback, which does not minimize $\mathcal{L}$ over
assignments and which changes the values being assigned. The pair resembles the closed-loop design
iteration of predictive quantizers, whose convergence and stability are known to be problematic
\citep{khalil2001asymptotic}. The frozen objective is a surrogate of $\mathcal{L}(\mathcal{G}_2)$,
and the question is how good a surrogate. \eqref{eq:bound} answers with the entrywise displacement
of the trajectory, which is too large to be informative, although in practice the surrogate is
accurate (Appendix~\ref{app:rule}).

\textbf{When exactly does the rerun improve?} The bound \eqref{eq:bound} compares the loss of the
second pass with the frozen objective. Comparing it with the loss of the first pass gives an exact
statement.

\begin{proposition}[Exact condition for the rerun]
\label{prop:exact}
Let $\widehat W_1=\operatorname{Engine}(\Wstar,\mathcal{G}_1)$ and
$\widehat W_2=\operatorname{Engine}(\Wstar,\mathcal{G}_2)$ be the outputs of the two passes,
$R_1=\Wstar-\widehat W_1$ the residual of the first pass and $\Delta=\widehat W_2-\widehat W_1$ the
change made by the second. Then
\begin{equation}
\mathcal{L}(\mathcal{G}_2)-\mathcal{L}(\mathcal{G}_1)
\;=\;\Vert\Delta X\Vert_F^{2}-2\,\langle R_1X,\ \Delta X\rangle_F
\;=\;\operatorname{tr}\!\big(\Delta H\Delta^{\top}\big)-2\operatorname{tr}\!\big(R_1H\Delta^{\top}\big).
\label{eq:exact}
\end{equation}
Consequently $\mathcal{L}(\mathcal{G}_2)<\mathcal{L}(\mathcal{G}_1)$ if and only if
$\langle R_1X,\Delta X\rangle_F>\tfrac12\Vert\Delta X\Vert_F^{2}$, and in every case
$\big|\sqrt{\mathcal{L}(\mathcal{G}_2)}-\sqrt{\mathcal{L}(\mathcal{G}_1)}\big|\le\Vert\Delta X\Vert_F$.
\end{proposition}

\emph{Proof.} We write $\langle A,B\rangle_F=\operatorname{tr}(AB^{\top})$ for the Frobenius inner
product, so that $\Vert A\Vert_F^2=\langle A,A\rangle_F$, and take $H=XX^{\top}$ in the
normalization of \eqref{eq:objective}. For any $A,B\in\mathbb{R}^{R\times C}$,
\begin{equation}
\langle AX,\,BX\rangle_F=\operatorname{tr}\!\big(AXX^{\top}B^{\top}\big)=\operatorname{tr}\!\big(AHB^{\top}\big).
\label{eq:trace-id}
\end{equation}
By \eqref{eq:objective} and \eqref{eq:loss}, the loss of a pass is the squared norm of its
residual at the layer output, $\mathcal{L}(\mathcal{G}_t)=\Vert(\Wstar-\widehat W_t)X\Vert_F^2$ for
$t\in\{1,2\}$. Adding and subtracting $\widehat W_1$,
\begin{equation*}
\Wstar-\widehat W_2=\big(\Wstar-\widehat W_1\big)-\big(\widehat W_2-\widehat W_1\big)=R_1-\Delta ,
\end{equation*}
so that 
\begin{align*}
    \mathcal{L}(\mathcal{G}_1) &= \left\Vert \left(\Wstar-\widehat W_1\right)X\right\Vert_F^2 = \left\Vert R_1X\right\Vert_F^2 \\
    \mathcal{L}(\mathcal{G}_2) &= \left\Vert\left(\Wstar-\widehat W_2\right)X\right\Vert_F^2=\left\Vert R_1X-\Delta X\right\Vert_F^2.
\end{align*}
Expanding the second square by
bilinearity and symmetry of the inner product,
\begin{align*}
\mathcal{L}(\mathcal{G}_2)
&=\langle R_1X-\Delta X,\ R_1X-\Delta X\rangle_F\\
&=\Vert R_1X\Vert_F^2-2\,\langle R_1X,\Delta X\rangle_F+\Vert\Delta X\Vert_F^2\\
&=\mathcal{L}(\mathcal{G}_1)-2\,\langle R_1X,\Delta X\rangle_F+\Vert\Delta X\Vert_F^2 .
\end{align*}
Subtracting $\mathcal{L}(\mathcal{G}_1)$ gives the first equality of \eqref{eq:exact}, and applying
\eqref{eq:trace-id} with $(A,B)=(\Delta,\Delta)$ and with $(A,B)=(R_1,\Delta)$ gives the second.

The condition follows directly from \eqref{eq:exact}:
$\mathcal{L}(\mathcal{G}_2)-\mathcal{L}(\mathcal{G}_1)<0$ if and only if
$\Vert\Delta X\Vert_F^2<2\langle R_1X,\Delta X\rangle_F$. If the second pass changes nothing at the
output, $\Delta X=0$, both sides vanish and the two losses coincide.

Finally, since $\sqrt{\mathcal{L}(\mathcal{G}_1)}=\Vert R_1X\Vert_F$ and
$\sqrt{\mathcal{L}(\mathcal{G}_2)}=\Vert R_1X-\Delta X\Vert_F$, the reverse triangle inequality
(equivalently, the Cauchy--Schwarz inequality applied to the expansion above) gives
\begin{equation*}
\Big|\sqrt{\mathcal{L}(\mathcal{G}_2)}-\sqrt{\mathcal{L}(\mathcal{G}_1)}\Big|
=\Big|\Vert R_1X-\Delta X\Vert_F-\Vert R_1X\Vert_F\Big|\;\le\;\Vert\Delta X\Vert_F .
\end{equation*}
\hfill$\square$

\textbf{Reading.} $R_1X$ is the part of the layer output that the first pass fails to reproduce,
and $\Delta X$ is the displacement of the output caused by rerunning with the refitted codebook.Since $\mathcal{L}(\mathcal{G}_1)=\Vert R_1X\Vert_F^2$, completing the square in \eqref{eq:exact} gives $\mathcal{L}(\mathcal{G}_2)-\mathcal{L}(\mathcal{G}_1)=\Vert\Delta X-R_1X\Vert_F^2-\Vert R_1X\Vert_F^2$,
so the rerun helps if and only if $\Vert\Delta X-R_1X\Vert_F<\Vert R_1X\Vert_F$: the displacement
has to lie in the open ball of radius $\Vert R_1X\Vert_F$ centred at $R_1X$, that is, to point
towards the residual without overshooting it. Writing
$\langle R_1X,\Delta X\rangle_F=\Vert R_1X\Vert_F\Vert\Delta X\Vert_F\cos\theta$ for $\Delta X\neq0$,
the condition of the proposition reads $\cos\theta>\Vert\Delta X\Vert_F/(2\Vert R_1X\Vert_F)$: the
larger the change relative to the residual, the better aligned with it it has to be. This answers the
two questions a non-monotone procedure raises. \emph{Why can a rerun be worse?} Because a new
codebook changes rounding decisions throughout the sweep, and when those changes are large
relative to their alignment with the first-pass residual the term $\Vert\Delta X\Vert_F^2$
outweighs the correction. The condition fails in most layers on LeanQuant's grid at 3 and 4
bits (Table~\ref{tab:layers}) and in $0.6\%$ of layers on ours. \emph{How is it prevented?} Both sides of
\eqref{eq:exact} are available once the second pass has run, so the sign of
$\mathcal{L}(\mathcal{G}_2)-\mathcal{L}(\mathcal{G}_1)$ can be tested exactly and at negligible
cost: this test is the decision rule of \S\ref{sec:method-twopass}, which is therefore not a
heuristic but the evaluation of the condition of Proposition~\ref{prop:exact}. The last inequality
of the proposition is the output-space counterpart of \eqref{eq:bound}: there the reference is the
frozen objective and the displacement that of the trajectory, here the reference is the
first-pass loss and the displacement that of the layer output. Neither can be evaluated before
the rerun, which is why \method{} tests after it instead of predicting.

The size of this gain depends on the first codebook: from a better single-pass codebook the refit adds less (\S\ref{sec:results-lean}). However, a gain from the refit does not mean that the first codebook was poorly fitted. Even a codebook
that minimizes the weighted error of the starting weights,
$\sum_{r,k}d_k\operatorname{dist}(\Wstar_{rk},\mathcal{G}_r)^2$, the best any fit made before the
sweep can achieve, is fitted on values the engine does not round; it would also minimize
$\mathcal{L}$ only if the sweep did not move the weights. Conversely, \method{} does not reach the
closed-loop optimum either: the refit ignores how the trajectory depends on the codebook, so even
a codebook that the refit returns unchanged need not minimize $\mathcal{L}$, and iterating does not
approach such an optimum (Appendix~\ref{app:threepass}). Codebooks that take this dependence into
account by construction, for instance by iterating refit and rerun with an acceptance test at
every step or by optimizing the levels through a differentiable relaxation of the sweep, are left
to future work.

The gain concentrates at 2 bits because the mismatch is produced by the rounding errors themselves:
the trajectory is the starting weight plus the propagated errors \eqref{eq:trajectory-def}. Over
the $31{,}248$ layers, the relative squared displacement
$\Vert\Wplus-\Wstar\Vert_F^2/\Vert\Wstar\Vert_F^2$ has a median of $0.051$, $0.012$ and $0.0038$ at
2, 3 and 4 bits with GPTQ, and of $0.036$, $0.0089$ and $0.0027$ with QuIP. Layer by layer it is
$12.4$ times larger at 2 bits than at 4 with GPTQ (interquartile range $11.6$--$13.4$), $13.0$
times with QuIP ($12.2$--$14.0$), and $3.2$ times larger at 3 bits than at 4 with both. If the
errors fed back by the sweep behaved as white noise with the distortion of the optimal scalar
quantizer of a Gaussian source ($0.1175$, $0.03454$ and $0.009497$ of the variance at 2, 3 and 4
bits), these ratios would be $12.4$ and $3.6$; we offer this only as a heuristic. The tensor the
codebook should be fitted on thus departs from the one it is fitted on by an order of magnitude
more at 2 bits than at 4, and the gain of refitting shrinks accordingly.

\subsection{Discrepancy metrics}
\label{app:metrics}

\begin{table}[h]
\caption{\textbf{Discrepancy metrics at seed level}: single-pass codebook $\to$ \method{}, per-channel,
$n=18$ pairs per row. Wins and mean change with 95\% bootstrap CI; C4 perplexity and KL as
relative changes, top-1 agreement and flips as differences in percentage points. Means:
Table~\ref{tab:metrics}.}
\label{tab:metrics-stats}
\centering
\scriptsize
\setlength{\tabcolsep}{2pt}
\begin{tabular}{l rl rl rl rl}
\toprule
 & \multicolumn{2}{c}{C4 PPL} & \multicolumn{2}{c}{KL} & \multicolumn{2}{c}{top-1 (points)} & \multicolumn{2}{c}{flips (points)} \\
\cmidrule(lr){2-3}\cmidrule(lr){4-5}\cmidrule(lr){6-7}\cmidrule(lr){8-9}
bits & wins & mean [95\% CI] & wins & mean [95\% CI] & wins & mean [95\% CI] & wins & mean [95\% CI] \\
\midrule
\multicolumn{9}{l}{\textbf{QEP + GPTQ}}\\[1pt]
4 & 16/18 & -0.23\% [-0.29, -0.15] & 18/18 & -6.91\% [-8.74, -5.14] & 16/18 & +0.28 [+0.18, +0.39] & 12/18 & -0.15 [-0.32, +0.04] \\
3 & 18/18 & -0.56\% [-0.66, -0.45] & 18/18 & -6.29\% [-7.85, -4.89] & 18/18 & +0.56 [+0.40, +0.72] & 15/18 & -0.41 [-0.62, -0.23] \\
2 & 18/18 & -11.02\% [-14.36, -8.05] & 17/18 & -17.98\% [-25.96, -11.36] & 16/18 & +3.52 [+2.18, +5.15] & 17/18 & -2.89 [-4.39, -1.66] \\
\midrule
\multicolumn{9}{l}{\textbf{QEP + QuIP}}\\[1pt]
4 & 14/18 & -0.02\% [-0.03, -0.01] & 9/18 & +0.07\% [-0.48, +0.64] & 5/18 & -0.03 [-0.07, +0.01] & 8/18 & -0.01 [-0.08, +0.07] \\
3 & 18/18 & -0.13\% [-0.18, -0.09] & 14/18 & -1.17\% [-1.94, -0.40] & 15/18 & +0.14 [+0.05, +0.23] & 11/18 & -0.13 [-0.25, -0.02] \\
2 & 18/18 & -3.64\% [-4.00, -3.27] & 18/18 & -8.65\% [-9.60, -7.81] & 18/18 & +1.33 [+1.11, +1.56] & 17/18 & -0.67 [-1.01, -0.29] \\
\bottomrule
\end{tabular}
\end{table}

Definitions are in Appendix~\ref{app:setup-protocol}. \textbf{The discrepancy metrics agree with perplexity and are more sensitive at 3 and 4 bits.} With GPTQ, \method{} lowers the KL divergence to the FP16 model in 53 of 54 pairs, by $6$--$7\%$ at 3 and 4 bits where WikiText-2 perplexity moves by less than $1\%$, and by $18\%$ at 2 bits; top-1 agreement rises at every width, and flips fall significantly at 2 and 3 bits ($p<10^{-3}$) and not at 4 ($-0.15$ points, $p=0.06$). With QuIP the gains at 2 bits are significant on every metric, at 3 bits on C4 perplexity, KL and top-1 agreement, and at 4 bits only C4 perplexity moves ($-0.02\%$), which we read as no effect.
Perplexity on C4 validation data, which shares its corpus with the calibration set, moves in the same direction as on WikiText-2 with tighter intervals. \textbf{Replication.} The second campaign re-executes the comparison of Table~\ref{tab:stats} independently: at 2 bits \method{} lowers WikiText-2 perplexity by $13.4\%$ with GPTQ (95\% CI $[-17.9,-9.3]$, 17 of 18 pairs) and $5.2\%$ with QuIP ($[-6.1,-4.4]$, 18 of 18), against $15.5\%$ and $5.7\%$ in the main campaign; at 3 and 4 bits by $0.81\%$ and $0.39\%$ with GPTQ (18 of 18 pairs each), and by $0.07\%$ and $0.00\%$ with QuIP (14 and 9 of 18 pairs, neither significant; the main campaign gave $-0.20\%$, $p=0.001$, at 3 bits). The conclusion for QuIP at 3 bits is therefore weaker on perplexity than Table~\ref{tab:stats} suggests, and rests on the KL divergence ($-1.2\%$, $p=0.007$).

\subsection{Quantization time}
\label{app:timing}

\begin{table}[h]
\caption{\textbf{Quantization time}, single-pass codebook against \method{}, in minutes (both with
QEP; mean over the three bit-widths and two repetitions, one repetition for Llama-2-70B). Each
pair is timed in the same job on the same node, in alternating order; model loading and
evaluation are excluded.}
\label{tab:timing}
\centering
\small
\setlength{\tabcolsep}{4pt}
\begin{tabular}{l rrr rrr rrr}
\toprule
 & \multicolumn{3}{c}{QEP + GPTQ} & \multicolumn{3}{c}{QEP + QuIP} & \multicolumn{3}{c}{both engines} \\
\cmidrule(lr){2-4}\cmidrule(lr){5-7}\cmidrule(lr){8-10}
Model & 1 pass & +2P & ratio & 1 pass & +2P & ratio & 1 pass & +2P & ratio \\
\midrule
Llama-2-7B & 10.5 & 17.9 & 1.70$\times$ & 10.5 & 18.2 & 1.73$\times$ & 10.5 & 18.0 & 1.72$\times$ \\
Llama-2-13B & 16.6 & 26.5 & 1.59$\times$ & 16.9 & 28.3 & 1.67$\times$ & 16.8 & 27.4 & 1.63$\times$ \\
Llama-2-70B & 71.9 & 113.0 & 1.57$\times$ & 79.9 & 121.9 & 1.53$\times$ & 75.1 & 116.6 & 1.55$\times$ \\
Llama-3-8B & 12.3 & 21.3 & 1.74$\times$ & 12.6 & 21.6 & 1.71$\times$ & 12.5 & 21.4 & 1.72$\times$ \\
Mistral-7B & 11.2 & 18.6 & 1.66$\times$ & 11.4 & 18.9 & 1.66$\times$ & 11.3 & 18.7 & 1.66$\times$ \\
Sheared-2.7B & 6.6 & 11.5 & 1.75$\times$ & 6.7 & 11.5 & 1.73$\times$ & 6.6 & 11.5 & 1.74$\times$ \\
\bottomrule
\end{tabular}
\end{table}

\method{} takes $1.53$--$1.75\times$ the quantization time of the single pass
(Table~\ref{tab:timing}).
It is less than twice because only the sweep and the $k$-means are repeated: the calibration
forward passes, the accumulation of the Hessians, the propagation between blocks and the QEP correction, which together account for $34$--$44\%$ of the single-pass time, are done once. Pooled over both engines the ratio is $1.74\times$ on the 2.7B model, $1.66$--$1.72\times$ on the three 7--8B models, $1.63\times$ on Llama-2-13B and $1.55\times$ on Llama-2-70B: the relative overhead decreases with model size in our measurements, as the shared part grows. Evaluating the layer objective for the decision rule adds about $1\%$. The cost is offline and paid once; storage and inference are those of the single-pass codebook.

\subsection{Per-channel codebooks against uniform group-wise grids at their actual storage}
\label{app:pc-vs-g128}

\begin{table}[h]
\caption{\textbf{Per-channel codebook with \method{} against the uniform group-wise grid}
($g{=}128$), both with QEP, at their effective bits per weight (original grid; WikiText-2
perplexity, mean over six models and three seeds; bold = lower). The uniform grid stores a
half-precision scale and zero-point per 128 weights ($0.25$ bits per weight); the per-channel
codebook stores $2^{b}$ half-precision levels per row (range over models). Paired statistics as
in Table~\ref{tab:stats}, uniform $g{=}128$ $\to$ per-channel \method{}.}
\label{tab:pc-vs-g128}
\centering
\footnotesize
\setlength{\tabcolsep}{3.5pt}
\begin{tabular}{l rr rr rlr}
\toprule
 & \multicolumn{2}{c}{uniform, $g{=}128$} & \multicolumn{2}{c}{per-channel codebook +2P} & \multicolumn{3}{c}{paired change} \\
\cmidrule(lr){2-3}\cmidrule(lr){4-5}\cmidrule(lr){6-8}
bits & bits/weight & PPL & bits/weight & PPL & wins & mean [95\% CI] & $p$ \\
\midrule
\multicolumn{8}{l}{\textbf{QEP + GPTQ}}\\[1pt]
4 & 4.25 & \textbf{5.531} & 4.025--4.086 & 5.607 & 1/18 & +1.5\% [+0.7, +2.1] & $0.999$ \\
3 & 3.25 & 6.336 & 3.013--3.043 & \textbf{6.210} & 10/18 & -1.1\% [-3.5, +0.8] & $0.500$ \\
2 & 2.25 & 29.51 & 2.006--2.022 & \textbf{14.64} & 18/18 & -32.2\% [-41.7, -23.4] & $<\!10^{-4}$ \\
\midrule
\multicolumn{8}{l}{\textbf{QEP + QuIP}}\\[1pt]
4 & 4.25 & \textbf{5.470} & 4.025--4.086 & 5.504 & 0/18 & +0.6\% [+0.5, +0.7] & $1.000$ \\
3 & 3.25 & 6.052 & 3.013--3.043 & \textbf{5.961} & 18/18 & -1.5\% [-2.0, -0.9] & $<\!10^{-4}$ \\
2 & 2.25 & 18.46 & 2.006--2.022 & \textbf{9.77} & 18/18 & -34.5\% [-42.5, -27.7] & $<\!10^{-4}$ \\
\bottomrule
\end{tabular}
\end{table}

\begin{table}[h]
\caption{\textbf{Per model}: per-channel codebook with \method{} (+2P) against the uniform
group-wise grid ($g{=}128$), both with QEP (original grid, WikiText-2 perplexity, mean of 3 seeds;
bold = lower). Bits per weight: $2.01$, $3.03$ and $4.05$ on average for the per-channel codebook
(ranges in Table~\ref{tab:pc-vs-g128}) against $2.25$, $3.25$ and $4.25$ for the group-wise grid.}
\label{tab:pc-vs-g128-models}
\centering
\small
\begin{tabular}{l rr rr rr}
\toprule
 & \multicolumn{2}{c}{2 bits} & \multicolumn{2}{c}{3 bits} & \multicolumn{2}{c}{4 bits} \\
\cmidrule(lr){2-3}\cmidrule(lr){4-5}\cmidrule(lr){6-7}
Model & +2P & $g{=}128$ & +2P & $g{=}128$ & +2P & $g{=}128$ \\
\midrule
\multicolumn{7}{l}{\textbf{QEP + GPTQ}}\\[1pt]
Llama-2-7B & \textbf{10.55} & 22.18 & \textbf{6.18} & 6.19 & 5.69 & \textbf{5.64} \\
Llama-2-13B & \textbf{8.75} & 10.91 & 5.45 & \textbf{5.37} & 5.08 & \textbf{4.96} \\
Llama-2-70B & \textbf{5.81} & 6.96 & \textbf{3.82} & 3.84 & 3.49 & \textbf{3.42} \\
Llama-3-8B & \textbf{34.93} & 101.50 & \textbf{8.16} & 9.15 & \textbf{6.75} & 6.77 \\
Mistral-7B & \textbf{13.54} & 15.29 & 5.97 & \textbf{5.80} & 5.49 & \textbf{5.35} \\
Sheared-2.7B & \textbf{14.29} & 20.24 & 7.68 & 7.68 & 7.14 & \textbf{7.05} \\
\midrule
\multicolumn{7}{l}{\textbf{QEP + QuIP}}\\[1pt]
Llama-2-7B & \textbf{9.53} & 15.32 & \textbf{6.04} & 6.09 & 5.63 & \textbf{5.59} \\
Llama-2-13B & \textbf{7.56} & 10.06 & \textbf{5.30} & 5.33 & 5.01 & \textbf{4.97} \\
Llama-2-70B & \textbf{5.19} & 6.46 & \textbf{3.71} & 3.80 & 3.43 & \textbf{3.41} \\
Llama-3-8B & \textbf{15.91} & 50.05 & \textbf{7.51} & 7.79 & 6.53 & \textbf{6.48} \\
Mistral-7B & \textbf{8.73} & 11.65 & \textbf{5.70} & 5.74 & 5.37 & \textbf{5.34} \\
Sheared-2.7B & \textbf{11.73} & 17.20 & \textbf{7.51} & 7.57 & 7.07 & \textbf{7.04} \\
\bottomrule
\end{tabular}
\end{table}

A group-wise grid fitted when its group is reached is a form of calibration on the trajectory
(Appendix~\ref{app:g128}), and it is the natural alternative to \method{}. It is not free: every
128 weights carry their own scale and zero-point, $0.25$ bits per weight when both are stored in
half precision as in our runs, or $0.14$--$0.16$ if the zero-point is packed into $b$ bits. Per
model and engine (Table~\ref{tab:pc-vs-g128-models}), the per-channel codebook with \method{} is
below the uniform group-wise grid in 12 of 12 cells at 2 bits (by $11$--$68\%$), in 10 of 12 at 3
bits, and in 1 of 12 at 4 bits, where the group-wise grid is ahead by up to $2.5\%$. Table~\ref{tab:pc-vs-g128} compares the two at
what they store. At 2 bits the per-channel codebook with \method{} has the lower perplexity in all
36 pairs while storing $0.23$--$0.24$ fewer bits per weight; at 3 bits it is lower in all 18 pairs
with QuIP and tied with GPTQ, again at lower storage; at 4 bits the uniform group-wise grid is
better by $1.5\%$ with GPTQ and $0.6\%$ with QuIP and stores $0.16$--$0.22$ more bits per weight.
Most of the 2-bit advantage belongs to the learned per-channel codebook, not to the refit
(Table~\ref{tab:main}); what the refit contributes is the trajectory-aware calibration that a
group-wise grid obtains through its metadata. The uniform grid here is the min--max grid of the
GPTQ reference, and a group-wise \emph{codebook} costs $0.5$--$2$ bits per weight
(Appendix~\ref{app:g128}). We conclude that \method{} is the appropriate tool when storage is the
binding constraint --- per-channel grids and low bit-widths --- and that at 4 bits, or in formats
that fix a per-block scale such as MXFP4 and NVFP4, group-wise calibration already provides what
the refit would add.

\subsection{Comparison with GPTVQ}
\label{app:gptvq}

\begin{table}[h]
\caption{\textbf{GPTVQ 1D against per-channel \method{}} on the five models for which GPTVQ runs
completed (Llama-2-7B, Llama-2-13B, Llama-3-8B, Mistral-7B, Sheared-2.7B; WikiText-2 perplexity).
Mean and median are over the (model, seed) pairs that both configurations completed; ``lower''
counts the pairs in which the row is below GPTVQ, and the change is relative to GPTVQ. The rows
with QuIP are a cross-lane comparison. GPTVQ's bits per weight include its 8-bit centroids and one
half-precision scale per codebook.}
\label{tab:gptvq}
\centering
\footnotesize
\setlength{\tabcolsep}{3pt}
\begin{tabular}{l r rr r l r}
\toprule
method & bits/weight & mean & median & lower & mean $\Delta$ [95\% CI] & median $\Delta$ \\
\midrule
\multicolumn{7}{l}{\textit{4-bit} (GPTVQ 1D: 11 runs)}\\[1pt]
GPTVQ 1D (no QEP) & 4.14 & 6.209 & 5.697 & --- & --- & --- \\
GPTQ codebook +2P, no QEP & 4.04--4.09 & 6.015 & 5.722 & 2/11 & -1.8\% [-9.1, +2.5] & +0.9\% \\
QEP + GPTQ codebook +2P & 4.04--4.09 & 5.943 & 5.691 & 5/11 & -2.9\% [-10.1, +1.1] & +0.2\% \\
QEP + QuIP codebook +2P & 4.04--4.09 & 5.840 & 5.624 & 11/11 & -4.6\% [-11.6, -0.7] & -1.1\% \\
\midrule
\multicolumn{7}{l}{\textit{3-bit} (GPTVQ 1D: 14 runs)}\\[1pt]
GPTVQ 1D (no QEP) & 3.16 & 6.947 & 7.495 & --- & --- & --- \\
GPTQ codebook +2P, no QEP & 3.02--3.04 & 6.940 & 6.331 & 2/14 & +0.1\% [-5.0, +4.2] & +1.1\% \\
QEP + GPTQ codebook +2P & 3.02--3.04 & 6.726 & 6.188 & 8/14 & -2.9\% [-7.6, +0.6] & -1.1\% \\
QEP + QuIP codebook +2P & 3.02--3.04 & 6.471 & 6.074 & 14/14 & -6.4\% [-11.0, -3.1] & -3.5\% \\
\midrule
\multicolumn{7}{l}{\textit{2-bit} (GPTVQ 1D: 15 runs)}\\[1pt]
GPTVQ 1D (no QEP) & 2.19 & 20.57 & 18.80 & --- & --- & --- \\
GPTQ codebook +2P, no QEP & 2.01--2.02 & 20.60 & 16.57 & 7/15 & +5.3\% [-12.8, +25.1] & +1.5\% \\
QEP + GPTQ codebook +2P & 2.01--2.02 & 16.90 & 13.09 & 12/15 & -12.2\% [-30.8, +8.5] & -23.0\% \\
QEP + QuIP codebook +2P & 2.01--2.02 & 10.72 & 9.63 & 15/15 & -39.7\% [-49.7, -31.1] & -35.5\% \\
\bottomrule
\end{tabular}
\end{table}

We ran the official GPTVQ implementation inside our pipeline with the hyperparameters of its
published scripts (groups of 256 columns, 100 EM iterations with Mahalanobis initialization,
Hessian-weighted assignments, the centroid update and 8-bit codebooks), in its 1D and 2D variants
at $b+0.125$ nominal bits per weight. Calibration data, seeds, sequential quantization of
sub-layers and metrics are those of the rest of the paper, and GPTVQ is run without QEP.

When neither side uses QEP, GPTVQ 1D and GPTQ with our codebook and \method{} are not separated at 2 bits (7 of 15 pairs, CI containing zero), and GPTVQ is lower in most pairs at 3 and 4 bits (12 of 14 and 9 of 11), by about $1\%$ in median, while storing $0.05$--$0.18$ more bits per weight (Table~\ref{tab:gptvq}). With QEP, the GPTQ lane of \method{} is lower than GPTVQ in 12 of 15 pairs at 2 bits (median $-23\%$) and comparable at 3 and 4 bits, and the QuIP lane is lower than GPTVQ 1D in all 40 pairs. Medians and pair counts are more reliable than means here, because GPTVQ is unstable on Mistral-7B in our runs (perplexity between $21.6$ and $50.3$ at 2 bits, and $8.7$ in one 4-bit run against $5.6$ in another). On Llama-2-70B the 2D variant reaches $5.47$ at 2 bits (two seeds) and $3.72$ at 3 bits, at $2.13$ and $3.13$ bits per weight, which places it between the GPTQ lane of \method{} ($5.73$, $3.83$) and its QuIP lane ($5.20$, $3.71$) on the same seeds. GPTVQ is also slower: $2.4$--$6.2$ hours for the five smaller models, $12$--$13$ times the time of \method{} with GPTQ, and $14$--$17$ hours for the 2D variant on Llama-2-70B (indicative, since these times come from quality runs on different nodes). GPTVQ, and its 2D variant in particular, is thus a strong grid at a higher storage and compute cost.

%% file: tables/tab_layer_weighting.tex
\midrule
\multicolumn{6}{l}{\textit{4-bit}}\\[1pt]
 & 1P, $H_{jj}$, 20 it.\ (pipeline $\mathcal{G}_1$) & 1.000 & 1.000 & 1.000 & 1.000 \\
 & 1P, $H_{jj}$, 200 it.\ (compute-matched) & 0.949 & 0.954 & 0.875 & 0.878 \\
 & 1P, $H_{jj}$, best of 5 random restarts & 1.000 & 1.000 & 1.000 & 1.000 \\
 & 1P, $H_{jj}$, equispaced init.\ (E14) & 0.982 & 0.993 & 1.091 & 1.092 \\
 & 1P, $d_k$ weighting & 0.995 & 0.893 & 1.006 & 0.996 \\
 & 1P, $d_k$ weighting, 200 it. & 0.866 & 0.794 & 0.866 & 0.865 \\
 & \textbf{2P, $H_{jj}$ refit (pipeline $\mathcal{G}_2$)} & 0.977 & 0.959 & 0.994 & 0.991 \\
 & 2P, $H_{jj}$ refit, 200 it. & 0.924 & 0.912 & 0.876 & 0.865 \\
 & 2P, unweighted (Lloyd) refit & 0.975 & 0.920 & 0.999 & 0.989 \\
 & 2P, $H_{jj}$ refit, equispaced init.\ (E16) & 1.012 & 0.991 & 1.104 & 1.096 \\
 & 2P, $d_k$ refit (weighting of eq.~\ref{eq:loss}) & 0.919 & 0.848 & 0.998 & 0.985 \\
 & 2P, $d_k$ refit, 200 it. & 0.811 & 0.749 & 0.866 & 0.849 \\
 & 2P, $d_k$ on both passes & 0.871 & 0.875 & 0.992 & 0.988 \\
 & 2P, $H_{jj}$ refit on the trajectory of an unrelated (equispaced) $\mathcal{G}_1$ & 0.994 & 0.992 & 0.999 & 0.999 \\
 & 2P, $H_{jj}$ refit on the trajectory of a $d_k$-weighted $\mathcal{G}_1$ & 0.982 & 0.984 & 0.996 & 0.996 \\
 & 3P, $H_{jj}$ refit on the second-pass trajectory & 0.987 & 0.957 & 0.995 & 0.991 \\
\midrule
\multicolumn{6}{l}{\textit{2-bit}}\\[1pt]
 & 1P, $H_{jj}$, 20 it.\ (pipeline $\mathcal{G}_1$) & 1.000 & 1.000 & 1.000 & 1.000 \\
 & 1P, $H_{jj}$, 200 it.\ (compute-matched) & 1.000 & 1.000 & 1.002 & 1.001 \\
 & 1P, $H_{jj}$, best of 5 random restarts & 1.000 & 1.000 & 1.000 & 1.000 \\
 & 1P, $H_{jj}$, equispaced init.\ (E14) & 0.940 & 0.969 & 1.011 & 1.009 \\
 & 1P, $d_k$ weighting & 1.077 & 0.940 & 1.036 & 0.997 \\
 & 1P, $d_k$ weighting, 200 it. & 1.073 & 0.939 & 1.036 & 0.997 \\
 & \textbf{2P, $H_{jj}$ refit (pipeline $\mathcal{G}_2$)} & 0.892 & 0.938 & 0.987 & 0.994 \\
 & 2P, $H_{jj}$ refit, 200 it. & 0.897 & 0.938 & 0.987 & 0.995 \\
 & 2P, unweighted (Lloyd) refit & 1.496 & 0.912 & 0.983 & 0.988 \\
 & 2P, $H_{jj}$ refit, equispaced init.\ (E16) & 0.901 & 0.942 & 1.008 & 1.012 \\
 & 2P, $d_k$ refit (weighting of eq.~\ref{eq:loss}) & 0.924 & 0.877 & 0.982 & 0.987 \\
 & 2P, $d_k$ refit, 200 it. & 0.922 & 0.877 & 0.982 & 0.987 \\
 & 2P, $d_k$ on both passes & 0.869 & 0.897 & 0.986 & 0.994 \\
 & 2P, $H_{jj}$ refit on the trajectory of an unrelated (equispaced) $\mathcal{G}_1$ & 0.895 & 0.946 & 0.986 & 0.995 \\
 & 2P, $H_{jj}$ refit on the trajectory of a $d_k$-weighted $\mathcal{G}_1$ & 0.914 & 0.959 & 0.990 & 0.999 \\
 & 3P, $H_{jj}$ refit on the second-pass trajectory & 0.899 & 0.881 & 0.987 & 0.984 \\

%% file: tables/tab_layer_weighting_text.tex
Table~\ref{tab:layer} carries six messages, each confined to this layer.

\textbf{The refit lowers the true objective, most where the grid is most
constrained.} The pipeline's own refit (2P, $H_{jj}$) lowers
$\mathcal{L}$ by $2.3\%$ and $0.6\%$ at 4 bits and by $10.8\%$ and $1.3\%$ at 2
bits, at blocks 0 and 31 respectively --- the same asymmetry between widths as
the grid-level result, and the same depth trend as
Table~\ref{tab:hist-stats}. A third pass is worse than the second in three of the
four cells ($+1.0$, $+0.05$ and $+0.7$ points) and $0.3$ points better in the
fourth, as at grid scale (Appendix~\ref{app:threepass}).

\textbf{The frozen objective is not a proxy for the rerun.} Every refit
started from the quantile initialization lowers $\Phi(\cdot\mid\Wplus)$, as
the hypothesis of Proposition~\ref{prop:frozen} requires (the equispaced
refit at block 31 does not even do that, $\Phi/\mathcal{L}_1=1.10$: $k$-means
finds a local optimum), but the ranking by $\Phi$ and the ranking by
$\mathcal{L}$ after the rerun disagree repeatedly. The unweighted (Lloyd) refit
at 2 bits, block 0, has $\Phi/\mathcal{L}_1=0.91$ and
$\mathcal{L}/\mathcal{L}_1=1.50$; the equispaced refit at 4 bits, block 0, has
$\Phi/\mathcal{L}_1=0.99$ and $\mathcal{L}/\mathcal{L}_1=1.01$. This is the gap that \S\ref{sec:theory} leaves open, measured: the
trajectory of the second pass moves by $0.5$--$1.3\sqrt{\mathcal{L}_1}$ in the
$D$-norm, of the same order as the loss itself, and where the refitted grid
lands relative to that moved trajectory is what decides $\mathcal{L}$.

\textbf{The LDL-prescribed weighting $d_k$ is not uniformly better as a
refit, but is never worse when used on both passes.} Refitting with $d_k$
instead of $H_{jj}$ lowers $\Phi$ further in every cell, as it must, and the
true objective at 4 bits ($0.919$ against $0.977$ at block 0) and at 2 bits on
block 31 ($0.982$ against $0.987$), but not at 2 bits on block 0 ($0.924$
against $0.892$). Used on the first pass alone it is neutral or harmful
($0.995$--$1.077$). Used on \emph{both} passes --- a $d_k$-weighted
$\mathcal{G}_1$, its own trajectory, a $d_k$-weighted refit --- it matches or
beats the pipeline in all four cells ($0.871$, $0.992$, $0.869$, $0.986$
against $0.977$, $0.994$, $0.892$, $0.987$). The weighting question is
therefore open at grid scale, with ``$d_k$ on both passes'' as the variant
worth running first.

\textbf{More $k$-means effort on $\Wstar$ is the binding constraint at 4 bits,
not the refit.} With the pipeline's 20-iteration budget the $k$-means is not
converged at 4 bits: 200 iterations on $\Wstar$, single pass, lower
$\mathcal{L}$ by $5.1\%$ and $12.5\%$ --- more than the refit does at that
width. At 2 bits the 20-iteration solver is converged (200 iterations change
$\mathcal{L}$ by $0.0\%$ and $+0.2\%$), and the refit is the remaining lever.
Random restarts never beat the quantile initialization on
$\Phi(\cdot\mid\Wstar)$. We read this as a caveat on the 3--4-bit rows of
Table~\ref{tab:stats} --- a converged solver is a cheaper improvement there,
which we have not run at grid scale --- and as evidence that the 2-bit gain is
not a solver-budget effect. The equispaced initialization is better single-pass
at block 0 (as E14 is at grid scale) and worse at block 31, and the refit on
top of it is worse than on the quantile grid at 4 bits, which matches the
inconsistent E16 rows of Table~\ref{tab:lean-permodel}.

\textbf{Weighting matters for the refit at 2 bits.} The unweighted refit
diverges at 2 bits, block 0 ($+50\%$), where the $H_{jj}$-weighted refit gains
$10.8\%$: with four levels, where the levels go is decided by the weights, and
a density-only fit follows the tails of the trajectory to the wrong place.
This is the layer-scale counterpart of the sensitivity to the weighting that
\S\ref{sec:results-lean} reports.

\input{tables/tab_layer_weighting_text2.tex}

%% file: tables/tab_layer_weighting_text2.tex
\textbf{At matched solver budget the refit still helps.} The compute-matched
objection is that a second pass buys the same as twice the $k$-means effort.
It does not on this layer: with 200 iterations on both the first fit and the
refit, the two-pass is still below the single pass at 4 bits ($0.924$ against
$0.949$ at block 0; $0.876$ against $0.875$ at block 31, i.e.\ equal) and at 2
bits, where the budget is irrelevant, by the full refit margin ($0.897$ and
$0.987$ against $1.000$ and $1.002$). With the $d_k$ weighting and 200
iterations the refit lowers the objective to $0.812$ at 4 bits, block 0, the
best value in the table.

\textbf{Whose trajectory?} The ladder of \S\ref{sec:ladder} cannot separate
``the trajectory induced by the same codebook'' from ``any trajectory of the
sweep''. Refitting $\mathcal{G}_2$ on the trajectory produced by an
\emph{unrelated} first pass (an equispaced-initialized grid, or a
$d_k$-weighted one) answers it at layer scale, and the answer depends on the
width. At 4 bits the own trajectory matters: refitting on an unrelated one
recovers little ($0.994$ and $0.982$ at block 0 against $0.977$; $0.999$ and
$0.996$ at block 31 against $0.994$). At 2 bits it does not: the refit on the
equispaced first pass's trajectory is as good as on the pipeline's own
($0.895$ against $0.892$; $0.986$ against $0.987$). With four levels the drift
is dominated by the sweep rather than by which grid produced it, which is
consistent with the refit being a 2-bit phenomenon at grid scale and suggests
that, at 2 bits, the first pass need not even use the final grid --- a
cheaper first pass is a natural follow-up.

%% file: tables/tab_giant_pc.tex
\midrule
\multicolumn{7}{l}{\textit{4-bit}}\\[1pt]
E1: QEP+RtN, uniform & 6.012 & 5.166 & 3.624 & 7.967 & 5.868 & 7.411 \\
E2: QEP+RtN, codebook & 5.752 & 5.134 & 3.505 & 6.906 & 5.520 & 7.203 \\
E3: GPTQ, uniform & 6.079 & 5.155 & 3.590 & 274.9 & 5.620 & 7.474 \\
E4: GPTQ, codebook & 5.761 & 5.179 & 3.482 & 6.943 & 5.560 & 7.215 \\
E5: QEP+GPTQ, uniform & 5.964 & 5.114 & 3.569 & 10.17 & 5.537 & 7.289 \\
E6: QEP+GPTQ, codebook & 5.717 & 5.110 & 3.497 & 6.791 & 5.491 & 7.155 \\
E7: QEP+GPTQ, uniform, 2P & 6.778 & 5.129 & 3.636 & 8.621 & 5.893 & 7.805 \\
E8: QEP+GPTQ, codebook, 2P (ours) & 5.689 & 5.084 & 3.487 & 6.754 & 5.485 & 7.141 \\
E9: QEP+GPTQ, codebook, 3P & 5.711 & 5.089 & 3.481 & 6.761 & 5.490 & 7.142 \\
E10: QEP+GPTQ, LeanQuant grid & 5.706 & 5.039 & 3.484 & 6.763 & 5.438 & 7.167 \\
E11: E10 + two-pass & 5.708 & 5.044 & 3.482 & 6.772 & 5.445 & 7.173 \\
E12: E7 with MSE refit & 26.45$^{\dagger}$ & 7.046 & 3.641 & 7.731 & 6.526 & 14.00 \\
Q3: QuIP, uniform & 5.758 & 5.095 & 3.536 & 6.921 & 5.465 & 7.182 \\
Q4: QuIP, codebook & 5.652 & 5.029 & 3.428 & 6.575 & 5.376 & 7.088 \\
Q5: QEP+QuIP, uniform & 5.719 & 5.071 & 3.529 & 6.834 & 5.444 & 7.153 \\
Q6: QEP+QuIP, codebook & 5.634 & 5.004 & 3.426 & 6.535 & 5.368 & 7.064 \\
Q7: QEP+QuIP, uniform, 2P & 5.721 & 5.075 & 3.527 & 6.844 & 5.441 & 7.152 \\
Q8: QEP+QuIP, codebook, 2P (ours) & 5.625 & 5.005 & \textbf{3.425} & 6.530 & 5.371 & 7.068 \\
E13: Lean weight + our init & 6.004 & 8.463 & 3.612 & 7.292 & 5.687 & 7.463 \\
E14: our weight + Lean init & 5.655 & 5.017 & 3.449 & 6.673 & 5.412 & 7.110 \\
E15: E6 but grid fitted on $W$ & 5.716 & 5.120 & 3.493 & 6.790 & 5.502 & 7.158 \\
E16: E14 + two-pass & 5.660 & 5.013 & 3.450 & 6.645 & 5.414 & 7.127 \\
Q10: QEP+QuIP, LeanQuant grid & 5.618 & \textbf{4.994} & 3.434 & 6.554 & \textbf{5.362} & 7.055 \\
Q11: Q10 + two-pass & 5.623 & 5.001 & 3.434 & 6.554 & 5.365 & \textbf{7.054} \\
Q12: Q6 but grid fitted on $W$ & 5.629 & 5.005 & 3.425 & \textbf{6.529} & 5.371 & 7.067 \\
Q13: Q8 with Lean init & \textbf{5.612} & 5.000 & 3.434 & 6.555 & 5.367 & 7.068 \\
\midrule
\multicolumn{7}{l}{\textit{3-bit}}\\[1pt]
E1: QEP+RtN, uniform & 17.31 & 7.521 & 5.645 & 86.73 & 10.02 & 12.35 \\
E2: QEP+RtN, codebook & 6.241 & 5.587 & 3.845 & 8.626 & 6.069 & 7.817 \\
E3: GPTQ, uniform & 10.95 & 6.577 & 4.832 & 177.2 & 8.368 & 11.11 \\
E4: GPTQ, codebook & 6.357 & 5.718 & 3.843 & 8.602 & 6.189 & 7.911 \\
E5: QEP+GPTQ, uniform & 8.236 & 6.259 & 4.732 & 38.39 & 7.351 & 9.234 \\
E6: QEP+GPTQ, codebook & 6.202 & 5.509 & 3.838 & 8.310 & 6.001 & 7.704 \\
E7: QEP+GPTQ, uniform, 2P & 20.72 & 6.408 & 5.338 & 28.15 & 26.46 & 14.26 \\
E8: QEP+GPTQ, codebook, 2P (ours) & 6.178 & 5.455 & 3.821 & 8.161 & 5.968 & 7.676 \\
E9: QEP+GPTQ, codebook, 3P & 6.165 & 5.453 & 3.832 & 8.277 & 5.974 & 7.666 \\
E10: QEP+GPTQ, LeanQuant grid & 6.257 & 5.425 & 3.838 & 8.104 & 5.908 & 7.845 \\
E11: E10 + two-pass & 6.251 & 5.424 & 3.828 & 8.074 & 5.926 & 7.790 \\
E12: E7 with MSE refit & div. & 70.95 & 4.980 & 12.40 & 18.84 & 40.79 \\
Q3: QuIP, uniform & 7.390 & 6.280 & 4.526 & 11.64 & 6.609 & 8.776 \\
Q4: QuIP, codebook & 6.128 & 5.374 & 3.730 & 7.631 & 5.739 & 7.587 \\
Q5: QEP+QuIP, uniform & 6.933 & 5.940 & 4.446 & 9.973 & 6.428 & 8.362 \\
Q6: QEP+QuIP, codebook & 6.061 & 5.308 & 3.713 & 7.518 & 5.713 & 7.521 \\
Q7: QEP+QuIP, uniform, 2P & 6.987 & 5.969 & 4.480 & 10.11 & 6.467 & 8.424 \\
Q8: QEP+QuIP, codebook, 2P (ours) & 6.041 & 5.299 & 3.706 & 7.509 & 5.702 & 7.507 \\
E13: Lean weight + our init & 6.648$^{\dagger}$ & 16.77 & 4.047 & 9.795 & 6.543 & 8.352 \\
E14: our weight + Lean init & 6.134 & 5.365 & 3.760 & 7.761 & 5.802 & 7.683 \\
E15: E6 but grid fitted on $W$ & 6.199 & 5.512 & 3.836 & 8.351 & 6.000 & 7.686 \\
E16: E14 + two-pass & 6.105 & 5.358 & 3.755 & 7.792 & 5.812 & 7.671 \\
Q10: QEP+QuIP, LeanQuant grid & \textbf{6.019} & 5.290 & 3.692 & 7.467 & 5.669 & 7.479 \\
Q11: Q10 + two-pass & 6.023 & 5.287 & 3.689 & 7.467 & 5.669 & \textbf{7.460} \\
Q12: Q6 but grid fitted on $W$ & 6.062 & 5.307 & 3.709 & 7.496 & 5.717 & 7.534 \\
Q13: Q8 with Lean init & 6.022 & \textbf{5.280} & \textbf{3.689} & \textbf{7.454} & \textbf{5.664} & 7.487 \\
\midrule
\multicolumn{7}{l}{\textit{2-bit}}\\[1pt]
E1: QEP+RtN, uniform & $1.2{\times}10^{5}$ & 84\,299 & 25\,999 & $7.2{\times}10^{5}$ & 53\,808 & $1.2{\times}10^{5}$ \\
E2: QEP+RtN, codebook & 18.80 & 124.8 & 8.094 & 438.6 & 42.70 & 27.43 \\
E3: GPTQ, uniform & 10\,871$^{\dagger}$ & 1\,520 & 168.7 & $3.1{\times}10^{5}$ & 2\,104 & 2\,769 \\
E4: GPTQ, codebook & 14.49 & 14.38 & 7.522 & 44.46 & 26.62 & 19.39 \\
E5: QEP+GPTQ, uniform & 5\,732 & 2\,375 & 70.09 & $2.8{\times}10^{5}$ & 1\,622 & 1\,389 \\
E6: QEP+GPTQ, codebook & 11.95 & 13.09 & 6.131 & 41.18 & 15.83 & 16.58 \\
E7: QEP+GPTQ, uniform, 2P & $1.0{\times}10^{5}$ & 69\,654 & 10\,013 & $5.4{\times}10^{5}$ & 54\,355 & 91\,647$^{\dagger}$ \\
E8: QEP+GPTQ, codebook, 2P (ours) & 10.55 & 8.754 & 5.807 & 34.93 & 13.54 & 14.29 \\
E9: QEP+GPTQ, codebook, 3P & 10.82 & 8.968 & 5.783 & 37.09 & 13.94 & 14.45 \\
E10: QEP+GPTQ, LeanQuant grid & 14.06 & 11.54 & 6.002 & 53.05 & 16.24 & 18.97 \\
E11: E10 + two-pass & 14.24 & 133.2 & 5.852 & 54.85 & 15.89 & 21.22 \\
E12: E7 with MSE refit & div. & 2\,299 & 10.79 & 172.3 & 93.91 & 1\,568 \\
Q3: QuIP, uniform & 988.9 & 277.6 & 23.34 & 14\,344 & 251.1 & 423.9 \\
Q4: QuIP, codebook & 11.38 & 8.674 & 5.545 & 17.90 & 10.31 & 13.69 \\
Q5: QEP+QuIP, uniform & 723.8 & 94.90 & 16.50 & 3\,262 & 61.68 & 93.92 \\
Q6: QEP+QuIP, codebook & 10.08 & 7.942 & 5.381 & 17.40 & 9.366 & 12.37 \\
Q7: QEP+QuIP, uniform, 2P & 8\,370 & 582.7 & 29.96 & $1.5{\times}10^{5}$ & 156.9 & 168.7 \\
Q8: QEP+QuIP, codebook, 2P (ours) & \textbf{9.534} & 7.561 & \textbf{5.192} & 15.91 & \textbf{8.729} & \textbf{11.73} \\
E13: Lean weight + our init & 17.08$^{\dagger}$ & 378.0 & 6.703 & 103.4 & 28.08 & 30.76 \\
E14: our weight + Lean init & 12.27 & 10.00 & 5.975 & 33.53 & 13.97 & 15.61 \\
E15: E6 but grid fitted on $W$ & 11.77 & 40.91 & 6.046 & 37.87 & 16.05 & 17.23 \\
E16: E14 + two-pass & 11.20 & 13.91 & 5.723 & 33.99 & 13.60 & 14.23 \\
Q10: QEP+QuIP, LeanQuant grid & 9.963 & 7.965 & 5.404 & 17.17 & 9.424 & 12.22 \\
Q11: Q10 + two-pass & 41.71 & 7.677 & 8.309 & 16.99 & 22.66 & 47.36 \\
Q12: Q6 but grid fitted on $W$ & 9.814 & 7.911 & 5.354 & 16.59 & 9.252 & 12.45 \\
Q13: Q8 with Lean init & 9.635 & \textbf{7.558} & 5.205 & \textbf{15.86} & 8.819 & 11.76 \\

%% file: tables/tab_giant_g128.tex
\midrule
\multicolumn{7}{l}{\textit{4-bit (nominal)}}\\[1pt]
E1: QEP+RtN, uniform & 5.682 & 4.964 & 3.435 & 6.588 & 5.373 & 7.150 \\
E2: QEP+RtN, codebook & 5.661 & 5.006 & 3.431 & 6.624 & 5.383 & 7.113 \\
E3: GPTQ, uniform & 5.724 & 4.986 & 3.422 & 12.76 & 5.387 & 7.085 \\
E4: GPTQ, codebook & 5.665 & 5.024 & 3.434 & 6.678 & 5.386 & 7.105 \\
E5: QEP+GPTQ, uniform & 5.639 & 4.963 & 3.416 & 6.767 & 5.351 & 7.048 \\
E6: QEP+GPTQ, codebook & 5.652 & 5.016 & 3.431 & 6.583 & 5.376 & 7.081 \\
E7: QEP+GPTQ, uniform, 2P & 5.666 & 4.964 & 3.418 & 6.828 & 5.353 & 7.049 \\
E8: QEP+GPTQ, codebook, 2P (ours) & 5.650 & 5.026 & 3.436 & 6.593 & 5.382 & 7.092 \\
E9: QEP+GPTQ, codebook, 3P & 5.656 & 5.025 & 3.436 & 6.600 & 5.386 & 7.093 \\
E10: QEP+GPTQ, LeanQuant grid & 5.563 & \textbf{4.951} & 3.394 & 6.401 & 5.330 & 7.013 \\
E11: E10 + two-pass & 5.571 & 4.954 & 3.394 & 6.411 & 5.330 & 7.021 \\
E12: E7 with MSE refit & 5.982 & 4.995 & 3.425 & 7.087 & 5.707 & 7.067 \\
Q3: QuIP, uniform & 5.603 & 4.978 & 3.410 & 6.527 & 5.348 & 7.062 \\
Q4: QuIP, codebook & 5.633 & 5.005 & 3.419 & 6.539 & 5.359 & 7.070 \\
Q5: QEP+QuIP, uniform & 5.587 & 4.966 & 3.408 & 6.477 & 5.345 & 7.036 \\
Q6: QEP+QuIP, codebook & 5.621 & 4.991 & 3.418 & 6.499 & 5.355 & 7.052 \\
Q7: QEP+QuIP, uniform, 2P & 5.593 & 4.967 & 3.407 & 6.480 & 5.342 & 7.035 \\
Q8: QEP+QuIP, codebook, 2P (ours) & 5.628 & 5.000 & 3.422 & 6.519 & 5.361 & 7.057 \\
E13: Lean weight + our init & 5.750 & 5.110 & 3.466 & 6.932 & 5.453 & 7.294 \\
E14: our weight + Lean init & \textbf{5.554} & 4.953 & 3.390 & \textbf{6.386} & 5.328 & 7.021 \\
E15: E6 but grid fitted on $W$ & 5.671 & 5.030 & 3.442 & 6.632 & 5.396 & 7.105 \\
E16: E14 + two-pass & 5.562 & 4.952 & 3.391 & 6.394 & 5.325 & 7.015 \\
Q10: QEP+QuIP, LeanQuant grid & 5.569 & 4.954 & 3.389 & 6.389 & 5.323 & \textbf{7.008} \\
Q11: Q10 + two-pass & 5.567 & 4.956 & 3.391 & 6.397 & \textbf{5.322} & 7.009 \\
Q12: Q6 but grid fitted on $W$ & 5.635 & 5.006 & 3.426 & 6.529 & 5.371 & 7.074 \\
Q13: Q8 with Lean init & 5.563 & 4.953 & \textbf{3.389} & 6.398 & 5.322 & 7.013 \\
\midrule
\multicolumn{7}{l}{\textit{3-bit (nominal)}}\\[1pt]
E1: QEP+RtN, uniform & 6.346 & 5.403 & 3.876 & 10.41 & 5.912 & 7.903 \\
E2: QEP+RtN, codebook & 6.072 & 5.315 & 3.694 & 7.753 & 5.807 & 7.652 \\
E3: GPTQ, uniform & 6.416 & 5.462 & 3.867 & 29.31 & 6.027 & 7.930 \\
E4: GPTQ, codebook & 6.108 & 5.339 & 3.712 & 7.774 & 5.824 & 7.586 \\
E5: QEP+GPTQ, uniform & 6.187 & 5.370 & 3.838 & 9.149 & 5.797 & 7.679 \\
E6: QEP+GPTQ, codebook & 6.049 & 5.321 & 3.702 & 7.520 & 5.779 & 7.541 \\
E7: QEP+GPTQ, uniform, 2P & 6.234 & 5.369 & 3.841 & 10.52 & 5.801 & 7.683 \\
E8: QEP+GPTQ, codebook, 2P (ours) & 6.084 & 5.338 & 3.725 & 7.566 & 5.817 & 7.584 \\
E9: QEP+GPTQ, codebook, 3P & 6.105 & 5.348 & 3.730 & 7.604 & 5.822 & 7.581 \\
E10: QEP+GPTQ, LeanQuant grid & 5.956 & 5.240 & 3.682 & 7.358 & 5.657 & 7.460 \\
E11: E10 + two-pass & 5.946 & 5.226 & 3.680 & 7.371 & 5.656 & 7.457 \\
E12: E7 with MSE refit & 7.916 & 5.496 & 3.861 & 9.438 & 8.189 & 7.827 \\
Q3: QuIP, uniform & 6.217 & 5.435 & 3.820 & 8.136 & 5.782 & 7.719 \\
Q4: QuIP, codebook & 6.050 & 5.321 & 3.678 & 7.470 & 5.670 & 7.514 \\
Q5: QEP+QuIP, uniform & 6.089 & 5.327 & 3.796 & 7.794 & 5.740 & 7.565 \\
Q6: QEP+QuIP, codebook & 5.982 & 5.268 & 3.664 & 7.345 & 5.654 & 7.450 \\
Q7: QEP+QuIP, uniform, 2P & 6.085 & 5.337 & 3.794 & 7.824 & 5.743 & 7.586 \\
Q8: QEP+QuIP, codebook, 2P (ours) & 6.010 & 5.293 & 3.681 & 7.414 & 5.687 & 7.494 \\
E13: Lean weight + our init & 6.207 & 5.468 & 3.786 & 8.374 & 6.054 & 7.869 \\
E14: our weight + Lean init & 5.922 & 5.214 & 3.660 & 7.295 & 5.633 & 7.416 \\
E15: E6 but grid fitted on $W$ & 6.126 & 5.367 & 3.745 & 7.661 & 5.854 & 7.621 \\
E16: E14 + two-pass & \textbf{5.912} & \textbf{5.206} & 3.659 & 7.305 & 5.610 & 7.391 \\
Q10: QEP+QuIP, LeanQuant grid & 5.959 & 5.227 & \textbf{3.646} & 7.288 & 5.618 & 7.401 \\
Q11: Q10 + two-pass & 5.933 & 5.222 & 3.649 & \textbf{7.288} & 5.602 & \textbf{7.382} \\
Q12: Q6 but grid fitted on $W$ & 6.031 & 5.323 & 3.694 & 7.464 & 5.727 & 7.529 \\
Q13: Q8 with Lean init & 5.940 & 5.215 & 3.649 & 7.298 & \textbf{5.596} & 7.391 \\
\midrule
\multicolumn{7}{l}{\textit{2-bit (nominal)}}\\[1pt]
E1: QEP+RtN, uniform & 34.84 & 12.81 & 8.802 & 1\,599 & 24.93 & 44.08 \\
E2: QEP+RtN, codebook & 11.49 & 8.485 & 5.263 & 34.83 & 11.76 & 16.48 \\
E3: GPTQ, uniform & 460.7 & 16.56 & 8.165 & 1\,689 & 24.59 & 47.86 \\
E4: GPTQ, codebook & 10.51 & 8.201 & 5.405 & 19.99 & 11.70 & 12.82 \\
E5: QEP+GPTQ, uniform & 22.18 & 10.91 & 6.958 & 101.5 & 15.29 & 20.24 \\
E6: QEP+GPTQ, codebook & 9.430 & 7.564 & 5.184 & 16.82 & 9.280 & 11.79 \\
E7: QEP+GPTQ, uniform, 2P & 33.58 & 11.03 & 7.112 & 117.7 & 17.05 & 23.27 \\
E8: QEP+GPTQ, codebook, 2P (ours) & 9.500 & 7.645 & 5.230 & 18.54 & 9.476 & 11.83 \\
E9: QEP+GPTQ, codebook, 3P & 9.476 & 7.623 & 5.263 & 17.97 & 9.485 & 11.97 \\
E10: QEP+GPTQ, LeanQuant grid & 9.131 & 7.397 & 5.161 & 15.41 & 8.738 & 11.53 \\
E11: E10 + two-pass & 9.166 & 7.348 & 5.136 & 15.02 & 8.723 & 11.32 \\
E12: E7 with MSE refit & 22.93 & 284.4 & 9.395 & 57.83 & 47.88 & 21.81 \\
Q3: QuIP, uniform & 36.62 & 15.25 & 6.936 & 290.4 & 16.67 & 29.92 \\
Q4: QuIP, codebook & 9.926 & 7.718 & 5.085 & 15.33 & 8.679 & 11.78 \\
Q5: QEP+QuIP, uniform & 15.32 & 10.06 & 6.459 & 50.05 & 11.65 & 17.20 \\
Q6: QEP+QuIP, codebook & 8.843 & 7.245 & 5.009 & 14.40 & 8.259 & 10.90 \\
Q7: QEP+QuIP, uniform, 2P & 15.60 & 10.05 & 6.461 & 48.57 & 11.74 & 17.70 \\
Q8: QEP+QuIP, codebook, 2P (ours) & 9.020 & 7.333 & 5.051 & 14.93 & 8.354 & 11.01 \\
E13: Lean weight + our init & 10.16 & 8.398 & 5.380 & 25.74 & 11.85 & 13.23 \\
E14: our weight + Lean init & 8.978 & 7.313 & 5.067 & 14.59 & 8.404 & 11.09 \\
E15: E6 but grid fitted on $W$ & 9.728 & 8.123 & 5.460 & 18.05 & 10.15 & 12.36 \\
E16: E14 + two-pass & 8.927 & 7.243 & 5.048 & 14.44 & 8.340 & 11.02 \\
Q10: QEP+QuIP, LeanQuant grid & \textbf{8.777} & 7.269 & 5.015 & 14.40 & 8.216 & \textbf{10.76} \\
Q11: Q10 + two-pass & 8.782 & \textbf{7.195} & \textbf{4.984} & 14.44 & \textbf{8.107} & 10.78 \\
Q12: Q6 but grid fitted on $W$ & 9.447 & 7.715 & 5.200 & 15.42 & 8.936 & 11.73 \\
Q13: Q8 with Lean init & 8.852 & 7.212 & 4.994 & \textbf{14.36} & 8.109 & 10.80 \\

%% file: tables/tab_main_2bit_std.tex
Llama-2-7B & 5.472 & 11.95{\scriptsize$\pm$0.35} & 10.55{\scriptsize$\pm$0.26} & 10.08{\scriptsize$\pm$0.27} & 9.53{\scriptsize$\pm$0.34} \\
Llama-2-13B & 4.884 & 13.09{\scriptsize$\pm$1.46} & 8.75{\scriptsize$\pm$0.23} & 7.94{\scriptsize$\pm$0.10} & 7.56{\scriptsize$\pm$0.10} \\
Llama-2-70B & 3.321 & 6.13{\scriptsize$\pm$0.16} & 5.81{\scriptsize$\pm$0.15} & 5.38{\scriptsize$\pm$0.07} & 5.19{\scriptsize$\pm$0.05} \\
Llama-3-8B & 6.136 & 41.18{\scriptsize$\pm$4.31} & 34.93{\scriptsize$\pm$2.05} & 17.40{\scriptsize$\pm$0.17} & 15.91{\scriptsize$\pm$0.43} \\
Mistral-7B & 5.252 & 15.83{\scriptsize$\pm$1.16} & 13.54{\scriptsize$\pm$0.72} & 9.37{\scriptsize$\pm$0.07} & 8.73{\scriptsize$\pm$0.09} \\
Sheared-2.7B & 6.906 & 16.58{\scriptsize$\pm$0.38} & 14.29{\scriptsize$\pm$0.36} & 12.37{\scriptsize$\pm$0.39} & 11.73{\scriptsize$\pm$0.31} \\

%% file: tables/tab_stats_g128.tex
\midrule
\multicolumn{8}{l}{\textbf{QEP + GPTQ}}\\[1pt]
4 & 1/18 & +0.12\% & [+0.05, +0.18] & +0.16\% & -0.39\% & +0.26\% & $0.999$ \\
3 & 0/18 & +0.56\% & [+0.49, +0.64] & +0.59\% & +0.22\% & +0.92\% & $1.000$ \\
2 & 1/18 & +2.55\% & [+1.03, +4.47] & +0.82\% & -0.12\% & +14.26\% & $1.000$ \\
\midrule
\multicolumn{8}{l}{\textbf{QEP + QuIP}}\\[1pt]
4 & 2/18 & +0.15\% & [+0.09, +0.21] & +0.15\% & -0.06\% & +0.37\% & $1.000$ \\
3 & 0/18 & +0.59\% & [+0.48, +0.71] & +0.54\% & +0.21\% & +1.17\% & $1.000$ \\
2 & 1/18 & +1.66\% & [+1.13, +2.36] & +1.43\% & -0.02\% & +6.27\% & $1.000$ \\

%% file: tables/tab_ladder_stats.tex
\midrule
\multicolumn{7}{l}{\textbf{QEP + GPTQ}}\\[1pt]
4 & 10/18 & -0.05\% [-0.12, +0.02] & $0.084$ & 17/18 & -0.35\% [-0.44, -0.26] & $<\!10^{-4}$ \\
3 & 8/18 & -0.03\% [-0.22, +0.12] & $0.617$ & 18/18 & -0.75\% [-1.17, -0.44] & $<\!10^{-4}$ \\
2 & 7/18 & -9.25\% [-22.09, +1.03] & $0.433$ & 18/18 & -15.47\% [-19.75, -11.73] & $<\!10^{-4}$ \\
\midrule
\multicolumn{7}{l}{\textbf{QEP + QuIP}}\\[1pt]
4 & 8/18 & +0.02\% [-0.02, +0.05] & $0.752$ & 10/18 & -0.02\% [-0.08, +0.03] & $0.261$ \\
3 & 8/18 & +0.03\% [-0.07, +0.13] & $0.584$ & 14/18 & -0.20\% [-0.30, -0.10] & $0.001$ \\
2 & 3/18 & +1.53\% [+0.57, +2.67] & $0.998$ & 18/18 & -5.71\% [-6.66, -4.88] & $<\!10^{-4}$ \\

%% file: tables/tab_threepass.tex
\midrule
\multicolumn{4}{l}{\textit{4-bit}}\\[1pt]
Llama-2-7B & 5.689 & 5.711 & +0.38\% \\
Llama-2-13B & 5.084 & 5.089 & +0.11\% \\
Llama-2-70B & 3.487 & 3.481 & -0.19\% \\
Llama-3-8B & 6.754 & 6.761 & +0.10\% \\
Mistral-7B & 5.485 & 5.490 & +0.10\% \\
Sheared-2.7B & 7.141 & 7.142 & +0.01\% \\
\midrule
\multicolumn{4}{l}{\textit{3-bit}}\\[1pt]
Llama-2-7B & 6.178 & 6.165 & -0.22\% \\
Llama-2-13B & 5.455 & 5.453 & -0.04\% \\
Llama-2-70B & 3.821 & 3.832 & +0.29\% \\
Llama-3-8B & 8.161 & 8.277 & +1.42\% \\
Mistral-7B & 5.968 & 5.974 & +0.09\% \\
Sheared-2.7B & 7.676 & 7.666 & -0.13\% \\
\midrule
\multicolumn{4}{l}{\textit{2-bit}}\\[1pt]
Llama-2-7B & 10.55 & 10.82 & +2.60\% \\
Llama-2-13B & 8.754 & 8.968 & +2.45\% \\
Llama-2-70B & 5.807 & 5.783 & -0.40\% \\
Llama-3-8B & 34.93 & 37.09 & +6.20\% \\
Mistral-7B & 13.54 & 13.94 & +2.91\% \\
Sheared-2.7B & 14.29 & 14.45 & +1.14\% \\

%% file: tables/tab_threepass_stats.tex
4 & 6/18 & +0.08\% & [-0.02, +0.19] & +0.07\% & $0.909$ \\
3 & 9/18 & +0.23\% & [-0.02, +0.52] & -0.01\% & $0.649$ \\
2 & 4/18 & +2.45\% & [+1.16, +3.90] & +1.77\% & $0.999$ \\

%% file: tables/tab_g128.tex
\midrule
\multicolumn{7}{l}{\textit{4-bit (nominal)}}\\[1pt]
Llama-2-7B & 5.639 & 5.652 & 5.650 & \textbf{5.587} & 5.621 & 5.628 \\
Llama-2-13B & \textbf{4.963} & 5.016 & 5.026 & 4.966 & 4.991 & 5.000 \\
Llama-2-70B & 3.416 & 3.431 & 3.436 & \textbf{3.408} & 3.418 & 3.422 \\
Llama-3-8B & 6.767 & 6.583 & 6.593 & \textbf{6.477} & 6.499 & 6.519 \\
Mistral-7B & 5.351 & 5.376 & 5.382 & \textbf{5.345} & 5.355 & 5.361 \\
Sheared-2.7B & 7.048 & 7.081 & 7.092 & \textbf{7.036} & 7.052 & 7.057 \\
\midrule
\multicolumn{7}{l}{\textit{3-bit (nominal)}}\\[1pt]
Llama-2-7B & 6.187 & 6.049 & 6.084 & 6.089 & \textbf{5.982} & 6.010 \\
Llama-2-13B & 5.370 & 5.321 & 5.338 & 5.327 & \textbf{5.268} & 5.293 \\
Llama-2-70B & 3.838 & 3.702 & 3.725 & 3.796 & \textbf{3.664} & 3.681 \\
Llama-3-8B & 9.149 & 7.520 & 7.566 & 7.794 & \textbf{7.345} & 7.414 \\
Mistral-7B & 5.797 & 5.779 & 5.817 & 5.740 & \textbf{5.654} & 5.687 \\
Sheared-2.7B & 7.679 & 7.541 & 7.584 & 7.565 & \textbf{7.450} & 7.494 \\
\midrule
\multicolumn{7}{l}{\textit{2-bit (nominal)}}\\[1pt]
Llama-2-7B & 22.18 & 9.430 & 9.500 & 15.32 & \textbf{8.843} & 9.020 \\
Llama-2-13B & 10.91 & 7.564 & 7.645 & 10.06 & \textbf{7.245} & 7.333 \\
Llama-2-70B & 6.958 & 5.184 & 5.230 & 6.459 & \textbf{5.009} & 5.051 \\
Llama-3-8B & 101.5 & 16.82 & 18.54 & 50.05 & \textbf{14.40} & 14.93 \\
Mistral-7B & 15.29 & 9.280 & 9.476 & 11.65 & \textbf{8.259} & 8.354 \\
Sheared-2.7B & 20.24 & 11.79 & 11.83 & 17.20 & \textbf{10.90} & 11.01 \\

%% file: tables/tab_uniform_negative.tex
\midrule
\multicolumn{5}{l}{\textit{4-bit}}\\[1pt]
Llama-2-7B & 5.964 & 6.778 & 5.717 & 5.689 \\
Llama-2-13B & 5.114 & 5.129 & 5.110 & 5.084 \\
Llama-2-70B & 3.569 & 3.636 & 3.497 & 3.487 \\
Llama-3-8B & 10.17 & 8.621 & 6.791 & 6.754 \\
Mistral-7B & 5.537 & 5.893 & 5.491 & 5.485 \\
Sheared-2.7B & 7.289 & 7.805 & 7.155 & 7.141 \\
\midrule
\multicolumn{5}{l}{\textit{3-bit}}\\[1pt]
Llama-2-7B & 8.236 & 20.72 & 6.202 & 6.178 \\
Llama-2-13B & 6.259 & 6.408 & 5.509 & 5.455 \\
Llama-2-70B & 4.732 & 5.338 & 3.838 & 3.821 \\
Llama-3-8B & 38.39 & 28.15 & 8.310 & 8.161 \\
Mistral-7B & 7.351 & 26.46 & 6.001 & 5.968 \\
Sheared-2.7B & 9.234 & 14.26 & 7.704 & 7.676 \\
\midrule
\multicolumn{5}{l}{\textit{2-bit}}\\[1pt]
Llama-2-7B & 5\,732 & $1.0{\times}10^{5}$ & 11.95 & 10.55 \\
Llama-2-13B & 2\,375 & 69\,654 & 13.09 & 8.754 \\
Llama-2-70B & 70.09 & 10\,013 & 6.131 & 5.807 \\
Llama-3-8B & $2.8{\times}10^{5}$ & $5.4{\times}10^{5}$ & 41.18 & 34.93 \\
Mistral-7B & 1\,622 & 54\,355 & 15.83 & 13.54 \\
Sheared-2.7B & 1\,389 & 91\,647$^{\dagger}$ & 16.58 & 14.29 \\

%% file: tables/tab_leanquant_lanes.tex
\midrule
\multicolumn{5}{l}{\textbf{GPTQ}}\\[1pt]
4 & 5.627 & 5.607 & \textbf{5.599} & 5.604 \\
3 & 6.261 & \textbf{6.210} & 6.230 & 6.216 \\
2 & 17.462 & \textbf{14.645} & 19.976 & 40.871 \\
\midrule
\multicolumn{5}{l}{\textbf{QuIP}}\\[1pt]
4 & 5.505 & 5.504 & \textbf{5.503} & 5.505 \\
3 & 5.972 & 5.961 & 5.936 & \textbf{5.932} \\
2 & 10.423 & \textbf{9.775} & 10.357 & 24.117 \\

%% file: tables/tab_lean_permodel_b2.tex
Llama-2-7B & 11.954 & 12.275 & 17.077 & 14.061 & \textbf{10.547} & 11.204 & 14.237 \\
Llama-2-13B & 13.092 & 10.003 & 378 & 11.541 & \textbf{8.754} & 13.907 & 133 \\
Llama-2-70B & 6.131 & 5.975 & 6.703 & 6.002 & 5.807 & \textbf{5.723} & 5.852 \\
Llama-3-8B & 41.185 & \textbf{33.532} & 103 & 53.045 & 34.929 & 33.994 & 54.851 \\
Mistral-7B & 15.830 & 13.968 & 28.080 & 16.238 & \textbf{13.543} & 13.602 & 15.887 \\
Sheared-2.7B & 16.583 & 15.608 & 30.756 & 18.971 & 14.289 & \textbf{14.227} & 21.220 \\

%% file: tables/tab_init_under_refit.tex
\midrule
\multicolumn{7}{l}{\textbf{GPTQ}}\\[1pt]
Llama-2-7B & 5.689 & \textbf{5.660} & 6.178 & \textbf{6.105} & \textbf{10.547} & 11.204 \\
Llama-2-13B & 5.084 & \textbf{5.013} & 5.455 & \textbf{5.358} & \textbf{8.754} & 13.907 \\
Llama-2-70B & 3.487 & \textbf{3.450} & 3.821 & \textbf{3.755} & 5.807 & \textbf{5.723} \\
Llama-3-8B & 6.754 & \textbf{6.645} & 8.161 & \textbf{7.792} & 34.929 & \textbf{33.994} \\
Mistral-7B & 5.485 & \textbf{5.414} & 5.968 & \textbf{5.812} & \textbf{13.543} & 13.602 \\
Sheared-2.7B & 7.141 & \textbf{7.127} & 7.676 & \textbf{7.671} & 14.289 & \textbf{14.227} \\
\midrule
\multicolumn{7}{l}{\textbf{QuIP}}\\[1pt]
Llama-2-7B & 5.625 & \textbf{5.612} & 6.041 & \textbf{6.022} & \textbf{9.534} & 9.635 \\
Llama-2-13B & 5.005 & \textbf{5.000} & 5.299 & \textbf{5.280} & 7.561 & \textbf{7.558} \\
Llama-2-70B & \textbf{3.425} & 3.434 & 3.706 & \textbf{3.689} & \textbf{5.192} & 5.205 \\
Llama-3-8B & \textbf{6.530} & 6.555 & 7.509 & \textbf{7.454} & 15.907 & \textbf{15.856} \\
Mistral-7B & 5.371 & \textbf{5.367} & 5.702 & \textbf{5.664} & \textbf{8.729} & 8.819 \\
Sheared-2.7B & 7.068 & \textbf{7.068} & 7.507 & \textbf{7.487} & \textbf{11.725} & 11.756 \\

%% file: tables/tab_lean_quip_b2.tex
Llama-2-7B & 10.078 & 9.963 & \textbf{9.534} & 9.635 & 41.711 \\
Llama-2-13B & 7.942 & 7.965 & 7.561 & \textbf{7.558} & 7.677 \\
Llama-2-70B & 5.381 & 5.404 & \textbf{5.192} & 5.205 & 8.309 \\
Llama-3-8B & 17.400 & 17.169 & 15.907 & \textbf{15.856} & 16.990 \\
Mistral-7B & 9.366 & 9.424 & \textbf{8.729} & 8.819 & 22.658 \\
Sheared-2.7B & 12.370 & 12.218 & \textbf{11.725} & 11.756 & 47.358 \\

%% file: tables/tab_zeroshot_tasks_b2.tex
\midrule
\multicolumn{10}{l}{\textbf{QEP + GPTQ}}\\[1pt]
Llama-2-7B & 26.6 & 57.0 & 58.6 & 53.0 & 68.6 & 69.6 & 51.5 & 68.3 & 69.8 \\
Llama-2-13B & 25.3 & 46.7 & 62.6 & 52.4 & 65.2 & 71.3 & 49.8 & 65.5 & 71.7 \\
Llama-2-70B & 30.6 & 76.0 & 76.9 & 57.0 & 77.4 & 77.8 & 59.6 & 76.8 & 77.5 \\
Llama-3-8B & 25.4 & 54.2 & 53.5 & 52.8 & 67.3 & 67.7 & 48.3 & 68.6 & 69.1 \\
Mistral-7B & 26.6 & 54.3 & 57.8 & 53.4 & 67.9 & 69.2 & 50.6 & 69.3 & 71.3 \\
Sheared-2.7B & 26.5 & 45.7 & 49.9 & 54.0 & 64.4 & 65.4 & 52.7 & 64.1 & 64.8 \\
\midrule
\multicolumn{10}{l}{\textbf{QEP + QuIP}}\\[1pt]
Llama-2-7B & 28.6 & 62.0 & 62.9 & 54.5 & 70.7 & 71.0 & 54.7 & 71.1 & 71.4 \\
Llama-2-13B & 31.4 & 68.2 & 69.1 & 57.6 & 73.2 & 73.6 & 57.3 & 74.3 & 74.7 \\
Llama-2-70B & 44.0 & 78.8 & 79.4 & 64.3 & 78.7 & 78.8 & 65.7 & 78.4 & 79.1 \\
Llama-3-8B & 24.9 & 55.6 & 49.8 & 52.6 & 69.1 & 66.6 & 52.2 & 70.5 & 70.5 \\
Mistral-7B & 30.3 & 65.5 & 66.4 & 56.3 & 72.7 & 73.4 & 57.1 & 73.5 & 73.7 \\
Sheared-2.7B & 28.6 & 52.0 & 53.4 & 55.1 & 67.4 & 68.2 & 54.4 & 67.6 & 68.2 \\

%% file: tables/tab_zeroshot_tasks_b3.tex
\midrule
\multicolumn{10}{l}{\textbf{QEP + GPTQ}}\\[1pt]
Llama-2-7B & 67.2 & 73.8 & 73.4 & 74.0 & 76.6 & 76.6 & 75.1 & 76.1 & 76.2 \\
Llama-2-13B & 74.3 & 75.7 & 76.5 & 76.8 & 77.0 & 77.6 & 77.2 & 77.4 & 78.3 \\
Llama-2-70B & 80.2 & 82.4 & 82.4 & 80.4 & 81.3 & 81.4 & 79.2 & 80.2 & 80.4 \\
Llama-3-8B & 40.2 & 75.0 & 75.9 & 61.9 & 77.5 & 77.5 & 70.7 & 76.9 & 76.7 \\
Mistral-7B & 70.6 & 78.5 & 78.2 & 76.7 & 79.0 & 78.8 & 75.6 & 78.1 & 77.7 \\
Sheared-2.7B & 60.1 & 63.6 & 64.5 & 72.4 & 74.4 & 74.6 & 71.3 & 73.0 & 73.6 \\
\midrule
\multicolumn{10}{l}{\textbf{QEP + QuIP}}\\[1pt]
Llama-2-7B & 69.8 & 73.7 & 74.1 & 76.1 & 77.1 & 77.1 & 75.0 & 76.8 & 76.4 \\
Llama-2-13B & 75.1 & 77.5 & 77.4 & 77.1 & 78.1 & 77.9 & 77.2 & 78.5 & 78.4 \\
Llama-2-70B & 80.5 & 82.2 & 82.2 & 80.8 & 82.0 & 81.7 & 79.5 & 80.4 & 80.5 \\
Llama-3-8B & 66.0 & 76.6 & 77.4 & 73.5 & 77.7 & 77.5 & 75.6 & 76.6 & 76.7 \\
Mistral-7B & 75.1 & 78.6 & 78.1 & 78.4 & 79.6 & 79.3 & 76.8 & 77.8 & 78.5 \\
Sheared-2.7B & 62.2 & 65.9 & 66.1 & 73.5 & 74.5 & 74.8 & 72.2 & 73.4 & 73.5 \\

%% file: tables/tab_zeroshot_tasks_b4.tex
\midrule
\multicolumn{10}{l}{\textbf{QEP + GPTQ}}\\[1pt]
Llama-2-7B & 75.2 & 75.6 & 75.4 & 77.2 & 77.5 & 77.4 & 77.4 & 78.0 & 77.9 \\
Llama-2-13B & 78.1 & 77.5 & 78.2 & 78.6 & 77.6 & 78.2 & 79.0 & 78.7 & 78.7 \\
Llama-2-70B & 82.3 & 82.6 & 82.4 & 82.2 & 81.8 & 81.7 & 80.5 & 80.8 & 80.7 \\
Llama-3-8B & 72.7 & 80.1 & 80.2 & 76.1 & 78.8 & 79.0 & 76.9 & 78.0 & 77.8 \\
Mistral-7B & 78.9 & 80.3 & 80.1 & 80.2 & 80.0 & 79.9 & 79.2 & 79.5 & 79.1 \\
Sheared-2.7B & 65.9 & 67.0 & 67.3 & 75.6 & 75.9 & 75.9 & 74.1 & 74.8 & 75.1 \\
\midrule
\multicolumn{10}{l}{\textbf{QEP + QuIP}}\\[1pt]
Llama-2-7B & 75.2 & 75.7 & 75.5 & 77.8 & 77.5 & 77.8 & 77.5 & 77.3 & 77.5 \\
Llama-2-13B & 78.8 & 79.1 & 79.1 & 78.4 & 78.7 & 78.9 & 79.0 & 79.0 & 78.8 \\
Llama-2-70B & 82.6 & 82.7 & 82.9 & 81.9 & 82.0 & 81.7 & 80.8 & 80.6 & 80.8 \\
Llama-3-8B & 77.8 & 80.2 & 80.0 & 78.9 & 78.9 & 79.1 & 77.7 & 77.9 & 78.2 \\
Mistral-7B & 80.2 & 79.7 & 80.2 & 80.2 & 80.5 & 80.4 & 79.0 & 79.1 & 78.8 \\
Sheared-2.7B & 67.1 & 67.5 & 67.6 & 75.8 & 76.0 & 75.9 & 74.6 & 74.6 & 74.5 \\